%% file: main.tex
\def\llncs{0}
\def\fullpage{1}
\def\anonymous{0}
\def\authnote{0}
\def\notxfont{0}
\def\submission{0}
\providecommand{\cameraready}{0}
\newif\ifitcs
\ifnum\cameraready=1\relax\itcstrue\fi

\input{paper-info}
\ifnum\submission=1
\def\anonymous{1}
\def\llncs{1}
\def\authnote{0}
\else
\fi

\ifitcs
\def\authnote{0}
\def\anonymous{0}
\fi

\ifnum\anonymous=1
\def\authnote{0}
\else
\fi

\ifitcs
  \documentclass[a4paper,USenglish,cleveref,autoref,numberwithinsect]{lipics-v2021}
  \input{itcs-preamble}
\else
\ifnum\llncs=1
	\documentclass[envcountsect,a4paper,runningheads,11pt]{llncs}
\else
	\documentclass[letterpaper,hmargin=1.05in,vmargin=1.05in,11pt]{article}
			\ifnum\fullpage=1
		\usepackage{fullpage}
		\fi
\fi

\input{preamble_usepackages}
\fi
\ifitcs
  \newcommand{\fullversiononly}[1]{}
  \newcommand{\itcsonly}[1]{#1}
\else
  \newcommand{\fullversiononly}[1]{#1}
  \newcommand{\itcsonly}[1]{}
\fi
\input{macros}
\ifitcs\else
\usepackage{tikz}

\ifnum\llncs=1
\let\oldvec\vec
\let\vec\oldvec
\makeatletter
\renewcommand*\l@author[2]{}
\renewcommand*\l@title[2]{}
\makeatletter

\else
\fi    

\theoremstyle{remark}

\fi

\ifitcs
\title{\papertitle}
\else
\title{
\textbf{
\papertitle{}
} 
}

\fi

\begin{document}
\ifitcs\else

\ifnum\anonymous=1
\author{\empty}
\ifnum\llncs=1
  \institute{\empty}
\fi
\else
%
%
\ifnum\llncs=1
\author{
	Taiga Hiroka \and Tomoyuki Morimae
}
\institute{
	Yukawa Institute for Theoretical Physics, Kyoto University, Japan }
\else
%
%
\author[1]{\matthewname}
\author[2,3]{\taiganame\thanks{%
  Taiga Hiroka carried out most of his work on this paper at the Hon-Hai Research Institute before joining Kyoto University.}}
\author[2]{\minhsiuname}
\affil[1]{{\small \matthewaffiliation}\authorcr{\small \matthewemail}}
\affil[2]{{\small \honhaiaffiliation}\authorcr{\small \minhsiumailbox@\honhaimaildomain}}
\affil[3]{{\small \yitpaffiliation}\authorcr{\small taiga.hiroka@yukawa.kyoto-u.ac.jp}}

\renewcommand\Authands{, }
\fi 
\fi

\ifnum\llncs=1
\date{}
\else
\date{}
\fi

\fi

\maketitle



\begin{abstract}

Standard distribution learning and probably approximately correct (PAC) learning impose information-theoretic requirements on the learner's output. Both requirements can be equivalently expressed by comparing an experiment containing a genuine output of the unknown target with an experiment containing the learner's output and requiring the two experiments to be statistically indistinguishable. In computational applications, however, statistical indistinguishability may be stronger than necessary when the learner's output is used only by computationally bounded algorithms. We study how learnability changes when the same experiments are instead evaluated only against distinguishers with a prescribed computational budget. Our focus is the uniform, sample-based question of whether a single efficient learner can work over an entire class of unknown targets.

Our main results show that this change yields genuine separations between statistical and computational notions of learnability, already for targets generated by uniform probabilistic polynomial-time algorithms. Assuming the existence of one-way functions secure against PPT adversaries with access to an SZK oracle, we prove that the class of distributions generated by uniform PPT algorithms cannot be efficiently learned under the standard distribution-learning definition. Nevertheless, without any assumption, this class can be efficiently learned when the genuine and learned samples need only be computationally indistinguishable. Similarly, assuming the existence of public-key encryption schemes, we show that randomized concepts computed by uniform PPT algorithms are not efficiently PAC learnable under the standard definition, whereas they can be efficiently learned when the genuine and learned prediction experiments need only be computationally indistinguishable.

\end{abstract}

\ifnum\cameraready=1
\else
\ifnum\llncs=1
\else
\newpage
  \setcounter{tocdepth}{2}      
  \setcounter{secnumdepth}{3}   
  \tableofcontents
  \pagenumbering{arabic}
  \setcounter{page}{0}          
  \thispagestyle{empty}
  \clearpage
\fi
\fi

\input{Sec_Intro_LLM}
\ifitcs\else

\input{Sec_Preliminaries}

\fi

\input{Sec_Form_Dist}

\input{Sec_Formalization}

\input{Sec_PAC_Result}



\ifnum\anonymous=0
\paragraph{AI Disclosure:} We used ChatGPT to assist with language editing, improving exposition, and identifying and correcting errors in proofs. The tool materially affected the introduction and portions of the proofs. The research ideas originated with the authors. The authors verified the correctness and originality of all content, including references.
\else
\paragraph{AI Disclosure:} We used ChatGPT to assist with language editing, improving exposition, and identifying and correcting errors in proofs. The research ideas and the ideas underlying our constructions originated with the authors. ChatGPT identified errors in preliminary versions of the proofs, which the authors corrected through discussions with the tool. The authors verified the correctness and originality of all content, including references.
\fi

\ifitcs
\bibliographystyle{plainurl}
\else
\bibliographystyle{alpha}
\fi
\bibliography{abbrev3,crypto,reference}

\appendix

\ifnum\cameraready=1
\else
\ifnum\submission=1
\newpage
\setcounter{tocdepth}{1}
\tableofcontents
\else
\fi
\fi

\end{document}

%% file: paper-info.tex
\newcommand{\papertitle}{Computationally Indistinguishable Learning}
\newcommand{\matthewname}{Matthew Gray}
\newcommand{\taiganame}{Taiga Hiroka}
\newcommand{\minhsiuname}{Min-Hsiu Hsieh}
\newcommand{\matthewaffiliation}{San Francisco State University, USA}
\newcommand{\honhaiaffiliation}{Hon-Hai Research Institute, Taiwan}
\newcommand{\yitpaffiliation}{Yukawa Institute for Theoretical Physics, Kyoto University, Kyoto, Japan}
\newcommand{\matthewemail}{mtgray@sfsu.edu}
\newcommand{\taigamailbox}{taiga.hiroka}
\newcommand{\minhsiumailbox}{min-hsiu.hsieh}
\newcommand{\honhaimaildomain}{foxconn.com}

%% file: itcs-preamble.tex
\author{\matthewname}{\matthewaffiliation}{\matthewemail}{}{}
\author{\taiganame}{\honhaiaffiliation{} \and \yitpaffiliation}{\taigamailbox @\honhaimaildomain}{}{}
\author{\minhsiuname}{\honhaiaffiliation}{\minhsiumailbox @\honhaimaildomain}{}{}
\authorrunning{M. Gray, T. Hiroka, and M.-H. Hsieh}
\Copyright{\matthewname, \taiganame, and \minhsiuname}
\ccsdesc[500]{Theory of computation~Models of learning}
\ccsdesc[300]{Theory of computation~Cryptographic primitives}
\keywords{Computational indistinguishability, distribution learning, PAC learning}
\EventEditors{Yuval Ishai}
\EventNoEds{1}
\EventLongTitle{18th Innovations in Theoretical Computer Science Conference (ITCS 2027)}
\EventShortTitle{ITCS 2027}
\EventAcronym{ITCS}
\EventYear{2027}
\EventDate{January 12--15, 2027}
\EventLocation{Berkeley, CA, USA}
\EventLogo{}
\SeriesVolume{402}
\ArticleNo{33}
\nolinenumbers
\usepackage{mathtools,physics}
\RenewDocumentEnvironment{proof}{o +b}{}{}

%% file: preamble_usepackages.tex
\usepackage[%
  colorlinks=true,
  citecolor=blue,
  pagebackref=true
]{hyperref}

\usepackage{amsmath, amsfonts, amssymb, mathtools,amscd}

\usepackage{amsthm}

\usepackage{fancyhdr}
\usepackage{lmodern}
\usepackage[T1]{fontenc}
\usepackage[utf8]{inputenc}

\usepackage{arydshln} 
\usepackage{url}
\usepackage{ifthen}
\usepackage{bm}
\usepackage{multirow}
\usepackage[dvips]{graphicx}
\usepackage[usenames]{color}
\usepackage{xcolor,colortbl} 
\usepackage{threeparttable}
\usepackage{comment}
\usepackage{paralist,verbatim}
\usepackage{cases}
\usepackage{booktabs}
\usepackage{braket}
\usepackage{cancel} 
\usepackage{ascmac} 
\usepackage{framed}
\usepackage{physics}
\usepackage{authblk}
\usepackage{pifont}
\definecolor{darkblue}{rgb}{0,0,0.6}
\definecolor{darkgreen}{rgb}{0,0.5,0}
\definecolor{maroon}{rgb}{0.5,0.1,0.1}
\definecolor{dpurple}{rgb}{0.2,0,0.65}

\usepackage[capitalise,noabbrev]{cleveref}
\usepackage[absolute]{textpos}
\usepackage[final]{microtype}
\usepackage[absolute]{textpos}
\usepackage{everypage}

\newtheoremstyle{thicktheorem}%
{\topsep}
{\topsep}
{\itshape}{}%
{\bfseries}%
{.}
{ }%
{\thmname{#1}\thmnumber{ #2}%
		\thmnote{ (#3)}%
}

\newtheoremstyle{remark}
{\topsep}
{\topsep}
	{}
	{}
	{}
	{.}
	{ }
	{\textit{\thmname{#1}}\thmnumber{ #2}
			\thmnote{ (#3)}%
	}

\ifnum\llncs=0
	\theoremstyle{thicktheorem}
	\newtheorem{theorem}{Theorem}[section]
	
        \newtheorem{assumption}[theorem]{Assumption}
	
	\newtheorem{proposition}[theorem]{Proposition}
	\newtheorem{definition}[theorem]{Definition}

    \crefname{definition}{definition}{definitions}
    \Crefname{definition}{Definition}{Definitions}
	\newtheorem{game}[theorem]{Game}

	\theoremstyle{remark}
	\newtheorem{claim}[theorem]{Claim}
	\newtheorem{remark}[theorem]{Remark}

\else

\fi

	\crefname{theorem}{Theorem}{Theorems}
	\crefname{assumption}{Assumption}{Assumptions}
	\crefname{construction}{Construction}{Constructions}
	\crefname{corollary}{Corollary}{Corollaries}
	\crefname{conjecture}{Conjecture}{Conjectures}
	\crefname{definition}{Definition}{Definitions}
	\crefname{exmaple}{Example}{Examples}
	\crefname{experiment}{Experiment}{Experiments}
	\crefname{counterexample}{Counterexample}{Counterexamples}
	\crefname{lemma}{Lemma}{Lemmata}
	\crefname{observation}{Observation}{Observations}
	\crefname{proposition}{Proposition}{Propositions}
	\crefname{remark}{Remark}{Remarks}
	\crefname{claim}{Claim}{Claims}
	\crefname{fact}{Fact}{Facts}
	\crefname{note}{Note}{Notes}

\ifnum\llncs=1
 \crefname{appendix}{App.}{Appendices}
 \crefname{assumption}{Assumption}{Assumptions}
 \crefname{section}{Section}{Sections}
 \crefname{claim}{Claim}{Claims}
\else
\fi

\ifnum\llncs=1
\renewcommand*{\backref}[1]{}
\else
	\renewcommand*{\backref}[1]{(Cited on page~#1.)}
	\ifnum\notxfont=1
	\else
		\usepackage{newtxtext}
	\fi
\fi

%% file: macros.tex
\ifnum\authnote=0\relax
  \newcommand{\taiga}[1]{}
  \newcommand{\mor}[1]{}
  \newcommand{\matthew}[1]{}
\else
  \newcommand{\taiga}[1]{$\ll$\textsf{\color{red} Taiga: { #1}}$\gg$}
  \newcommand{\mor}[1]{$\ll$\textsf{\color{blue} Tomoyuki: { #1}}$\gg$}
  \newcommand{\matthew}[1]{$\ll$\textsf{\color{violet} Matthew: { #1}}$\gg$}
\fi

\newcommand{\Sim}{\algo{Sim}}

\newcommand{\chosen}{\leftarrow}

\newcommand{\lrun}{\leftarrow}

\newcommand{\la}{\leftarrow}
\newcommand{\ra}{\rightarrow}

\newcommand{\seteq}{\coloneqq}

\newcommand{\cA}{\mathcal{A}}

\newcommand{\cC}{\mathcal{C}}
\newcommand{\cD}{\mathcal{D}}

\newcommand{\cL}{\mathcal{L}}
\newcommand{\cM}{\mathcal{M}}

\newcommand{\cP}{\mathcal{P}}
\newcommand{\cQ}{\mathcal{Q}}

\newcommand{\cS}{\mathcal{S}}

\newcommand{\cU}{\mathcal{U}}
\newcommand{\cV}{\mathcal{V}}

\def\makeuppercase#1{
\expandafter\newcommand\csname tl#1\endcsname{\widetilde{#1}}
}

\def\makelowercase#1{
\expandafter\newcommand\csname tl#1\endcsname{\widetilde{#1}}
}

\newcommand{\N}{\mathbb{N}}

\newcommand{\R}{\mathbb{R}}

\newcommand{\Ms}{\mathcal{M}}

\newcommand{\secp}{\lambda}

\newcommand{\advb}[3]{\mathsf{Adv}_{#1}^{\mathsf{#2} \mbox{-} \mathsf{#3}}}

\newcommand{\expa}[3]{\mathsf{Exp}_{#1}^{ \mathsf{#2} \mbox{-} \mathsf{#3}}}

\newcommand*{\sk}{\keys{sk}}
\newcommand*{\pk}{\keys{pk}}

\newcommand{\ct}{\keys{CT}}

\newcommand*{\vk}{\keys{vk}}

\newcommand*{\keys}[1]{\mathsf{#1}}

\newcommand*{\algo}[1]{\ensuremath{\mathsf{#1}}}

\newenvironment{boxfig}[2]{\begin{figure}[#1]\fbox{\begin{minipage}{0.97\linewidth}
                        \vspace{0.2em}
                        \makebox[0.025\linewidth]{}
                        \begin{minipage}{0.95\linewidth}
            {{
                        #2 }}
                        \end{minipage}
                        \vspace{0.2em}
                        \end{minipage}}}{\end{figure}}

\newcommand{\bit}{\{0,1\}}

\newcommand{\Gen}{\algo{Gen}}

\newcommand{\keygen}{\algo{KeyGen}}

\newcommand{\Enc}{\algo{Enc}}
\newcommand{\Dec}{\algo{Dec}}

\newcommand{\Sign}{\algo{Sign}}
\newcommand{\Vrfy}{\algo{Vrfy}}

\newcommand{\negl}{{\mathsf{negl}}}

\newcommand{\zo}[1]{\{0,1\}^{#1}}



%% file: Sec_Intro_LLM.tex
\section{Introduction}

One of the central goals of computational learning theory is to determine which unknown objects can be efficiently learned from examples.
Two fundamental models for studying this question are distribution learning~\cite{ACM:KMRRSS94} and probably approximately correct (PAC) learning~\cite{ACM:Valaint84}.
In PAC learning, a learner uses labeled examples to predict the output of an unknown concept on a fresh input.
In distribution learning, a learner uses samples from an unknown distribution to generate further samples from that distribution.

Although these models concern different learning tasks, their standard success criteria share an information-theoretic measure.
In distribution learning, the distribution generated by the learner must be statistically close to the unknown distribution.
In PAC learning, the learner's output on a fresh input must closely approximate the corresponding output of the unknown concept.
Under these criteria, a discrepancy counts against the learner even if detecting it requires computationally unbounded resources.

This stringent requirement substantially limits the classes that can be learned efficiently.
In particular, efficient generation does not in general imply efficient learnability: standard cryptographic assumptions yield efficiently represented or efficiently samplable targets that cannot be efficiently learned under the standard statistical criteria~\cite{ACM:Valaint84,ACM:KMRRSS94}.
These hardness results raise the question of whether such an information-theoretic requirement is stronger than what is needed in computational applications.

For example, suppose that a learner is given novels written by a particular novelist and is asked to generate new novels in the same style.
Requiring the learner's output distribution to be statistically close to the distribution of genuine novels requires it to fool every statistical test, including tests that are computationally infeasible.
However, for many applications, it may be enough that no computationally bounded readers can distinguish a generated novel from a genuine one.
The same reasoning applies whenever the learner's output is subsequently used by an efficient algorithm: if replacing a genuine output with the learner's output does not significantly change the behavior of any algorithm within the relevant computational resource, then the two outputs are interchangeable from the viewpoint of such algorithms.

This operational viewpoint bears a conceptual connection to Turing's imitation game~\cite{Turing1950,Turing1995}.
Turing proposed evaluating machine intelligence by whether an observer could distinguish its responses from those of a human, rather than by directly formalizing what it means for the machine to think.
Although the imitation game was not formulated as a modern learning-theoretic definition, it illustrates the viewpoint that success criteria of learning may be determined by distinguishability.
Our setting replaces the human observer with a computationally bounded algorithm and asks whether the behavior of an unknown target can be learned efficiently from examples.

\matthew{We could add a paragraph or sentence here that mentions that this move from statistical to computational indistinguishability has been a driving force in crypto, pseudorandomness, pseudoentropy, etc. this would cover Reviewer B's concern with our intial framing.}

Motivated by this viewpoint, we study computationally indistinguishable variants of PAC learning and distribution learning.
To define these variants, we express each learning requirement through two experiments that differ in whether the relevant output is generated by the unknown target or by the learner.
A distinguisher receives the information exposed by the experiment and attempts to determine which of the two experiments produced it.
Requiring the two experiments to be indistinguishable even to computationally unbounded distinguishers recovers the standard statistical criteria.
We instead restrict the distinguisher to algorithms running within a prescribed computational resource.
This leads to the following questions:
\begin{quote}
Does replacing statistical indistinguishability with computational indistinguishability enlarge the class of objects that can be learned efficiently?
In particular, which classes of efficiently generated targets become learnable under this relaxation, and where does such learnability cease to be possible?
\end{quote}

This question is closely related to outcome indistinguishability (OI)~\cite{STOC:DKRRY21,ALT:DKRRY22} and leakage simulation~\cite{CCC:LucMadSal09,TCC:JetPie14,EC:CheChuLia18}. The basic existence question studied in both fields has a different order of quantifiers from the one in PAC learning. The corresponding theorems therefore do not directly tell us which classes become efficiently learnable when we relax statistical indistinguishability to computational indistinguishability. For each fixed target, these theorems give a predictor or simulator whose outputs are indistinguishable from genuine outputs to the prescribed class of tests. In PAC learning, a single learner must work for every target in the class, using examples from the unknown target to predict its output on a fresh input. With this order of quantifiers, we establish a separation for both prediction with polynomial-length outputs and distribution learning. In each setting, we exhibit a class that is efficiently learnable under the computational criterion and prove, under cryptographic assumptions, that the same class is hard to learn under the statistical criterion.
\matthew{The paragraph above looks great, and should def be included}

\subsection{Our Results}
\subsubsection{Reformulating Learning through Indistinguishability}

Our definitions follow a common template.
For each standard learning model, we first give an equivalent formulation as an experiment in which a distinguisher compares an output produced by the learner with a genuine output of the unknown target.
Allowing the distinguisher to be computationally unbounded recovers the standard statistical learning criterion.
Restricting it to a prescribed polynomial running time yields the corresponding computationally indistinguishable learning notion.

\paragraph{Distribution Learning.}

We begin with distribution learning.
In the predictive formulation used in this work, the learner receives samples $x_1,\ldots,x_{s(n)}$ from an unknown distribution $c$ and generates one additional sample.
The learner succeeds under the standard criterion if the joint distribution of the training samples and its output is statistically close to that of independent genuine samples from $c$.
This formulation differs from the usual hypothesis-output formulation~\cite{ACM:KMRRSS94}, in which the learner outputs a randomized generator $h$.
However, the same framework and results extend to that formulation.
For details, see the Remark~\ref{rem:alt_dist}.

\begin{definition}[Distribution Learning~\cite{ACM:KMRRSS94}\fullversiononly{ (Informal version of Definition~\ref{def:dist_learn})}]\label{inf:dist_learn}
Let $\cD=\{\cD_n\}_{n\in\N}$ be a family of distributions.
We say that $\cD$ is distribution-learnable if, for every polynomial $\alpha$, there exist a PPT algorithm $\cL$ and a polynomial $s$ such that, for every $c\in\cD_n$,
\begin{align*}
\mathsf{SD}\left(
\begin{aligned}
&\left(x_1,\ldots,x_{s(n)},x^*\right)_{
\substack{x_1,\ldots,x_{s(n)}\la c^{\otimes s(n)}\\
x^*\la\cL(x_1,\ldots,x_{s(n)})}},
\itcsonly{\\&}\left(x_1,\ldots,x_{s(n)},x_{s(n)+1}\right)_{
x_1,\ldots,x_{s(n)+1}\la c^{\otimes(s(n)+1)}}
\end{aligned}
\right)
\leq \frac{1}{\alpha(n)}
\end{align*}
for all sufficiently large $n\in\N$.
\end{definition}

Equivalently, one may compare the two joint distributions by an explicit distinguisher.
This gives the following statistically indistinguishable formulation.

\begin{definition}[Statistically-Indistinguishable-Distribution-Learning (Informal version of Definition~\ref{def:si_dist_learn})]\label{inf:si_dist_learn}
Let $\cD=\{\cD_n\}_{n\in\N}$ be a family of distributions.
We say that $\cD$ is statistically-indistinguishable-distribution-learnable (SI-distribution-learnable) if, for every polynomial $\alpha$, there exist a PPT algorithm $\cL$ and a polynomial $s$ such that, for every $c\in\cD_n$ and every possibly unbounded randomized algorithm $\mathsf{Dis}$,
\begin{align*}
&\Bigg|
\Pr\left[
1\la\mathsf{Dis}(x_1,\ldots,x_{s(n)},x^*):
\begin{array}{l}
x_1,\ldots,x_{s(n)}\la c^{\otimes s(n)},\\
x^*\la\cL(x_1,\ldots,x_{s(n)})
\end{array}
\right]
\\
&\hspace{1.2cm}-
\Pr\left[
1\la\mathsf{Dis}(x_1,\ldots,x_{s(n)},x_{s(n)+1}):
x_1,\ldots,x_{s(n)+1}\la c^{\otimes(s(n)+1)}
\right]
\Bigg|
\leq \frac{1}{\alpha(n)}
\end{align*}
for all sufficiently large $n\in\N$.
\end{definition}

The two formulations are equivalent because statistical distance is the maximum distinguishing advantage over all, possibly unbounded, distinguishers.

\begin{proposition}[Restated in Proposition~\ref{thm:equivalence_dist}]\label{inf:dist_ind}
Distribution learning and SI-distribution learning are equivalent.
More precisely, a learner achieves one notion with advantage $\alpha$ and sample complexity $s$ if and only if it achieves the other notion with the same parameters.
\end{proposition}

This experiment suggests a direct computational relaxation: we retain the same genuine and learned experiments, but restrict the distinguisher to a uniform time-bounded algorithm.

\begin{definition}[Computationally-Indistinguishable-Distribution-Learning (Informal version of Definition~\ref{def:ci_dist_learn})]\label{inf:ci_dist_learn}
Let $\cD=\{\cD_n\}_{n\in\N}$ be a family of distributions.
We say that $\cD$ is computationally-indistinguishable-distribution-learnable (CI-distribution-learnable) if, for every pair of polynomials $\alpha$ and $t$, there exist a PPT algorithm $\cL$ and a polynomial $s$ such that, for every $c\in\cD_n$ and every $t(n)$-time probabilistic uniform algorithm $\mathsf{Dis}$,
\begin{align*}
&\Bigg|
\Pr\left[
1\la\mathsf{Dis}(x_1,\ldots,x_{s(n)},x^*):
\begin{array}{l}
x_1,\ldots,x_{s(n)}\la c^{\otimes s(n)},\\
x^*\la\cL(x_1,\ldots,x_{s(n)})
\end{array}
\right]
\\
&\hspace{1.2cm}-
\Pr\left[
1\la\mathsf{Dis}(x_1,\ldots,x_{s(n)},x_{s(n)+1}):
x_1,\ldots,x_{s(n)+1}\la c^{\otimes(s(n)+1)}
\right]
\Bigg|
\leq \frac{1}{\alpha(n)}
\end{align*}
for all sufficiently large $n\in\N$.
\end{definition}

Let us emphasize that the order of quantifiers in this definition is important.
For each prescribed distinguisher running-time bound $t$, the learner may be constructed with a larger polynomial running time.
Our feasibility results rely on this resource asymmetry.
We do not require one fixed learner to be secure simultaneously against every PPT distinguisher, independently of its own running time, and our general feasibility results are not known to hold under that stronger requirement.
The bounded formulation is nevertheless meaningful: if the learner's output is used only by algorithms within a prescribed computational budget, indistinguishability against that budget is sufficient to preserve the behavior of every such algorithm.

\matthew{A final wrinkle of the order of quantifiers is that the sufficiently large $n$ after which the fixed learner will fool a given distinguisher may depend on both the distinguisher and the distribution picked from the class. I.e. the sufficiently large n appears at the very end of the quantifiers above. Achieving CI learning does not require that after some fixed $n$ depending only on the family the learner now fools all relevant distinguishers. Instead it only requires that for each distribution and distinguisher the learner will eventually learn to fool that distinguisher w.r.t. that distribution, fooling all distinguishers on all distributions in the limit. This is how all ``for all sufficiently large $n \in \mathbb{N}$’' in CI-Learning definitions should be read.}

\paragraph{PAC Learning.}

We next consider PAC learning.
Although the standard model is often presented for deterministic concepts with single-bit outputs, randomized concepts and richer output spaces have also been studied~\cite{ACM:ABDCBH97,TQC:ChuLin21}.
We consider randomized concepts with polynomial-length outputs and adopt a predictive formulation of PAC learning.
The deterministic single-bit definition is recovered as a special case.
While we use predictive formulation as in distribution learning, an hypothesis-output formulation can be considered.
For details, see Remark~\ref{rem:alt_PAC}.

\begin{definition}[PAC Learning~\cite{ACM:Valaint84,Colt:KeaSch90,ACM:ABDCBH97,TQC:ChuLin21}\fullversiononly{ (Informal version of Definitions~\ref{def:PAC} and~\ref{def:PAC_prob})}]
Let $\cC=\{\cC_n\}_{n\in\N}$ be a class of randomized algorithms, where every $c\in\cC_n$ takes $x\in\bit^n$ as input and outputs $y\in\bit^{p(n)}$ for a polynomial $p$.
We say that $\cC$ is PAC-learnable if, for every polynomial $\alpha$, there exist a PPT algorithm $\cL$ and a polynomial $s$ such that, for every $c\in\cC_n$ and every distribution $\cD_n$ over $\bit^n$,
\begin{align}
\mathsf{SD}\left(
\left(x,y^*\right)_{
\substack{
\{x_i\}_{i\in[s(n)]}\la\cD_n^{\otimes s(n)}\\
\{y_i\la c(x_i)\}_{i\in[s(n)]}\\
x\la\cD_n\\
y^*\la\cL(x,\{x_i,y_i\}_{i\in[s(n)]})
}},
\;
\raisebox{-1.5ex}{$
\left(x,y\right)_{
\substack{
x\la\cD_n\\
y\la c(x)
}}
$}
\right)
\leq \frac{1}{\alpha(n)}.
\label{eq:sd_pac_inf}
\end{align}
for all sufficiently large $n\in\N$.

If every $c\in\cC_n$ is deterministic, Equation~\eqref{eq:sd_pac_inf} is equivalent to
\begin{align*}
\Pr\left[
\cL\left(x,\{x_i,c(x_i)\}_{i\in[s(n)]}\right)=c(x):
\begin{array}{l}
\{x_i\}_{i\in[s(n)]}\la\cD_n^{\otimes s(n)},\\
x\la\cD_n
\end{array}
\right]
\geq 1-\frac{1}{\alpha(n)},
\end{align*}
which recovers the usual predictive guarantee for deterministic concepts.
\end{definition}

The statistical-distance condition can again be expressed as an indistinguishability experiment.
An unbounded distinguisher receives a fresh input together with either the learner's prediction or a genuine output of the concept and attempts to determine which experiment was used.
Allowing all unbounded distinguishers is equivalent to the PAC-learning definition above.
We therefore proceed directly to its computational relaxation.

\begin{definition}[Computationally-Indistinguishable-PAC-Learning (Informal version of Definition~\ref{def:CI_Learn})]\label{inf:ci_pac_learn}
Let $\cC=\{\cC_n\}_{n\in\N}$ be a class of randomized algorithms with polynomial-length outputs.
We say that $\cC$ is computationally-indistinguishable-PAC-learnable (CI-PAC-learnable) if, for every pair of polynomials $\alpha$ and $t$, there exist a PPT algorithm $\cL$ and a polynomial $s$ such that, for every $c\in\cC_n$, every distribution $\cD_n$ over $\bit^n$, and every $t(n)$-time probabilistic uniform algorithm $\mathsf{Dis}$,
\begin{align*}
\Bigg|
&\Pr\left[
1\la\mathsf{Dis}(x,y^*):
\begin{array}{l}
\{x_i\}_{i\in[s(n)]}\la\cD_n^{\otimes s(n)},\\
\{y_i\la c(x_i)\}_{i\in[s(n)]},\\
x\la\cD_n,\\
y^*\la\cL(x,\{x_i,y_i\}_{i\in[s(n)]})
\end{array}
\right]
\\
-&\Pr\left[
1\la\mathsf{Dis}(x,y):
\begin{array}{l}
x\la\cD_n,\\
y\la c(x)
\end{array}
\right]
\Bigg|
\leq \frac{1}{\alpha(n)}
\end{align*}
for all sufficiently large $n\in\N$.
\end{definition}

The same resource convention as in CI-distribution learning applies: the learner may run in a larger polynomial time than the prescribed distinguisher bound $t$.
There is one further difference between the two experiments.
In CI-distribution learning, the distinguisher receives the samples used by the learner, whereas in the basic CI-PAC experiment it receives only the fresh input and the corresponding learned or genuine output.
Our general CI-PAC feasibility theorem uses this formulation.
When the input distribution is efficiently samplable, we also obtain a stronger result in which the distinguisher receives the labeled training samples.

For single-bit outputs, Definition~\ref{inf:ci_pac_learn} is closely related to leakage simulation and outcome indistinguishability~\cite{CCC:LucMadSal09,TCC:JetPie14,EC:CheChuLia18,STOC:DKRRY21}.
Their basic simulation statements fix the target and allow the simulator or predictor to be tailored to that target.
CI-PAC learning instead requires one uniform PPT learner that, from samples, works for every unknown target in the specified concept class, and hence the quantifier is different.
A more detailed comparison is given in \cref{sec:related_work}.

\subsubsection{Feasibility and Impossibility in CI-Learning}

The preceding definitions make the computational relaxation explicit; our main results determine whether it changes what can be learned efficiently and where its limits lie.

\paragraph{Distribution Learning}

Cryptographic primitives are known to yield distributions that are hard to learn.
In particular, the existence of OWFs implies that the class of $\mathbf{P/poly}$-samplable distributions is not learnable in general~\cite{ACM:KMRRSS94}.
Our first result shows, under a stronger assumption, that standard distribution learning can fail even when the target sampler is uniform.

\taiga{I changed this paragraph.}
We assume the existence of OWFs secure against PPT adversaries with
access to an oracle for Statistical Difference, a complete problem for
statistical zero knowledge ($\mathbf{SZK}$)~\cite{SahaiVadhan03}.
Our reduction uses this oracle to test whether the learner's output
distribution is close to or far from the output distribution of a
pseudorandom generator.
The oracle separation of Bitansky, Degwekar, and Vaikuntanathan gives
limited evidence for the plausibility of this nonstandard
assumption~\cite{C:BitDegVai17}. They construct a relativized setting
in which one-way permutations remain secure against PPT adversaries
with access to an oracle for the relativized Statistical Difference
problem. This separation rules out broad fully black-box arguments
showing that $\mathbf{SZK}$-oracle access must break one-wayness,
while leaving the standard-model question open.

\begin{theorem}[Restated in \cref{thm:SI-Dist-Hard}]\label{inf:hardness_dist_learn}
Suppose that there exist OWFs secure against PPT adversaries with $\mathbf{SZK}$ oracles.
Then, there exists a uniformly PPT-samplable distribution that is hard to learn.
\end{theorem}

Thus, uniform generation alone does not make the target learnable under the standard statistical requirement.
The situation changes when the learner is required only to reproduce the target up to computational indistinguishability.

\begin{theorem}[Restated in \cref{thm:CI_Learning}]
\label{inf:feasible_ci_dist_learn}
Every uniformly PPT-samplable distribution $\cD$ is CI-distribution-learnable.
\end{theorem}

Combining \cref{inf:hardness_dist_learn,inf:feasible_ci_dist_learn} gives a strict separation between standard distribution learning and CI-distribution learning under the cryptographic assumption.
The positive result applies to every time-bounded family of uniform samplers and requires no cryptographic assumption.

The next question is whether the same conclusion extends from uniform samplers to non-uniform samplers.
Here the answer is negative under the standard assumption that OWFs exist.

\begin{proposition}[Restated in \cref{prop:owf_ci_dist}]
Suppose that OWFs exist.
Then, there exists a family $\{\cD_n\}_{n\in\N}$ of $\mathbf{P/poly}$-samplable distributions that is not CI-distribution-learnable.
\end{proposition}

Consequently, the computational relaxation makes every uniformly PPT-samplable distribution learnable, but it does not make every $\mathbf{P/poly}$-samplable distribution learnable.
This identifies the uniformity of the target sampler as a substantive boundary for our general distribution-learning theorem.

\paragraph{PAC Learning}

The PAC setting exhibits the same pattern.
It is known that the existence of OWFs implies that the class of $\mathbf{P/poly}$-functions is not learnable in general~\cite{ACM:Valaint84}. 
We first show that if we consider randomized target algorithms whose outputs have polynomial length, then even a family of uniform algorithms is hard to learn under the existence of public-key encryption (PKE).

\begin{theorem}[Restated in \cref{thm:PKE}]\label{inf:hardness_PAC_learn}
Suppose that infinitely-often\footnote{Infinitely-often variants of cryptographic primitives are identical to their standard versions except that they have a weaker security guarantee. Standard cryptographic primitives require that for all adversaries there exists an input length $N$ such that for all $n \geq N$ the adversary fails to break security with high probability. Infinitely-often primitives require that for any adversary there exists an infinite collection of input lengths $n$ on which the adversary fails to break security with high probability. Breaking a standard cryptographic primitive only requires an adversary which succeeds infinitely-often, while breaking an infinitely-often primitive requires an adversary that breaks security for all $n \geq N$} PKE exists.
Then, there exists a family of uniform PPT algorithms with polynomial-length outputs that is not PAC-learnable.
\end{theorem}

As in distribution learning, replacing the statistical requirement with computational indistinguishability changes the conclusion.

\begin{theorem}[Restated in \cref{thm:multiple_bit}]\label{inf:feasible_CI_PAC_learn}
Every time-bounded family of uniform randomized algorithms with polynomial-length outputs is CI-PAC-learnable.
\end{theorem}

Together, \cref{inf:hardness_PAC_learn,inf:feasible_CI_PAC_learn} give a second separation: under infinitely-often PKE, a uniform target class can fail to be PAC-learnable while remaining CI-PAC-learnable.
The feasibility theorem holds for every input distribution, including distributions that are not efficiently samplable.

Finally, the uniform feasibility theorem cannot in general be extended to non-uniform target algorithms.

\begin{proposition}[Restated in Proposition~\ref{thm:PAC_OWF_non_uniform}]\label{inf:PAC_OWF_non_uniform}
Suppose that infinitely-often OWFs exist.
Then, there exists a family $\cC=\{\cC_n\}_{n\in\N}$ of randomized $\mathbf{P/poly}$ algorithms with polynomial-length outputs that is not CI-PAC-learnable.
\end{proposition}

The distribution-learning and PAC-learning results therefore tell a common story.
For uniform time-bounded targets, computational indistinguishability is weak enough to permit a universal learner, even though the corresponding statistical learning problem can remain cryptographically hard.
For non-uniform target classes, cryptographic information can be placed in the advice, and the general feasibility statements fail.

\subsubsection{Other Feasibility Results}

Beyond the main theorems, we obtain several complementary results that refine the boundary of CI-learning.
We consider advice-taking distinguishers, access to the learner's training samples, and single-bit target outputs.

\paragraph{Security against a Large Fraction of Non-Uniform Algorithms}

Our main feasibility theorems guarantee security against every uniform time-bounded distinguisher.
A natural intermediate question is whether a meaningful guarantee can also be obtained for a distinguisher that receives non-uniform advice.
For any fixed advice-taking distinguisher, we construct a learner whose distinguishing gap is small for all but a $1/\delta(n)$ fraction of the advice strings.
In the distribution-learning result, the distinguisher may additionally receive the training samples used by the learner.

\begin{proposition}[Restated in Propositions~\ref{thm:PAC_large_fraction} and \ref{prop:CI_PAC_many}]\label{inf:large_fraction_non_uniform}
Let $\alpha$ and $\delta$ be arbitrary polynomials.
Every time-bounded family of uniform randomized samplers admits an efficient learner whose distinguishing gap is at most $1/\alpha(n)$ for at least a $1-1/\delta(n)$ fraction of the advice strings of any fixed time-bounded advice-taking distinguisher.
The analogous guarantee holds for CI-PAC learning of every time-bounded family of uniform randomized algorithms with polynomial-length outputs, for every input distribution.
\end{proposition}

This is an average-over-advice guarantee rather than security against every advice string.

\paragraph{Distinguisher Access to the Training Samples}

In the basic CI-PAC experiment, the distinguisher receives the fresh input and its corresponding learned or genuine output, but not the labeled samples used by the learner.
We do not know whether our general feasibility theorem continues to hold when the distinguisher also receives these samples and the input distribution is arbitrary.
When the input distribution is efficiently samplable, however, feasibility holds even in this stronger experiment.

\begin{proposition}[Restated in Proposition~\ref{thm:realizable_PAC}]\label{inf:training_sample_access}
Let $\cC$ be any time-bounded family of uniform randomized algorithms with polynomial-length outputs, and let $\cD_n$ be any uniformly efficiently samplable input distribution.
Then, $\cC$ is CI-PAC-learnable even when the uniform time-bounded distinguisher is given the exact labeled training samples used by the learner.
\end{proposition}

Thus, efficient samplability of the input distribution allows the restriction on the distinguisher's view to be removed.

\paragraph{CI-PAC Learning with Single-Bit Outputs}

The preceding CI-PAC feasibility theorem for polynomial-length outputs assumes that the target algorithms are uniform, and Proposition~\ref{inf:PAC_OWF_non_uniform} shows that the assumption cannot be removed in general.
The situation changes when the target has a single-bit output.
In this case, the uniformity and efficiency restrictions on the target can be removed entirely.

\begin{proposition}[Restated in Proposition~\ref{thm:single_bit_against_uniform_2}]\label{inf:single_bit_uniform}
Every class of randomized algorithms with single-bit outputs is CI-PAC-learnable against uniform time-bounded distinguishers.
This includes classes of potentially inefficient target algorithms.
\end{proposition}

The proof relies on leakage simulation lemma~\cite{CCC:LucMadSal09,TCC:JetPie14,EC:CheChuLia18,STOC:DKRRY21} and first obtains a target-dependent simulator from a leakage simulation lemma and then uses a universal emulation procedure to obtain one sample-based learner for the entire target class.

We note that the uniformity of the distinguisher remains essential.
Assuming infinitely-often OWFs, we obtain an impossibility result even for deterministic single-bit targets of polynomial circuit size.

\begin{proposition}[Restated in Proposition~\ref{thm:impossibility_non_uniform}]\label{inf:single_bit_non_uniform}
Suppose that infinitely-often OWFs exist.
Then, there exists a family of polynomial-size circuits with single-bit outputs that is not CI-PAC-learnable against non-uniform polynomial-size distinguishers.
\end{proposition}

Together, these results identify two further boundaries for CI-PAC learning: the output length of the target and the uniformity of the distinguisher.
They also explain why the large-fraction guarantee in Proposition~\ref{inf:large_fraction_non_uniform} does not extend to security against every advice string.

\subsection{Related Work}\label{sec:related_work}

\paragraph{Cryptography and Learning.}

The connection between cryptography and the hardness of learning has been recognized since the early development of computational learning theory.
Valiant observed that cryptographic pseudorandomness creates barriers to learning; in particular, the existence of PRFs implies that the class of $\mathbf{P}/\mathbf{poly}$ circuits is not efficiently PAC-learnable~\cite{ACM:Valaint84,JACM:GolGolMic86}.
Subsequent work obtained hardness results for more restricted concept classes under additional or more structured cryptographic assumptions, including Boolean formulae, deterministic finite automata, constant-depth threshold and monotone circuits, CNF and DNF formulae, intersections of halfspaces, and shallow ReLU networks; some of these results hold under fixed example distributions or even in the presence of membership queries~\cite{STOC:KeaVal89,STOC:AngKha91,STOC:Kharitonov93,FOCS:ABX08,FOCS:KliShe06,ToC:DacEtAl09,COLT:DV21}.
Kearns et al.\ established an analogous barrier for distribution learning: assuming OWFs, the class of distributions generated by polynomial-size circuits cannot be efficiently learned with either an evaluator or a generator~\cite{ACM:KMRRSS94}.
Later work obtained cryptographic lower bounds for more structured generative- and density-modeling problems, including DDH- and weak-PRF-based distribution classes and output distributions of restricted circuit families~\cite{Quantum:SweSeiHanEis21,PRA:PirSweEisSei23,PRL:HinscheEtAl23}.
Nevertheless, in the standard PAC-learning and distribution-learning settings, these lower bounds concern circuit- or key-indexed target classes.
To the best of our knowledge, our results are the first to show the hardness of learning uniform algorithms.

A complementary line of work derives learning algorithms from the non-existence of cryptographic primitives.
Blum, Furst, Kearns, and Lipton related the non-existence of OWFs to efficient learning in an average-case PAC formulation; Naor and Rothblum showed that efficiently constructible adaptively changing distributions are efficiently learnable when infinitely-often OWFs do not exist~\cite{C:BluFurKeaLip93,ACM:NR06}.
Nanashima subsequently characterized variants of average-case and heuristic PAC learnability through auxiliary-input and infinitely-often OWFs, while Hirahara and Nanashima developed a universal inductive-inference framework that yields learning algorithms for adaptively changing distributions, agnostic learning, and distribution learning under the non-existence of infinitely-often OWFs~\cite{COLT:Nanashima20,COLT:Nanashima21,FOCS:HirNana23}.

These results retain a statistical learning criterion and obtain efficient learning under the non-existence of cryptographic primitives. However, such assumptions are widely believed not to hold in practice, making it unclear what implications these results have for learning in realistic settings.
Our positive results take a different approach.
We make no assumption that OWFs or other cryptographic primitives do not exist; instead, we relax the learning objective from statistical approximation to computational indistinguishability.
Under this relaxation, we unconditionally construct efficient learners for every uniformly PPT-samplable distribution and every time-bounded family of uniform randomized algorithms with polynomial-length outputs.

\paragraph{Outcome Indistinguishability and Leakage Simulation}
The leakage simulation lemma considers a fixed joint sampler that outputs an input $x$ and a short leakage value $b$.
It constructs an efficient simulator, which may depend on that sampler, such that the joint distributions $(x,b)$ and $(x,\mathsf{Sim}(x))$ cannot be distinguished by the prescribed class of distinguishers~\cite{CCC:LucMadSal09,TCC:JetPie14,EC:CheChuLia18}.
Outcome indistinguishability (OI) generalizes this viewpoint by organizing several notions according to how much access a distinguisher has to the predictor~\cite{STOC:DKRRY21}.

The OI work also explains how empirical estimates from labeled samples can replace exact expectations in the construction.
Accordingly, No-Access OI can be read as implicitly considering a learning task close to single-bit CI-PAC learning.
Subsequent work makes the sample complexity of OI explicit and characterizes it through metric entropy and related complexity measures~\cite{ALT:HuPeaRei22}.
The distinction relevant to our work is computational: the basic OI guarantee fixes the target distribution and permits a target-dependent predictor, while its principal feasibility bounds are stated in terms of predictor circuit size.
Constructing the predictor requires finding a distinguisher with non-negligible advantage.
For a class containing all circuits of a given polynomial size, the existence of a small predictor circuit does not by itself give one uniform polynomial-time learner that constructs the predictor from samples for every unknown target.

Later work extends OI from binary outcomes to general discrete and continuous outcome spaces and provides generic learning procedures for generative outcome models~\cite{ALT:DKRRY22}.
Those procedures require an appropriate representation of the outcome distributions, the ability to sample and reweight them, and a method for finding a distinguishing test when one exists.
Consequently, the general OI formalism does not by itself imply our feasibility theorem for all uniform target algorithms with polynomial-length outputs and all uniform time-bounded distinguishers.
Further connections between OI, loss minimization, omniprediction, and multicalibration have also been developed~\cite{ITCS:GHKRW23,STOC:CasDwoVad24}.

Our single-bit result uses the target-dependent simulation theorem as one component and adds a uniform search-and-validation step.
This yields one uniform polynomial-time learner that works from samples for every randomized single-bit target against uniform time-bounded distinguishers, including inefficient targets.
By contrast, our distribution-learning and polynomial-output CI-PAC theorems use a universal enumeration-and-testing method and do not follow from leakage simulation or OI.

\subsection{Technical Overview}

The common idea behind our main feasibility results is inspired by universal emulation~\cite{STOC:Levin85,TCC:HKNY24} and learning~\cite{Yatracos85} and testing~\cite{CGGHHM26} based on distribution distinguishers.
We describe it through the CI-distribution-learning theorem, \cref{inf:feasible_ci_dist_learn}, and then explain \cref{inf:hardness_dist_learn,inf:hardness_PAC_learn}, which shows the lower bounds for standard learning.

\paragraph{CI-Distribution Learning for Uniform Samplers.}

Our starting point is the minimum-distance estimator of Yatracos~\cite{Yatracos85}, which can be viewed as a learning algorithm based on distribution distinguishers.
Suppose that the target distribution belongs to a finite family of candidate distributions.
For every pair of candidates $D_i$ and $D_j$, the Yatracos algorithm considers the distinguisher $\mathsf{Dis}_{i,j}$ that, on input $x$, outputs $1$ if $D_i$ assigns a larger probability to $x$ than $D_j$ does.
This is an optimal statistical distinguisher between $D_i$ and $D_j$: the difference between its acceptance probabilities under the two candidates is exactly their statistical distance.
The learner estimates the acceptance probabilities of these distinguishers under the target using samples and selects a candidate whose acceptance probabilities are close to those of the target for all such tests.
Since every pair of statistically far candidates is separated by its corresponding distinguisher, the selected candidate is statistically close to the target.
Thus, the Yatracos estimator follows a general distinguisher-based learning strategy: construct tests that separate candidate distributions and use target samples to find a candidate that passes all of them.

Directly implementing this strategy for distributions specified by PPT samplers may require unbounded computation.
Given descriptions of two samplers and an output $x$, the distinguisher must determine which sampler assigns a larger probability to $x$.
Although samples from the two candidates can be generated efficiently, computing their probabilities at $x$ may require enumerating all their random coins.

The relaxation from statistical distance to computational indistinguishability suggests a natural way to overcome this difficulty.
For CI-distribution learning, the learner need not consider the computationally unbounded optimal distinguisher for every pair of candidates.
It suffices to ensure that no distinguisher within the prescribed running-time bound separates the selected candidate from the target.
Accordingly, we replace the Yatracos class of pairwise likelihood-comparison tests with the class of all time-bounded distinguishers.
For each candidate and each such distinguisher, the learner estimates the difference between the distinguisher's acceptance probabilities on samples from the candidate and the target.
These acceptance probabilities can be estimated simply by running the distinguisher, without evaluating the probability that either sampler assigns to any particular output.

Our learner can therefore be viewed as a computational generalization of the Yatracos estimator: it retains the same strategy of selecting a candidate that passes a family of distinguishing tests, but adapts the test family to computational indistinguishability.
This viewpoint also recovers the original statistical estimator when the running-time restriction on the distinguishers is removed.
Thus, the distinction between the two learners lies in the computational power of the distinguishers used to compare the candidates with the target.

We implement this idea through universal enumeration.
Let $U$ be a universal Turing machine.
For security parameter $n$, the learner enumerates descriptions
\[
\Pi_{\mathsf{candidate}},
\Pi_{\mathsf{pre}},
\Pi_{\mathsf{Dis}}
\in\bit^{\leq\log n},
\]
representing a candidate sampler, a sampler for the presamples given to the distinguisher, and a distinguisher, respectively.
There are fewer than $2n$ descriptions of each type, so only polynomially many triples need to be considered.
For each triple, the learner estimates the distinguishing gap
\begin{align*}
&\Delta_{\Pi_{\mathsf{pre}},\Pi_{\mathsf{Dis}}}
(\Pi_{\mathsf{candidate}})
\
\\
&:=
\Pr\left[
1\la U^{t_{\mathsf{Dis}}(n)}
\left(\Pi_{\mathsf{Dis}},\{X_i\}_{i\in[s(n)]},x^*\right):
\begin{array}{l}
\{X_i\}_{i\in[s(n)]}
\la U^{t_c(n)}(\Pi_{\mathsf{pre}})^{\otimes s(n)},\
\itcsonly{\\}x^*\la U^{t_c(n)}(\Pi_{\mathsf{candidate}})
\end{array}
\right]
\
\\
&\quad-
\Pr\left[
1\la U^{t_{\mathsf{Dis}}(n)}
\left(\Pi_{\mathsf{Dis}},\{X_i\}_{i\in[s(n)]},x\right):
\begin{array}{l}
\{X_i\}_{i\in[s(n)]}
\la U^{t_c(n)}(\Pi_{\mathsf{pre}})^{\otimes s(n)},\
\itcsonly{\\}x\la c(1^n)
\end{array}
\right].
\end{align*}
The first probability can be estimated by executing the enumerated programs, whereas the second is estimated using samples from the target.
The learner selects the lexicographically first candidate whose estimated absolute gap is small for every enumerated presample sampler and distinguisher.

Uniformity of the target guarantees that such a candidate exists.
Since $c$ is a fixed uniform sampler, its program has a constant-length description and is therefore included in $\bit^{\leq\log n}$ for all sufficiently large $n$.
If $\Pi_{\mathsf{candidate}}$ describes $c$, then the two experiments defining the gap are identically distributed, and hence
\[
\Delta_{\Pi_{\mathsf{pre}},\Pi_{\mathsf{Dis}}}
(\Pi_{\mathsf{candidate}})=0
\]
for every enumerated
$\Pi_{\mathsf{pre}}$ and $\Pi_{\mathsf{Dis}}$.
Moreover, for all sufficiently large $n$, the enumeration also contains the descriptions of the actual target sampler used to generate the presamples and every fixed uniform distinguisher within the prescribed running-time bound.
It therefore suffices to show that the candidate selected from the empirical estimates has small true gap for all the enumerated tests.

At first sight, it seems enough to estimate all the distinguishing gaps
accurately and select a candidate that passes every test. In fact, if
the choice among candidates with small true gaps were independent of the
training samples, then the training samples given to the distinguisher
would still have distribution $c(1^n)^{\otimes s(n)}$ even after
conditioning on the choice of a particular candidate $\pi$. Under this
conditioning, the learner would output a fresh sample from $\pi$, so
the distinguisher would see the same experiment as if $\pi$ had been
fixed in advance. We could therefore apply the bound for each fixed
candidate and then average over the learner's choice of $\pi$ to obtain
the same bound on the learner's distinguishing gap. The difficulty is
that the distinguisher receives the same training samples that the
learner uses to select its candidate. Hence, the independence required
by this argument is not guaranteed, and we cannot apply the bound for
a fixed candidate directly. The original selection rule may still
satisfy the learning guarantee, although we did not find a proof.

We therefore modify the selection rule so that, with high probability,
the learner's choice agrees with one made independently of the training
samples. The learner draws a random threshold independently of its
training samples and selects the lexicographically first candidate for
which the absolute value of every estimated gap is at most the
threshold. For the analysis, consider the candidate selected using the
same threshold and the true gaps. This candidate is determined by the
target distribution and the threshold alone, so it is independent of the
learner's training samples. If the learner always selected this
candidate, the bound from the preceding paragraph would apply directly
to the learner's distinguishing gap. We draw the threshold uniformly
from a sufficiently large set of well-separated values. With high
probability, for every candidate, the distance between the threshold
and the largest absolute value of its true gaps exceeds the estimation
error. On this event, using the estimated gaps preserves the set of
candidates that pass, so the learner selects the same candidate as it
would using the true gaps.

Our other feasibility results use the same enumeration-and-testing framework.
The CI-PAC learner enumerates conditional output samplers and tests the resulting joint distributions.
The variants in which the distinguisher receives the training samples use the same stable-selection argument, while the guarantees for most advice strings require estimating a second moment.
For arbitrary single-bit targets, we instead combine a leakage simulation lemma with universal search and empirical validation.
We refer to the corresponding proofs for these modifications.

\paragraph{Hardness of Learning Uniform Samplers.}
To prove \cref{inf:hardness_dist_learn}, we use a PRG rather than the
PRF construction commonly used to prove lower bounds for distribution
learning~\cite{ACM:KMRRSS94,FOCS:HirNana23}.
The standard PRF-based construction considers, for a fixed PRF key
$k$, the sampler $D_k$ that samples $r$ uniformly at random and outputs
$(r,f_k(r))$.
This construction has an important property: the quality of a purported
learner output can be efficiently tested using oracle access to $f_k$.
Indeed, if a hypothesis statistically simulates $D_k$, then its outputs $(r^*,b)$
must satisfy the relation $b=f_k(r^*)$ with high probability.
On the other hand, when the oracle is a truly random function, no
efficient learner given only polynomially many samples can reproduce
this relation on sufficiently many fresh inputs.
This yields the standard PRF-based hardness argument.

The fixed key $k$, however, is hardwired into $D_k$.
Consequently, $D_k$ is naturally a $\mathbf{P/poly}$ sampler rather
than a uniform PPT sampler.
To extend this argument to uniform samplers, one would need a uniform
analogue of $D_k$ whose output distribution remains efficiently
verifiable.
A standard PRF or PRG does not appear to provide such a construction:
a uniform sampler cannot hardwire an independently chosen secret key,
and the output distribution of a PRG does not have an efficiently
testable relation analogous to $b=f_k(r)$.
Thus, the standard PRF argument does not directly establish the
hardness of learning uniform PPT samplers.

We overcome this difficulty by replacing the efficiently testable
relation in the PRF construction with a generic test of statistical
distance.
More precisely, we assume a PRG that is secure against
$\mathbf{PPT}^{\mathbf{SZK}}$ adversaries.
Since Statistical Difference is complete for
$\mathbf{SZK}$~\cite{SahaiVadhan03}, an $\mathbf{SZK}$ oracle can
determine whether the distribution generated by the learner's output
is close to the PRG output distribution or to the uniform distribution.
Therefore, if a single PPT learner could statistically learn every
uniform PPT sampler, we could run it on samples drawn either from the
PRG output distribution or from the uniform distribution and use the
$\mathbf{SZK}$ oracle to determine which distribution its output
simulates.
After a standard hybrid argument accounting for the polynomially many
samples given to the learner, this would yield a
$\mathbf{PPT}^{\mathbf{SZK}}$ distinguisher for the PRG, contradicting
the assumed security.

\paragraph{Hardness of PAC Learning for Uniform Targets}

For \cref{inf:hardness_PAC_learn}, the target itself must remain a uniform PPT algorithm while the information needed to identify its output distribution remains hidden from the learner.
Public-key encryption provides this interface: the public key permits efficient sampling of ciphertexts, whereas the secret key permits the reduction to inspect what the learner's output encrypts.

For $b\in\bit$, define
\[
c_b(\pk,m):=\Enc\left(\pk,m\oplus b\cdot 1^n\right).
\]
The two target algorithms are uniform.
Training examples for $c_b$ contain fresh public keys, messages, and encryptions of either the messages or their bitwise complements.
If a standard PAC learner statistically reproduces $c_b$ on a fresh input $(\pk,m)$, then its output must decrypt to $m\oplus b\cdot 1^n$ with high probability.
Indeed, an unbounded statistical test can recover a secret key consistent with $\pk$, decrypt the output, and distinguish the two plaintexts.

An IND-CPA adversary uses challenge ciphertexts as the learner's training labels.
For the fresh test input it generates its own key pair, runs the learner, and decrypts the learner's output with the known secret key.
The decrypted plaintext reveals the hidden challenge bit with noticeable advantage.
The training experiment uses polynomially many independently generated public keys with a common challenge bit; a standard hybrid argument reduces this to the usual single-key, single-challenge IND-CPA experiment with non-negligible advantage.
This contradicts the assumed security of PKE and proves the PAC-learning lower bound.

%% file: Sec_Preliminaries.tex
\section{Preliminaries}

Here we introduce basic notations and mathematical tools used in this paper.
We denote by $x \chosen X$ an element from a finite set $X$ chosen uniformly at random,
and $y \gets \algo{A}(x)$ denotes assigning to $y$ the output of a
probabilistic or deterministic algorithm $\algo{A}$ on an input $x$. When
we want to explicitly denote that $\algo{A}$ uses randomness $r$, we write $y \gets
\algo{A}(x;r)$. When $D$ is a distribution, $x \chosen D$ denotes sampling
an element from $D$. The notation $\{y_i\}_{i\in[N]}\la\cA(x)^{\otimes N}$
means that $\cA$ is run on input $x$ independently $N$ times, and $y_i$ is
the $i$th result. Let $[\ell]$ denote the set of integers $\{1, \cdots,
\ell \}$, and $y \seteq z$ denote that $y$ is set, defined, or substituted
by $z$. For a string $s \in \zo{\ell}$, $s[i]$ and $s_i$ denotes $i$-th bit
of $s$.
PPT stands for probabilistic polynomial time.
A function $f: \N \ra \R$ is a negligible function if for any constant $c$, there exists $n_0 \in \N$ such that for any $n>n_0$, $f(n) < n^{-c}$. We write $f(n) \leq \negl(n)$ to denote $f(n)$ being a negligible function.
The statistical distance between two distributions $\cD$ and $\cC$ is given by $\mathsf{SD}(\cD,\cC)\seteq \frac{1}{2}\sum_{x}\abs{\Pr[x\la\cD]-\Pr[x\la\cC]}$.
For an integer $n\in\mathbb{N}$, we write $\{0,1\}^{\le n}$ for the set of all binary strings of length at most $n$.

Throughout this work, we consider a fixed universal Turing machine $\mathcal{U}$. For $t\in\mathbb{N}$, let $\mathcal{U}^t$ denote the machine obtained by truncating the execution of $\mathcal{U}$ after $t$ steps. Given inputs $y$ and $r$, we write $\mathcal{U}^t(y;r)$ for the output of $\mathcal{U}$ on $(y,r)$ when the computation is halted after $t$ steps. When $r$ is sampled uniformly at random, we view $\mathcal{U}^t(y;r)$ as a randomized computation. For brevity, we often omit the randomness $r$ and simply write $\mathcal{U}^t(y)$.

\paragraph{Families of uniform randomized algorithms.}
A uniform randomized algorithm $c$ is a single probabilistic Turing
machine whose description is fixed independently of the security
parameter $n$. A family $\mathcal C$ of uniform randomized algorithms
is a fixed, possibly infinite, collection of such machines. For each
$n\in\mathbb{N}$, we write $\mathcal C_n$ for the collection of the
behaviors of the machines in $\mathcal C$ at security parameter $n$.
In particular, when we fix a target $c\in\mathcal C$, the same machine
$c$ determines its behavior at every security parameter; we do not
allow an unrelated target machine to be chosen separately for each
$n$.

We call $\mathcal C$ a $t_c(n)$-time family if every
$c\in\mathcal C$ runs in time at most $t_c(n)$. Moreover, for every
fixed $c\in\mathcal C$, let $\Pi_c$ be a fixed description of $c$
with respect to the universal Turing machine $U$. Since
$|\Pi_c|$ is independent of $n$, there exists $n_0(c)\in\mathbb{N}$
such that
\[
\Pi_c\in\{0,1\}^{\leq\log n}
\]
for every $n\geq n_0(c)$.

In this work, we will use the following \cref{thm:Hoeffding}.

\begin{theorem}[Hoeffding's inequality]\label{thm:Hoeffding}
Let $X$ be a distribution over $\bit$.
We have
\begin{align*}
\Pr_{ \{x_i\}_{i\in[s(n)]} \la X^{\otimes s(n) }}\left[\abs{\Pr[1\la X] -\frac{1}{s(n)}\sum_{i\in[s(n)]}x_i}\leq 1/\epsilon(n) \right]\geq 1-2\exp(\frac{-s(n)}{\epsilon(n)^2})
\end{align*}
for all $n\in\N$.
\end{theorem}

\subsection{Complexity Classes}

\begin{definition}[Statistical Zero Knowledge]
We say that a promise problem
$A=(A_{yes},A_{no})$ is in $\mathbf{SZK}$ if there exist a PPT
verifier $\cV$ and a possibly computationally unbounded prover $\cP$
such that the following conditions hold:
\begin{description}
\item[Completeness:]
For every $x\in A_{yes}$,
\begin{align*}
\Pr\left[
1\la\langle\cP,\cV\rangle(x)
\right]
\geq
1-\negl(\abs{x}).
\end{align*}

\item[Soundness:]
For every $x\in A_{no}$ and every possibly computationally
unbounded prover $\cP^*$,
\begin{align*}
\Pr\left[
1\la\langle\cP^*,\cV\rangle(x)
\right]
\leq
\negl(\abs{x}).
\end{align*}

\item[Statistical zero knowledge:]
For every PPT verifier $\cV^*$, there exists a PPT simulator
$\mathsf{Sim}_{\cV^*}$ such that, for every $x\in A_{yes}$,
\begin{align*}
\mathsf{SD}\left(
\mathsf{view}_{\cP,\cV^*}(x),
\mathsf{Sim}_{\cV^*}(x)
\right)
\leq
\negl(\abs{x}).
\end{align*}
Here, $\mathsf{view}_{\cP,\cV^*}(x)$ denotes the random variable
consisting of the internal randomness of $\cV^*$ and the sequence of
messages received by $\cV^*$ during its interaction with $\cP$ on
common input $x$.
\end{description}
The probabilities above are taken over the internal randomness of
the indicated prover and verifier.
\end{definition}

\begin{definition}[Statistical Difference]
The Statistical Difference promise problem
$\mathsf{SD}=(\mathsf{SD}_{yes},\mathsf{SD}_{no})$ is defined as
follows. A valid instance is a pair $(C,D)$ of polynomial-size
randomized sampling circuits having the same output length. We write
$\mathsf{SD}(C,D)$ for the statistical distance between the output
distributions obtained by running $C$ and $D$ with independent
uniformly random tapes. Then
\begin{align*}
\mathsf{SD}_{yes}
&:=
\left\{
(C,D):
\mathsf{SD}(C,D)\geq\frac{2}{3}
\right\},
\\
\mathsf{SD}_{no}
&:=
\left\{
(C,D):
\mathsf{SD}(C,D)\leq\frac{1}{3}
\right\}.
\end{align*}
Instances $(C,D)$ satisfying
\begin{align*}
\frac{1}{3}
<
\mathsf{SD}(C,D)
<
\frac{2}{3}
\end{align*}
are outside the promise.

An $\mathsf{SD}$ oracle returns $1$ on every instance in
$\mathsf{SD}_{yes}$ and returns $0$ on every instance in
$\mathsf{SD}_{no}$. Its behavior on inputs outside the promise is
arbitrary.
\end{definition}

\begin{definition}[Statistical Difference oracle]
A Statistical Difference oracle is a total function
\[
\mathcal{O}_{\mathsf{SD}}:\{0,1\}^*\to\{0,1\}
\]
such that, for every valid encoding of a pair $(C,D)$ of
sampling circuits with the same output length,
\[
\mathcal{O}_{\mathsf{SD}}(C,D)=
\begin{cases}
1 & \text{if } \mathsf{SD}(C(U),D(U))\geq 2/3,\\
0 & \text{if } \mathsf{SD}(C(U),D(U))\leq 1/3.
\end{cases}
\]
No condition is imposed when
\[
1/3 < \mathsf{SD}(C(U),D(U)) < 2/3,
\]
or when the input is not a valid encoding. Thus,
$\mathcal{O}_{\mathsf{SD}}$ is a total completion of the
promise problem $\mathsf{SD}$.
\end{definition}

Throughout the paper, whenever we consider oracle algorithms,
we fix one Statistical Difference oracle
$\mathcal{O}_{\mathsf{SD}}$ as above.
All algorithms and security experiments use this same fixed
completion. Since $\mathsf{SD}$ is complete for $\mathbf{SZK}$,
we refer to access to $\mathcal{O}_{\mathsf{SD}}$ as access to
an SZK oracle.

\begin{theorem}[\cite{SahaiVadhan03}]\label{thm:SD_SZK}
    $\mathbf{SD}$ is complete problem for $\mathbf{SZK}$.
\end{theorem}

\subsection{Cryptographic Tools}
\paragraph{Cryptographic Primitives related to One-Way Functions}

\begin{definition}[One-Way Functions (OWFs) secure against PPT adversaries with $\mathbf{SZK}$-oracles]\label{def:OWFs}
    A function $f:\bit^*\to\bit^*$ that is computable in classical
    deterministic polynomial-time is an one-way function
    (OWF) secure against PPT adversaries with $\mathbf{SZK}$-oracles if for all PPT algorithms $\cA$ with any $\mathbf{SZK}$-oracle and for any polynomial $p$, 
    we have
    \begin{align*}
    \Pr[f(x')=f(x): x\gets\bit^{n}, x'\gets\cA^{\mathcal{O}_{\mathbf{SD}}}(1^{n},f(x))] \le\frac{1}{p(n)}
    \end{align*}
    for all sufficiently large $n\in\N$.
\end{definition}

\begin{definition}[Pseudorandom-Generators (PRGs) secure against PPT adversaries with $\mathbf{SZK}$-oracles]\label{def:PRG}
A pseudorandom-generator (PRGs) secure against PPT adversaries with $\mathbf{SZK}$-oracle is a deterministic polynomial-time algorithm $G_n:\bit^{n}\ra\bit^{\ell(n)}$, where $\ell$ is a fixed polynomial with $\ell(n)>n$ for all $n\in\N$, such that for all PPT algorithms $\cA$ with any $\mathbf{SZK}$-oracle, we have
\begin{align*}
\abs{\Pr[1\la\cA^{\mathcal{O}_{\mathbf{SD}}}(G_{n}(r)): r\la\bit^{n}]
-\Pr[1\la\cA^{\mathcal{O}_{\mathbf{SD}}}(x): x\la\bit^{\ell(n)} ]}\leq \negl(n)
\end{align*}
for all sufficiently large $n\in\N$.
\end{definition}

\begin{theorem}[\cite{SIAMCOMP:HILL99}]
PRGs exist if and only if OWFs exist.
\end{theorem}

We observe that the same construction can be applied if we consider adversaries with $\mathbf{SZK}$-oracles.
\begin{proposition}\label{prop:prg_owf}
PRGs secure against PPT adversaries with $\mathbf{SZK}$-oracles exist if and only if OWFs secure against PPT adversaries with $\mathbf{SZK}$-oracles exist.
\end{proposition}

\begin{definition}[Pseudorandom-Functions (PRFs)]\label{def:PRF}
A pseudorandom-function is a family of polynomially computable functions $\{\mathsf{F}_{K}:\bit^{\ell_1}\ra\bit^{\ell_2}\}_{K\in\bit^{n},n\in\N}$, where $\ell_1$ and $\ell_2$ are polynomials of $n$, such that for any PPT algorithms, we have
\begin{align*}
\abs{\Pr[1\la \cA^{\mathsf{F}_K(\cdot)}(1^n) :K\la\bit^{n}]-\Pr[1\la\cA^{\mathsf{R}(\cdot)}(1^n):\mathsf{R}\la \cU ]}\leq \negl(n),
\end{align*}
where $\cU$ is the set of all functions from $\bit^{\ell_1}\ra\bit^{\ell_2}$.
\end{definition}

\begin{theorem}[\cite{C:GolGolMic84,SIAMCOMP:HILL99}]
PRFs exist if and only if OWFs exist.
\end{theorem}

\begin{definition}[Digital Signature]
A digital signature is a set of algorithms $(\Gen,\Sign,\Vrfy)$ such that
\begin{description}
\item[$\Gen(1^n)$:] It is a PPT algorithm that, on input the security parameter $n\in\N$, outputs a signing key $\sk$, and a verification key $\vk$. 
\item[$\Sign(\sk,m)$:] It is a PPT algorithm that, on input $\sk$ and a message, outputs a signature $\sigma$.
\item[$\Vrfy(\vk,m,\sigma)$:] It is a PPT algorithm that, on input $\vk$ and $\sigma$, outputs $1/0$. 
\end{description}
We require the following correctness and weak EUF-CMA security:
\begin{description}
\item[Correctness:]For any message $m$, we have
\begin{align*}
\Pr[
1\la \Vrfy(\vk,m,\sigma)
:
\begin{array}{ll}
     &  (\sk,\vk)\la \keygen(1^n) \\
     &  \sigma\la \Sign(\sk,m)
\end{array}
]\geq 1-\negl(n).
\end{align*}
\item[Weak EUF-CMA security:]For any PPT adversary $\cA$, we have
\begin{align*}
\Pr[
m^*\notin\cQ
\wedge
1\la \Vrfy(\vk,m^*,\sigma):
\begin{array}{ll}
     &  (\sk,\vk)\la \keygen(1^n) \\
     &  \sigma \la \cA^{\Sign(\sk,\cdot)}(\vk)
\end{array}
]\leq \negl(n),
\end{align*}
where $\cQ$ is the set of message queried by the $\cA$.
\end{description}
\end{definition}

\begin{theorem}[\cite{Book:Goldreich04}]
Weak EUF-CMA secure digital signatures exists if OWFs exist.
\end{theorem}

\paragraph{Public Key Encryption}

\begin{definition}[Public-Key-Encryption]\label{definition:public key}
A public key encryption scheme $\Sigma=(\keygen,\Enc,\Dec)$ is a set of PPT algorithms, a key generation algorithm $\keygen$,
an encryption algorithm $\Enc$ and a decryption algorithm $\Dec$ that works as follows:
\begin{description}
    \item[$\keygen(1^n)\ra (\pk,\sk)$:] The key generation algorithm takes as input the security parameter $1^n$ and outputs a public key $\pk$ and a secret key $\sk$.
    \item[$\Enc(\pk,m) \ra \ct$:] The encryption algorithm takes as input $\pk$ and a plaintext $m$, and outputs a ciphertext $\ct$.
    \item[$\Dec(\sk,\ct) \ra m^\prime \mbox{ or } \bot$:] The decryption algorithm takes as input $\sk$ and $\ct$, and outputs a plaintext $m^\prime$ or $\bot$.
\end{description}
We require that $\Sigma$ satisfies the following two properties:
\begin{description}
 \item[Correctness:]$ $ 
There exists a negligible function $\negl$ such that for any $m\in\Ms$,
\begin{align*}
\Pr\left[
\Dec(\sk,\ct)\ne m
\ :
\begin{array}{ll}
(\pk,\sk)\lrun \keygen(1^n)\\
\ct \lrun \Enc(\pk,m)
\end{array}
\right] 
\le\negl(n).
\end{align*}
\item[IND-CPA Security:] $ $ 
For PPT adversaries $\cA$, we define the following security experiment $\expa{\Sigma,\cA}{ind}{cpa}(n,b)$.
\begin{enumerate}
    \item The challenger generates $(\pk,\sk)\lrun \keygen(1^{n})$, and sends $\pk$ to $\cA$.
    \item $\cA$ sends $(m_0,m_1)\in\cM^2$ to the challenger.
    \item The challenger computes $\ct_b \lrun \Enc(\pk,m_b)$, and sends $\ct_b$ to $\cA$.
    \item $\cA$ outputs $b'\in\bit$. This is the output of the experiment.
\end{enumerate}
We say that the $\Sigma$ is IND-CPA secure if for any PPT adversaries $\cA$, it holds that
\begin{align*}
\advb{\Sigma,\cA}{ind}{cpa}(n) \seteq \abs{\Pr[\expa{\Sigma,\cA}{ind}{cpa}(n,0)=1]  - \Pr[\expa{\Sigma,\cA}{ind}{cpa}(n,1)=1]} \leq \negl(n).
\end{align*}
\end{description}
\end{definition}

%% file: Sec_Form_Dist.tex
\section{Formalization of Computationally-Indistinguishable-Distribution-Learning}\label{sec:CI_Dis_Learn}

\ifitcs\else
\subsection{Existing Definition and Statistically-Indistinguishable-Distribution-Learning}

\begin{definition}[Distribution-Learning]\label{def:dist_learn}
Let $\cD=\{\cD_n\}_{n\in\N}$ be a family of distributions, where each $c\in\cD_n$ outputs $x\in\bit^n$. 
We say that $\cD$ is distribution-learnable with $\alpha$-advantage and $s$-samples if there exists a PPT algorithm $\cL$ such that, for all $c\in\cD_n$, we have
\begin{align*}
\mathsf{SD}\left( \left( \{x_1,...,x_{s(n)}\}_{x_1,...,x_{s(n)}\la c^{\otimes s(n)} } ,\cL(\{x_i\}_{i\in s(n)} )\right) ,\left( \{x_1,...,x_{s(n)+1}\}_{x_1,...,x_{s(n)+1}\la c^{\otimes (s(n)+1)} } \right)  \right)\leq \frac{1}{\alpha(n)}
\end{align*}
for all sufficiently large $n\in\N$.
\end{definition}

In our work, we consider to formalize learning in terms of indistinguishability.
First, we define distribution-learning based on experiment with statistical-indistinguishability, and we call this notion statistically-indistinguishable-distribution-learning (SI-distribution-learning).
Informally, we say that a concept class $\cD$ is SI-distribution-learnable if there exists an efficient learner $\cL$ such that, for all $c \in \cD$, no computationally unbounded distinguisher $\mathsf{Dis}$ can tell apart $\cL$ from $c$ based on their behavior.
A formal definition is given below:
\fi

\begin{definition}[Statistically-Indistinguishable-Distribution-Learning (SI-Distribution-Learning)]\label{def:si_dist_learn}
Let $\cD=\{\cD_n\}_{n\in\N}$ be a family of distributions, where each $c\in\cD_n$ outputs $x\in\bit^n$. 
We say that $\cD$ is SI-distribution-learnable with $\alpha$-advantage and $s$-samples if there exists a PPT algorithm $\cL$ such that, for all $c\in\cD_n$ and all unbounded algorithm $\mathsf{Dis}$, we have
\begin{align*}
&\Bigg|\Pr[ 1\la\mathsf{Dis}(x_1,...,x_{s(n)}, x_{s(n)+1}^*)
:
\begin{array}{ll}
     & x_1,...,x_{s(n)}\la c^{\otimes s(n)} \\
     & x_{s(n)+1}^*\la \cL(x_1,...,x_{s(n)})
\end{array}
]\\
&\hspace{2cm}-
\Pr[
1\la\mathsf{Dis}(x_1,...,x_{s(n)}, x_{s(n)+1})
:
x_1,...,x_{s(n)+1}\la c^{\otimes (s(n)+1)}
]\Bigg| \leq \frac{1}{\alpha(n)}
\end{align*}
for all sufficiently large $n\in\N$.
\end{definition}

\ifitcs\else
The definition~\ref{def:si_dist_learn} is equivalent to the Definition~\ref{def:dist_learn}. Namely, a distribution class $\cD$ is distribution-learnable with $\alpha$-advantage and $s$ samples if and only if it is SI-distribution-learnable with the same parameters.

Although equivalent, SI-distribution-learning provides a more operational view of learning. Rather than defining learning through a specific statistical quantity, it characterizes learning via an experiment: no unbounded distinguisher can distinguish the learner's output from a fresh sample of the target distribution. This gives a clearer operational interpretation of what it means to learn a distribution. Formally, we show the following equivalence.
\fi

\begin{proposition}\label{thm:equivalence_dist}
If $\cL$ is SI-distribution-learner for $\cD$ with $\alpha$-advantage and $s$-samples, then
the $\cL$ is also a distribution-learner for $\cD$ with $\alpha$-advantage and $s$-samples.
The other direction also holds.
\end{proposition}

\begin{proof}[Proof of Proposition~\ref{thm:equivalence_dist}]

We first show that a distribution-learner is also a SI-distribution-learner.
\paragraph{Distribution-Learner is SI-Distribution-Learner.}

We show that if $\cL$ is a distribution learner for $\cD$ with $\alpha$-advantage and $s$-samples, then $\cL$ is also a SI-distribution-learner for $\cD$ with $\alpha$-advantage and $s$-samples. 
Let us define 
\begin{align*}
\cS_{n,x_1,...,x_{s(n)},c} \seteq \left\{x_{s(n)+1}\in\bit^n: \Pr[x_{s(n)+1}\la \cL(x_1,...,x_{s(n)})] >\Pr[x_{s(n)+1} \la c ]  \right\}. 
\end{align*}
Then, we have
\begin{align*}
&\frac{1}{\alpha(n)}\\
&\geq\mathsf{SD}\left( \left( \{x_1,...,x_{s(n)}\}_{x_1,...,x_{s(n)}\la c^{\otimes s(n)} } ,\cL(\{x_i\}_{i\in s(n)} )\right) ,\left(\left( \{x_1,...,x_{s(n)+1}\}_{x_1,...,x_{s(n)+1}\la c^{\otimes (s(n)+1)} } \right) \right)  \right)\\
&=\frac{1}{2}\sum_{x_1,...,x_{s(n)+1}}\Pr[x_1,...,x_{s(n)}\la c^{\otimes s(n)}]\abs{\Pr[x_{s(n)+1} \la \cL(x_1,...,x_{s(n)})]-\Pr[x_{s(n)+1} \la c]}\\
&=\sum_{x_1,...,x_{s(n)}}\Pr[x_1,...,x_{s(n)}\la c^{\otimes s(n)}]\sum_{x_{s(n)+1}\in\cS_{n,x_1,...,x_{s(n)},c} }\left(\Pr[x_{s(n)+1} \la \cL(x_1,...,x_{s(n)})]-\Pr[x_{s(n)+1} \la c]\right).
\end{align*}
Furthermore, for all sufficiently large $n\in\N$, all $c\in\cD_n$, and all algorithms $\mathsf{Dis}$, we have
\begin{align*}
&\Bigg|\Pr[1\la\mathsf{Dis}_{c,\cL}(x_1,...,x_{s(n)}, x_{s(n)+1}^*) :
\begin{array}{ll}
     & x_1,..., x_{s(n)} \la c^{\otimes s(n)} \\
     & x_{s(n)+1}^*\la \cL(x_1,...,x_{s(n)})
\end{array}
]\\
&\hspace{2cm}
-
\Pr[1\la\mathsf{Dis}_{c,\cL}(x_1,...,x_{s(n)}, x_{s(n)+1}) :
 x_1,..., x_{s(n)},x_{s(n)+1} \la c^{\otimes (s(n)+1)} 
]\Bigg|\\
&=\Bigg|\sum_{x_1,...,x_{s(n)}}\Pr[x_1,...,x_{s(n)}\la c^{\otimes s(n)}]\\
&\hspace{2cm}\sum_{x_{s(n)+1}}\Pr[1\la\mathsf{Dis}(x_1,...,x_{s(n)+1})]\left(\Pr[x_{s(n)+1}\la \cL(x_1,...,x_{s(n)})]-\Pr[x_{s(n)+1}\la c]\right)\Bigg|\\
&\leq \sum_{x_1,...,x_{s(n)}}\Pr[x_1,...,x_{s(n)}\la c^{\otimes s(n)}]\sum_{x_{s(n)+1}\in\cS_{n,x_1,...,x_{s(n)},c} }\left(\Pr[x_{s(n)+1} \la \cL(x_1,...,x_{s(n)})]-\Pr[x_{s(n)+1} \la c]\right)\\
&=\mathsf{SD}\left( \left( \{x_1,...,x_{s(n)}\}_{x_1,...,x_{s(n)}\la c^{\otimes s(n)} } ,\cL(\{x_i\}_{i\in s(n)} )\right) ,\left(\left( \{x_1,...,x_{s(n)+1}\}_{x_1,...,x_{s(n)+1}\la c^{\otimes (s(n)+1)} } \right) \right)  \right).
\end{align*}
This completes the proof.

\paragraph{SI-Distribution-Learner is Distribution-Learner.}

In the following, we show that if $\cL$ is a SI-distribution learner for $\cD$ with $\alpha$-advantage and $s$-samples, then $\cL$ is a distribution learner for $\cD$ with $\alpha$-advantage and $s$-samples.

We consider the following unbounded algorithm $\mathsf{Dis}_{c,\cL}$:
\begin{description}
\item[$\mathsf{Dis}_{c,\cL}(x_1,...,x_{s(n)}, x_{s(n)+1})$:]$ $
\begin{enumerate}
\item Take $x_1,...,x_{s(n)}$ and $x_{s(n)+1}$ as input.
\item Compute 
\begin{align*}
\Pr[x_{s(n)+1}\la c ]
\end{align*}
and
\begin{align*}
\Pr[x_{s(n)+1}\la \cL(x_1,...,x_{s(n)})].
\end{align*}
\item If
\begin{align*}
\Pr[x_{s(n)+1}\la \cL(x_1,...,x_{s(n)})]> \Pr[x_{s(n)+1}\la c ],
\end{align*}
then output $1$. Otherwise, output $0$.
\end{enumerate}
\end{description}

For all sufficiently large $n\in\N$, $c\in\cC_n$, we have
\begin{align*}
&1/\alpha(n)\\
&\geq 
\Bigg|\Pr[1\la\mathsf{Dis}_{c,\cL}(x_1,...,x_{s(n)}, x_{s(n)+1}^*) :
\begin{array}{ll}
     & x_1,..., x_{s(n)} \la c^{\otimes s(n)} \\
     & x_{s(n)+1}^*\la \cL(x_1,...,x_{s(n)})
\end{array}
]\\
&\hspace{2cm}
-
\Pr[1\la\mathsf{Dis}_{c,\cL}(x_1,...,x_{s(n)}, x_{s(n)+1}) :
 x_1,..., x_{s(n)},x_{s(n)+1} \la c^{\otimes (s(n)+1)} 
]\Bigg|\\
&=\Bigg|\sum_{x_1,...,x_{s(n)},x_{s(n)+1}^*}\Pr[x_1,...,x_{s(n)} \la c^{\otimes s(n)}]\Pr[x_{s(n)+1}^*\la\cL(x_1,...,x_{s(n)}) ] \Pr[1\la \mathsf{Dis}_{c,\cL}(x_1,...,x_{s(n)},x_{s(n)+1}^* ) ]\\
&\hspace{2cm}-\sum_{x_1,...,x_{s(n)},x_{s(n)+1}}\Pr[x_1,...,x_{s(n)}\la c^{\otimes s(n)}]\Pr[x_{s(n)+1} \la c ]\Pr[1\la \mathsf{Dis}_{c,\cL}(x_1,...,x_{s(n)},x_{s(n)+1} ) ] \Bigg|\\
&=\Bigg|\sum_{x_1,...,x_{s(n)+1}}\Pr[x_1,...,x_{s(n)}\la c^{\otimes s(n)} ]\Pr[1\la\mathsf{Dis}_{c,\cL}(x_1,...,x_{s(n)+1})]\\
&\hspace{3cm}\bigg(\Pr[x_{s(n)+1}\la \cL(x_1,...,x_{s(n)})]-\Pr[x_{s(n)+1}\la c]\bigg)\Bigg| \\
&=\sum_{x_1,...,x_{s(n)} }\Pr[x_1,...,x_{s(n)}\la c^{\otimes s(n)}]\sum_{x_{s(n)+1}\in \cS_{n,x_1,...,x_{s(n)},c}} \left(\Pr[x_{s(n)+1}^*\la \cL(x_1,...,x_{s(n)})] -\Pr[x_{s(n)+1}\la c]\right)\\
&=\mathsf{SD}\left( \left( \{x_1,...,x_{s(n)}\}_{x_1,...,x_{s(n)}\la c^{\otimes s(n)} } ,\cL(\{x_i\}_{i\in s(n)} )\right) ,\left(\left( \{x_1,...,x_{s(n)+1}\}_{x_1,...,x_{s(n)+1}\la c^{\otimes (s(n)+1)} } \right) \right)  \right).
\end{align*}
This completes the proof.
\end{proof}

\ifitcs\else
\subsection{Computationally-Indistinguishable-Distribution-Learning}
So far, we have explained that traditional learning can be rephrased as achieving statistical-indistinguishability. In this work, we consider a computational generalization of distribution learning: instead of achieving statistical-indistinguishability, we require computational-indistinguishability.

\fi
\begin{definition}[Computationally-Indistinguishable-Distribution-Learning (CI-Distribution-Learning)]\label{def:ci_dist_learn}
Let $\cD=\{\cD_n\}_{n\in\N}$ be a class of distributions, where each $c\in\cD_n$ outputs $x\in\bit^n$.
We say that $\cD$ is CI-distribution-learnable with $\alpha$-advantage and $s$-samples if there exists a polynomial $t^*$ and a $t^*(n,\alpha(n),t_{\mathsf{Dis}}(n))$-time randomized algorithm $\cL$ such that, for all $c\in\cC_n$, and all $t_{\mathsf{Dis}}(n)$-time uniform randomized algorithm $\mathsf{Dis}$, we have
\begin{align*}
&\Bigg|\Pr[1\la\mathsf{Dis}(x_1,...,x_{s(n)},x_{s(n)+1}^*):
\begin{array}{ll}
     &  x_1,...,x_{s(n)}\la c^{\otimes s(n)}\\
     &  x_{s(n)+1}^*\la \cL(x_1,...,x_{s(n)})
\end{array}
]
\\
&\hspace{2cm}
-
\Pr[1\la\mathsf{Dis}(x_1,...,x_{s(n)},x_{s(n)+1}):
x_1,...,x_{s(n)+1}\la c^{\otimes (s(n)+1)}
]\Bigg|\leq \frac{1}{\alpha(n)}
\end{align*}
for all sufficiently large $n\in\N$.
\end{definition}

\begin{remark}[Alternative hypothesis-output formulation]\label{rem:alt_dist}
The formulation considered above differs from the standard formulation of distribution learning, in which the learner is required to output a randomized generator $h$ whose output distribution approximates the target distribution with high probability. One could similarly define statistically and computationally indistinguishable variants of this hypothesis-output formulation by requiring the distribution generated by $h$ to be statistically or computationally indistinguishable from the target distribution.

We use the predictive formulation because it provides a natural and operationally meaningful model of learning: after observing samples from an unknown distribution, the learner is asked to reproduce its behavior on a fresh sample.
 We note that the feasibility and impossibility results in \cref{sec:dist_learn} can also be established under the corresponding hypothesis-output formulations. Since these alternative formulations do not change the qualitative conclusions of our results, we do not formalize them here.
\end{remark}

%% file: Sec_Formalization.tex
\section{Formalization of Computationally-Indistinguishable-PAC-Learning }\label{sec:comparison}

\ifitcs\else
\subsection{Existing Definitions}\label{sec:PAC_Learn}

In a traditional PAC learning model, one considers a class $\cC=\{\cC_n\}_{n\in\N}$ of deterministic algorithms, whose outputs are only single-bit.
The goal of PAC learning is to construct an efficient algorithm $\cL$ such that, for all unknown distributions $\cD_n$ over $\bit^n$ and all $c\in\cC_n$, $\cL(x,\{x_i,c(x_i)\}_{i\in[s(n)]})$ predicts $c(x)$, where $x\la\cD_n$ and $\{x_i\}_{i\in[s(n)]}\la\cD_n^{\otimes s(n)}$.
The formal definition is given as follows.
\begin{definition}[PAC-Learning for a family of deterministic algorithms with single-bit output]\label{def:PAC}
Let $\cC=\{\cC_n\}_{n\in\N}$ be a class of algorithms, where each $c\in\cC_n$ takes $\bit^n$ and deterministically outputs $b\in\bit$.
We say that $\cC$ is PAC-learnable with $\alpha$-advantage and $s$-samples if there exists a PPT algorithm $\cL$ such that, for all $c\in\cC_n$ and all distributions $\cD_n$ over $\bit^n$, we have
\begin{align*}
\Pr_{\substack{\{x_i\}_{i\in[s(n)]}\la \cD_n^{\otimes s(n)} \\ x\la\cD_n} }\left[\cL(x,\{x_i,c(x_i)\}_{i\in[s(n)]}))=c(x) 
\right]\geq 1-1/\alpha(n)
\end{align*}
for all sufficiently large $n\in\N$.
Equivalently,
\begin{align*}
\mathsf{SD}\left(\left(x_{x\la\cD_n},\cL\left(x,\{x_i,c(x_i)\}_{i\in[s(n)]}\right)_{\{x_i\}_{i\in[s(n)]}\la\cD_n^{\otimes s(n)} } \right), \left(x_{x\la\cD_n},c(x)\right) \right)\leq 1/\alpha(n)
\end{align*}
for all sufficiently large $n\in\N$.
\end{definition}

In this work, we will consider a randomized and multiple-bits generalization of PAC learning:
The difference is that we consider a family $\cC=\{\cC_n\}_{n\in\N}$ of randomized algorithms, where each $c\in\cC_n$ takes $x\in\bit^n$ as input, and randomly outputs $y\in\bit^{q(n)}$ for a polynomial $q$.
The formal definition is given as follows.
\begin{definition}[PAC-Learning for a family of probabilistic algorithms with multiple-bits output]\label{def:PAC_prob}
Let $\cC=\{\cC_n\}_{n\in\N}$ be a class of algorithms, where each $c\in\cC_n$ takes $x\in\bit^n$ and randomly outputs $y\in\bit^{q(n)}$ for a polynomial $q$.
We say that $\cC$ is PAC-learnable with $\alpha$-advantage and $s$-samples if there exists a PPT algorithm $\cL$ such that, for all $c\in\cC_n$ and for all distributions $\cD_n$ over $\bit^n$, we have
\begin{align*}
\mathsf{SD}\left(\left(x_{x\la\cD_n},\cL\left(x,\{x_i,y_i\}_{i\in[s(n)]}\right)_{\substack{\{x_i\}_{i\in[s(n)]}\la\cD_n^{\otimes s(n)} \\ \{y_i\la c(x_i)\}_{i\in[s(n)]}}} \right), \left(x_{x\la\cD_n},y_{y\la c(x)}\right) \right)\leq 1/\alpha(n)
\end{align*}
for all sufficiently large $n\in\N$.
We call the learner $\cL$ PAC learner for $\cC$ with $\alpha$-advantage and $s$-samples.
\end{definition}

\subsection{Statistically-Indistinguishable-PAC-Learning}

In our work, we consider to formalize learning in terms of indistinguishability.
First, we consider to define PAC-learning in terms of statistical-indistinguishability, and we call this notion statistically-indistinguishable-PAC-learning (SI-PAC-learning).
Informally, we say that a concept class $\cC$ is SI-PAC-learnable if there exists an efficient learner $\cL$ such that, for all $c \in \cC$, no computationally unbounded distinguisher $\mathsf{Dis}$ can tell apart $\cL$ from $c$ based on their behavior.
A formal definition is given below:
\fi

\begin{definition}[SI-PAC-Learning]\label{def:SI_Learning}
Let $\cC=\{\cC_n\}_{n\in\N}$ be a class of algorithms, where each $c\in\cC_n$ takes $\bit^n$ and probabilistically outputs $y\in\bit^{q(n)}$ for a polynomial $q$.
We say that $\cC$ is SI-PAC-learnable with $\alpha$-advantage and $s$-samples if there exists a PPT algorithm $\cL$ such that, for all $c\in\cC_n$, all distributions $\cD_n$ over $\bit^n$, and all unbounded algorithms $\mathsf{Dis}$, we have
\begin{align*}
\abs{\itcsonly{\begin{aligned}&}\Pr[1\la\mathsf{Dis}(x,y^*):
\begin{array}{ll}
     & \{x_i\}_{i\in[s(n)]}\la\cD_n^{\otimes s(n)}\\
     & \{y_i\la c(x_i)\}_{i\in[s(n)]} \\
     & x\la \cD_n\\
     & y^*\la\cL(x,\{x_i,y_i\}_{i\in[s(n)]})
\end{array}
]
\itcsonly{\\&\quad}-
\Pr[1\la\mathsf{Dis}(x,y):
\begin{array}{ll}
     &  x\la \cD_n \\
     &  y\la c(x)
\end{array}
]
\itcsonly{\end{aligned}}}
\leq 1/\alpha(n)
\end{align*}
for all sufficiently large $n\in\N$. \matthew{Do we want to clarify here that what counts as sufficiently large n can depend on Dis? this in response to Reviewer C's note about this.}
We call the learner $\cL$ SI-PAC learner for $\cC$ with $\alpha$-advantage and $s$ samples.
\end{definition}

\ifitcs\else
Definition~\ref{def:SI_Learning} can be considered as an PAC-learning defined by experiment between parties.
More specifically, if an algorithm $\cL$ is a SI-PAC learner for a concept class $\cC$ with $\alpha$-advantage and $s$-samples, then $\cL$ is also a PAC-learner for a concept class $\cC$ with $\alpha$-advantage and $s$-samples, and vice versa.
This means that Definition~\ref{def:SI_Learning} provides an operational understanding of a traditional PAC learning: achieving statistical-indistinguishability.
Formally, we have the following Proposition~\ref{thm:SI_PAC_PAC}.
\fi
\begin{proposition}[Equivalence between SI-PAC-Learning and PAC-Learning]\label{thm:SI_PAC_PAC}
If $\cL$ is a SI-PAC learner for a concept class $\cC$ with $\alpha$-advantage and $s$-samples, then $\cL$ is also a PAC-learner for a concept class $\cC$ with $\alpha$-advantage and $s$-samples.

On the other hand, if $\cL$ is a PAC-learner for a concept class $\cC$ with $\alpha$-advantage and $s$-samples, then $\cL$ is a SI-PAC learner for a concept class $\cC$ with $\alpha$-advantage and $s$-samples.
\end{proposition}
\ifitcs\else
This follows from the definition of statistical distance and carefully constructing an unbounded distinguisher $\mathsf{Dis}$ in SI-PAC-learning.
\fi

\begin{proof}[Proof of Proposition~\ref{thm:SI_PAC_PAC}]    

In the following, we denote $p_{\cD_n}(x)$ to mean $\Pr[x\la\cD_n]$.
Similarly, for every algorithm $\mathsf{Dis}$, $p_{\mathsf{Dis}}(x,y)$ is defined as follows:
\begin{align*}
p_{\mathsf{Dis}}(x,y)\seteq \Pr[1\la\mathsf{Dis}(x,y)].
\end{align*} 

\paragraph{PAC-Learner is SI-PAC-Learner.}
We show that
if $\cL$ is a PAC learner for a concept class $\cC$ with $\alpha$-advantage and $s$-samples, then $\cL$ is also a SI-PAC-learner for a concept class $\cC$ with $\alpha$-advantage and $s$-samples.
For every $n\in\N$, for every $x\in\bit^n$, and for every $c\in\cC_n$, let us define
\begin{align*}
\cS_{n,x,c}=\left\{y\in\bit^*:\Pr_{\substack{\{x_i\la\cD_n\}_{i\in[s(n)]} \\ \{y_i\la c(x_i)\}_{i\in[s(n)]}}}[y\la\cL(x,\{x_i,y_i\}_{i\in[s(n)]} )  ]\geq \Pr[y\la c(x) ] \right\}.
\end{align*}

For all sufficiently large $n\in\N$, for all $c\in\cC_n$ and $\cD_n$ over $\bit^n$, $\cL$ satisfies
\begin{align*}
\frac{1}{\alpha(n)}
&\geq \mathsf{SD}\left(\left(x_{x\la\cD_n},\cL\left(x,\{x_i,y_i\}_{i\in[s(n)]}\right)_{\substack{\{x_i\}_{i\in[s(n)]}\la\cD_n^{\otimes s(n)}\\ \{y_i\la c(x_i)\}_{i\in[s(n)]} }} \right), \left(x_{x\la\cD_n},c(x)\right) \right)\\
&=\frac{1}{2}\sum_{x\in\bit^n}p_{\cD_n}(x)\left( \sum_{y\in\bit^*}\abs{\Pr_{\substack{\{x_i\la\cD_n\}_{i\in[s(n)]}\\ \{y_i\la c(x_i)\}_{i\in[s(n)]}  } }[y\la \cL(x,\{x_i,y_i\}_{i\in[s(n)]}) ] -\Pr[y\la c(x)]} \right)  \\
&=\sum_{x\in \bit^n}p_{\cD_n}(x)\left(\sum_{y\in\cS_{n,x,c} } \left(\Pr_{\substack{\{x_i\la\cD_n\}_{i\in[s(n)]} \\ \{y_i\la c(x_i)\}_{i\in[s(n)]}}}[y\la\cL(x,\{x_i,y_i\}_{i\in[s(n)]} )  ]- \Pr[y\la c(x) ]\right) \right).
\end{align*}
Furthermore, for all sufficiently large $n\in\N$, for all $c\in\cC_n$, $\cD_n$ over $\bit^n$, and all $\mathsf{Dis}$, we have
\begin{align*}
&\abs{\Pr[1\la\mathsf{Dis}(x,y^*):
\begin{array}{ll}
     & \{x_i\}_{i\in[s(n)]}\la\cD_n^{\otimes s(n)}\\
     &y_i\la c(x_i) \mbox{ for all }i\in[s(n)]\\
     & x\la \cD_n\\
     & y^*\la\cL(x,\{x_i,y_i\}_{i\in[s(n)]})
\end{array}
]
-
\Pr[1\la\mathsf{Dis}(x,y):
\begin{array}{ll}
     &  x\la \cD_n \\
     &  y\la c(x)
\end{array}
]}
\\
&\leq \sum_{x\in\bit^*} \abs{p_{\cD_n}(x) \left(\sum_{y\in\bit^*} (\Pr_{\substack{\{x_i\}_{i\in[s(n)]}\la \cD_n^{\otimes s(n)}\\ \{y_i\la c(x_i)\}_{i\in[s(n)]} } }[y\la\cL(x,\{x_i,y_i\}_{i\in[s(n)]})]-\Pr[y\la c(x)])p_{\mathsf{Dis}}(x,y) \right)}\\
&\leq \sum_{x\in \bit^n}p_{\cD_n}(x)\left(\sum_{y\in\cS_{n,x,c} } \abs{\Pr_{\substack{\{x_i\}_{i\in[s(n)]}\la\cD_n^{\otimes s(n)} \\ \{y_i\la c(x_i)\}_{i\in[s(n)]}}}[y\la\cL(x,\{x_i,y_i\}_{i\in[s(n)]} )  ]- \Pr[y\la c(x) ]} \right)\\
&\leq \frac{1}{\alpha(n)}.
\end{align*}
This completes the proof.

\paragraph{SI-PAC-Learner is PAC-Learner.}
In the following, we show that if $\cL$ is a SI-PAC-learner for a concept class $\cC$ with $\alpha$-advantage and $s$-samples, then $\cL$ is a PAC-learner for a concept class $\cC$ with $\alpha$-advantage and $s$-samples.

We consider the following unbounded algorithm $\mathsf{Dis}$:
\begin{description}
\item[$\mathsf{Dis}_{c,\cL}(x,y)$:]$ $
\begin{enumerate}
\item Take $x$ and $y$ as input.
\item Compute
\begin{align*}
\Pr[y\la c(x)]
\end{align*}
and
\begin{align*}
\Pr_{\substack{\{x_i\}_{i\in[s(n)]}\la \cD_n^{\otimes s(n)} \\ \{y_i\la c(x_i)\}_{i\in[s(n)]} } }[y\la \cL(x,\{x_i,y_i\}_{i\in[s(n)]} )].
\end{align*}
\item If 
\begin{align*}
\Pr_{\substack{ \{x_i\}_{i\in[s(n)]}\la \cD_n^{\otimes s(n)} \\ \{y_i\la c(x_i)\}_{i\in[s(n)]}}}[y\la \cL(x,\{x_i,y_i\}_{i\in[s(n)]} )]>\Pr[y\la c(x)],
\end{align*}
then output $1$.
Otherwise, output $0$.
\end{enumerate}
\end{description}

For all sufficiently large $n\in\N$, for every $c\in\cC_n$, for every distributions $\cD_n$ over $\bit^n$, and for all $\mathsf{Dis}_{c,\cL}$, $\cL$ must satisfy
\begin{align*}
&\frac{1}{\alpha(n)}\\
&\geq 
\abs{\Pr[1\la\mathsf{Dis}_{c,\cL}(x,y^*):
\begin{array}{ll}
     & \{x_i\}_{i\in[s(n)]}\la\cD_n^{\otimes s(n)}\\
     &y_i\la c(x_i) \mbox{ for all }i\in[s(n)]\\
     & x\la \cD_n\\
     & y^*\la\cL(x,\{x_i,y_i\}_{i\in[s(n)]})
\end{array}
]
-
\Pr[1\la\mathsf{Dis}_{c,\cL}(x,y):
\begin{array}{ll}
     &  x\la \cD_n \\
     &  y\la c(x)
\end{array}
]}\\
&=\abs{\sum_{x\in\bit^*} p_{\cD_n}(x) \left(\sum_{y\in\bit^*} p_{\mathsf{Dis}_{c,\cL}}(x,y) \Pr_{\substack{\{x_i\}_{i\in[s(n)]}\la \cD_n^{\otimes s(n)}\\ \{y_i\la c(x_i)\}_{i\in[s(n)]} }}[y\la\cL(x,\{x_i,y_i\}_{i\in[s(n)]})]-\Pr[y\la c(x)] \right)}\\
&=\sum_{x\in\bit^*} p_{\cD_n}(x) \left(\sum_{y\in\cS_{n,x,c}} \abs{\Pr_{\substack{\{x_i\}_{i\in[s(n)]}\la \cD_n^{\otimes s(n)}\\ \{y_i\la c(x_i)\}_{i\in[s(n)]} }}[y\la\cL(x,\{x_i,y_i\}_{i\in[s(n)]})]-\Pr[y\la c(x)]} \right)\\
&=\mathsf{SD}\left(\left(x_{x\la\cD_n},\cL\left(x,\{x_i,y_i\}_{i\in[s(n)]}\right)_{\substack{\{x_i\}_{i\in[s(n)]}\la\cD_n^{\otimes s(n)}\\ \{y_i\la c(x_i)\}_{i\in[s(n)]}} } \right), \left(x_{x\la\cD_n},y_{y\la c(x)}\right) \right).
\end{align*}
This completes the proof.
\end{proof}

\ifitcs\else
\subsection{Computationally-Indistinguishable-PAC-Learning}

So far, we have explained that traditional PAC learning can be rephrased as achieving statistical indistinguishability.
In this work, we consider the computational generalization of PAC learning: instead of achieving statistical-indistinguishability, we require computational-indistinguishability.

\fi
\begin{definition}[CI-PAC-Learning]\label{def:CI_Learn}
Let $\cC=\{\cC_n\}_{n\in\N}$ be a class of algorithms, where each $c\in\cC_n$ takes $\bit^n$ and probabilistically outputs $y\in\bit^{q(n)}$ for a polynomial $q$.
We say that $\cC$ is CI-PAC-learnable with $\alpha$-advantage and $s$-samples if there exists a polynomial $t^*$ and $t^*(n,\alpha(n),t_{\mathsf{Dis}}(n))$-time randomized algorithm $\cL$ such that, for all $c\in\cC_n$, all distributions $\cD_n$ over $\bit^n$, and all $t_{\mathsf{Dis}}(n)$-time probabilistic uniform algorithm $\mathsf{Dis}$, we have
\begin{align*}
\abs{\itcsonly{\begin{aligned}&}
\Pr[1\la\mathsf{Dis}(x,y^*):
\begin{array}{ll}
     & \{x_i\}_{i\in[s(n)]}\la\cD_n^{\otimes s(n)}\\
     & \{y_i\la c(x_i)\}_{i\in[s(n)]} \\
     & x\la \cD_n\\
     & y^*\la\cL(x,\{x_i,y_i\}_{i\in[s(n)]})
\end{array}
]
\itcsonly{\\&\quad}-
\Pr[1\la\mathsf{Dis}(x,y):
\begin{array}{ll}
     &  x\la \cD_n \\
     &  y\la c(x)
\end{array}
]
\itcsonly{\end{aligned}}}
\leq 1/\alpha(n)
\end{align*}
for all sufficiently large $n\in\N$. \matthew{Do we want to clarify here that what counts as sufficiently large n can depend on Dis? this in response to Reviewer C's note about this.}

Similarly, we can consider non-uniform distinguishers and call this CI-PAC-learning secure against non-uniform algorithms. The difference is that we consider size-bounded non-uniform algorithms instead of time-bounded uniform algorithms.
\end{definition}
\begin{remark}[Predictive versus hypothesis-output PAC learning]\label{rem:alt_PAC}
Our definitions use a predictive formulation of PAC learning: the learner receives a fresh input $x$, together with labeled training examples, and directly produces a randomized prediction for the target output on $x$. In the standard hypothesis-output formulation, the learner instead outputs a hypothesis $h$ and, with high probability over the learning process, the joint distribution of a fresh input and the output of $h$ is required to be statistically close to the corresponding joint distribution induced by the target concept. The binary-output version of this formulation is closely related to the probabilistic-concept model of~\cite{Colt:KeaSch90}, and the extension to polynomial-length randomized outputs is immediate.

One may analogously define a computationally indistinguishable hypothesis-output variant by requiring these joint distributions to be indistinguishable against computationally bounded distinguishers. The results in \cref{sec:CI_PAC} persist under this formulation, up to polynomial changes in the accuracy, confidence, and sample-complexity parameters. For the feasibility results, the learner can output a randomized circuit that hardwires the training examples and implements the corresponding prediction procedure on each fresh input. Conversely, for the impossibility results, running a purportedly successful hypothesis $h$ on a fresh input produces a predictive learner and therefore contradicts the corresponding lower bound. We adopt the predictive formulation because it provides a natural and operationally meaningful notion of learning: the learner is required to reproduce the target's next response or transcript, rather than to output an explicit representation of the target.
\end{remark}

%% file: Sec_PAC_Result.tex
\section{Feasibility and Impossibility of CI-Distribution-Learning and SI-Distribution-Learning}\label{sec:dist_learn}

\subsection{Impossibility of SI-Distribution-Learning}
\begin{theorem}\label{thm:SI-Dist-Hard}
Suppose that there exist OWFs secure against PPT adversaries with $\mathbf{SZK}$-oracles.
Then, there exists a polynomial $\alpha$ and a family $\cD$ of uniform algorithms such that, for all polynomials $s$, $\cD$ is not SI-distribution-learnable with $\alpha$-advantage and $s$-samples.
\end{theorem}

\begin{proposition}\label{prop:owf_ci_dist}
Suppose that OWFs exist.
Then, there exists a polynomial $\alpha$ and a family $\cD=\{\cD_n\}_{n\in\N}$ of $\mathbf{P/poly}$ algorithms such that for all polynomials $s$, $\cD$ is not CI-distribution-learnable with $\alpha$-advantage and $s$-samples.
\end{proposition}

\begin{proof}[Proof of \cref{thm:SI-Dist-Hard}]

If OWFs secure against PPT adversaries with $\mathbf{SZK}$-oracles exist, then a PRG $G_n:\bit^{n/2}\ra \bit^n$ secure against PPT adversaries with $\mathbf{SZK}$-oracles also exists from Proposition\ref{prop:prg_owf}.
We write $U_n:\bit^n$ to mean a uniform distribution over $\bit^n$.
We show that $\cD=\{\cD_n=(U_n,G_n)\}_{n\in\N}$ is not SI-distribution-learnable with $\frac{1}{1000}$-advantage and $s$-samples for arbitrary polynomials $s$. 
For contradiction, let us assume that there exists a PPT learner $\cL$ and a polynomial $s$ such that for all $c\in \cD_n$, and for all unbounded algorithms $\mathsf{Dis}$, we have
\begin{align*}
&\Bigg|\Pr[1\la\mathsf{Dis}(x_1,...,x_{s(n)},x_{s(n)+1}^*):
\begin{array}{ll}
     &  x_1,...,x_{s(n)}\la c^{\otimes s(n)}\\
     &  x_{s(n)+1}^*\la \cL(x_1,...,x_{s(n)})
\end{array}
]
\\
&\hspace{2cm}
-
\Pr[1\la\mathsf{Dis}(x_1,...,x_{s(n)},x_{s(n)+1}):
x_1,...,x_{s(n)+1}\la c^{\otimes (s(n)+1)}
]\Bigg|\leq \frac{1}{1000}
\end{align*}
for all sufficiently large $n\in\N$.
This implies that, for all $c\in\cD_n$, we have
\begin{align*}
\mathsf{SD}\left( \left( \{x_1,...,x_{s(n)}\}_{x_1,...,x_{s(n)}\la c^{\otimes s(n)} } ,\cL(\{x_i\}_{i\in s(n)} )\right) ,\left(\left( \{x_1,...,x_{s(n)+1}\}_{x_1,...,x_{s(n)+1}\la c^{\otimes (s(n)+1)} } \right) \right)  \right)\leq \frac{1}{1000}
\end{align*}
for all sufficiently large $n\in\N$.
From Markov inequality, this implies that with probability at least $\frac{9}{10}$ over $x_1,...x_{s(n)}\la c^{\otimes s(n)}$, we have
\begin{align*}
\mathsf{SD}(\cL(\{x_i\}_{i\in[s(n)]}),c)\leq \frac{1}{100}
\end{align*}
for all sufficiently large $n\in\N$.

From $\cL$, we can construct a PPT algorithm $\cA^{\mathbf{SZK}}$ with $\mathbf{SZK}$-oracle that breaks the security of PRG $G_n$.
\begin{description}
\item[$\cA^{\mathbf{SZK}}(\{x_i\}_{i\in[s(n)]})$:]$ $ 
\begin{enumerate}
\item Receive $\{x_i\}_{i\in[s(n)]}$.
\item Test whether $\mathsf{SD}(\cL(\{x_i\}_{i\in[s(n)]}), G_n) \leq \frac{1}{3}$ or $\mathsf{SD}(\cL(\{x_i\}_{i\in[s(n)]}), G_n) \geq \frac{2}{3}$. Note that, from \cref{thm:SD_SZK}, a PPT algorithm can decide this with overwhelming probability by querying $\mathbf{SZK}$ oracle.
\item If $\mathsf{SD}(\cL(\{x_i\}_{i\in[s(n)]}), G_n) \leq \frac{1}{3}$, then output $1$. Otherwise, output $0$.
\end{enumerate}
\end{description}
We have
\begin{align*}
\Pr[ 1\la\cA^{\mathbf{SZK}}(\{x_i\}_{i\in[s(n)]}) :\{x_i\}_{i\in[s(n)]}\la G_n^{\otimes s(n)}]\geq \frac{9}{10}\cdot (1-\negl(n))\geq \frac{4}{5}
\end{align*}
for all sufficiently large $n\in\N$.
On the other hand, we have
\begin{align*}
\Pr[ 1\la\cA^{\mathbf{SZK}}(\{x_i\}_{i\in[s(n)]}) :\{x_i\}_{i\in[s(n)]}\la U_n^{\otimes s(n)}]\leq \frac{1}{10}+ \negl(n)\leq \frac{1}{5}
\end{align*}
for all sufficiently large $n\in\N$.
This implies that
\begin{align*}
\abs{\Pr[ 1\la\cA^{\mathbf{SZK}}(\{x_i\}_{i\in[s(n)]}) :\{x_i\}_{i\in[s(n)]}\la G_n^{\otimes s(n)}] - \Pr[ 1\la\cA^{\mathbf{SZK}}(\{x_i\}_{i\in[s(n)]}) :\{x_i\}_{i\in[s(n)]}\la U_n^{\otimes s(n)}]}\geq \frac{3}{5}
\end{align*}
for all sufficiently large $n\in\N$.
This contradicts the security of PRG secure against PPT adversaries with $\mathbf{SZK}$-oracles.
Therefore, $\cD=\{\cD_n\}_{n\in\N}$ is not SI-distribution-learnable.
\end{proof}

\begin{proof}[Proof of Proposition \ref{prop:owf_ci_dist}]

Let $\Sign$ and $\Vrfy$ be a signing algorithm and verification algorithm of digital signature, respectively.
As a family $\cD=\{\cD_n\}_{n\in\N}$ of $\mathbf{P/poly}$-samplable distributions, we consider the following algorithms $\cD_n\seteq \{c_{\sk,\vk}\}_{\sk,\vk\in\bit^{p(n)}}$ for an appropriate polynomial.
We also consider the following $\mathsf{Dis}$ algorithm.

\begin{description}
\item[$c_{\sk,\vk}$ :]$ $
\begin{enumerate}
\item Sample $r\la \bit^{n}$.
\item Run $\sigma\la\Sign(\sk,r)$.
\item Output $x\seteq (\vk,\sigma,r)$.
\end{enumerate}
\item[$\mathsf{Dis}(\{x_i\}_{i\in[s(n)]}, x_{s(n)+1})$:]$ $
\begin{enumerate}
\item Parse $x_i=(\vk_i,\sigma_i,r_i)$ for all $ i\in[s(n)+1]$.
\item If there exists $i\in[s(n)]$ such that $\vk_i\neq \vk_{s(n)+1}$ or $r_i=r_{s(n)+1}$, then output $0$.
\item Otherwise, run $\Vrfy(\vk_{s(n)+1}, r_{s(n)+1},\sigma_{s(n)+1})$, and outputs its output.
\end{enumerate}
\end{description}

For contradiction, let us assume that there exists a PPT algorithm $\cL$ such that for any $\sk,\vk\in\bit^{p(n)}$, we have
\begin{align*}
&\Bigg|\Pr[
1\la\mathsf{Dis}(\{x_i\}_{i\in[s(n)]},x_{s(n)+1} ):
\{x_i\}_{i\in[s(n)+1]}\la c_{\sk,\vk}^{\otimes s(n)+1} 
]\\
&\hspace{2cm}-
\Pr[
1\la\mathsf{Dis}(\{x_i\}_{i\in[s(n)]},x_{s(n)+1} ):
\begin{array}{ll}
     & \{x_i\}_{i\in[s(n)]}\la c_{\sk,\vk}^{\otimes s(n)} \\
     & x_{s(n)+1}\la \cL(\{x_i\}_{i\in[s(n)]})
\end{array}
]\Bigg|\leq \frac{1}{100}
\end{align*}
for infinitely many $n\in\N$.
Such $\cL$ directly contradicts the EUF-CMA security of digital signature.
For clarity, we describe the argument below.

First, from the correctness of digital signature scheme, 
with overwhelming probability over $(\sk,\vk)\la\keygen(1^n)$, we have
\begin{align*}
\Pr[
1\la\mathsf{Dis}(\{x_i\}_{i\in[s(n)]},x_{s(n)+1} ):
\{x_i\}_{i\in[s(n)+1]}\la c_{\sk,\vk}^{\otimes s(n)+1} 
]\geq 1-\negl(n).
\end{align*}
For such good $(\sk,\vk)$, $\cL$ satisfies
\begin{align*}
\Pr[
1\la\mathsf{Dis}(\{x_i\}_{i\in[s(n)]},x_{s(n)+1} ):
\begin{array}{ll}
     & \{x_i\}_{i\in[s(n)]}\la c_{\sk,\vk}^{\otimes s(n)} \\
     & x_{s(n)+1}\la \cL(\{x_i\}_{i\in[s(n)]})
\end{array}
]\geq \frac{99}{100}-\negl(n).
\end{align*}
This implies that, for such good $(\sk,\vk)$, $\cL$ satisfies
\begin{align*}
\Pr[ 
r^*\notin \{r_i\}_{i\in[s(n)]}
\wedge
1\la \Vrfy(\vk,r^*,\sigma^*):
\begin{array}{ll}
&  \{r_i\la\bit ^n\}_{i\in[s(n)]} \\
&  \{\sigma_i\la \Sign(\sk,r_i)\}_{i\in[s(n)]} \\
&  (r^*,\sigma^*)\la \cL(\{r_i,\sigma_i\}_{i\in[s(n)]})
\end{array}
]\geq \frac{99}{100}-\negl(n).
\end{align*}
This contradicts the weak EUF-CMA security of digital signature.
\end{proof}

\subsection{Feasibility of CI-Distribution-Learning}

\begin{theorem}\label{thm:CI_Learning}
Fix polynomials $t_c$ and $\alpha$. There exists a polynomial $s$
such that every finite family $\cD$ of uniform $t_c(n)$-time samplers
that output $n$-bit strings on input $1^n$ is
CI-distributional-learnable with $\alpha$-advantage and $s$-samples.
\end{theorem}

\begin{proof}[Proof of \cref{thm:CI_Learning}]
Fix a polynomial $t_c$ such that every $c\in\mathcal{D}$ runs in time
$t_c(n)$, and fix a polynomial $t_{\mathsf{Dis}}$.  Without loss of
generality, assume that $\alpha(n)\geq 1$.  Let
\begin{align*}
M(n)
&:=
2^{\left\lceil
\log_2\bigl(128n\alpha(n)\bigr)
\right\rceil},
\\
\gamma(n)
&:=
\frac{1}{16M(n)\alpha(n)},
\\
s(n)
&:=
\left\lceil
\frac{2}{\gamma(n)^2}
\ln\bigl(1024n^3\alpha(n)\bigr)
\right\rceil.
\end{align*}
The definition of $M$ gives
\[
128n\alpha(n)
\leq M(n)
<256n\alpha(n).
\]
In particular, $M$, $1/\gamma$, and $s$ are polynomials.  For every
$j\in[M(n)]$, let
\[
\tau_j(n)
:=
\frac{1}{4\alpha(n)}
+
\frac{j}{4M(n)\alpha(n)}.
\]
Thus,
\[
\frac{1}{4\alpha(n)}
<
\tau_j(n)
\leq
\frac{1}{2\alpha(n)},
\]
and two consecutive thresholds are separated by $4\gamma(n)$.

We first define a randomized subroutine $\mathsf{Select}$.

\medskip
\noindent
$\mathsf{Select}(\{x_i\}_{i\in[s(n)]})$:
\begin{enumerate}
  \item For every
  $\Pi_{\mathsf{pre}},\Pi_{\mathsf{Dis}},\Pi_c
  \in\{0,1\}^{\leq\log n}$, perform the following local computation.
  For every $r\in[s(n)]$, generate
  \begin{align*}
  \{X_i^{(r)}\}_{i\in[s(n)]}
  &\leftarrow
  U^{t_c(n)}(\Pi_{\mathsf{pre}})^{\otimes s(n)},
  \\
  x_r^*
  &\leftarrow
  U^{t_c(n)}(\Pi_c),
  \\
  b_r^*
  &\leftarrow
  U^{t_{\mathsf{Dis}}(n)}
  \left(
  \Pi_{\mathsf{Dis}},
  \{X_i^{(r)}\}_{i\in[s(n)]},
  x_r^*
  \right),
  \\
  b_r
  &\leftarrow
  U^{t_{\mathsf{Dis}}(n)}
  \left(
  \Pi_{\mathsf{Dis}},
  \{X_i^{(r)}\}_{i\in[s(n)]},
  x_r
  \right).
  \end{align*}
  Set
  \begin{align*}
  \widehat\Delta_{\Pi_{\mathsf{pre}},\Pi_{\mathsf{Dis}}}(\Pi_c)
  :=
  \frac{1}{s(n)}
  \sum_{r=1}^{s(n)}(b_r^*-b_r).
  \end{align*}

  \item Sample
  \[
  J\leftarrow[M(n)].
  \]

  \item Let $\Pi_{\mathsf{candidate}}$ be the lexicographically first
  $\Pi_c\in\{0,1\}^{\leq\log n}$ satisfying
  \begin{align}
  \max_{\Pi_{\mathsf{pre}},\Pi_{\mathsf{Dis}}
  \in\{0,1\}^{\leq\log n}}
  \left|
  \widehat\Delta_{\Pi_{\mathsf{pre}},\Pi_{\mathsf{Dis}}}(\Pi_c)
  \right|
  \leq
  \tau_J(n).
  \label{eq:empirical-selection-rule}
  \end{align}
  If no such description exists, let $\Pi_{\mathsf{candidate}}$ be an
  arbitrary fixed description.

  \item Output
  \[
  \left(
  \left\{
  \widehat\Delta_{\Pi_{\mathsf{pre}},\Pi_{\mathsf{Dis}}}(\Pi_c)
  \right\}_{\substack{
  \Pi_{\mathsf{pre}},\Pi_{\mathsf{Dis}},\Pi_c
  \in\{0,1\}^{\leq\log n}}},
  J,
  \Pi_{\mathsf{candidate}}
  \right).
  \]
\end{enumerate}
\medskip

We now describe the learning algorithm $L$.

\medskip
\noindent
$L(\{x_i\}_{i\in[s(n)]})$:
\begin{enumerate}
  \item Run
  \begin{align*}
  &\left(
  \left\{
  \widehat\Delta_{\Pi_{\mathsf{pre}},\Pi_{\mathsf{Dis}}}(\Pi_c)
  \right\}_{\substack{
  \Pi_{\mathsf{pre}},\Pi_{\mathsf{Dis}},\Pi_c
  \in\{0,1\}^{\leq\log n}}},
  J,
  \Pi_{\mathsf{candidate}}
  \right)
  \\
  &\hspace{35mm}\leftarrow
  \mathsf{Select}(\{x_i\}_{i\in[s(n)]}).
  \end{align*}

  \item Run
  \[
  x^*\leftarrow U^{t_c(n)}(\Pi_{\mathsf{candidate}})
  \]
  and output $x^*$.
\end{enumerate}
\medskip

This completes the definition of $L$.  We next prove that $L$ satisfies
the required condition.  For any $c\in\mathcal{D}$ and any
$t_{\mathsf{Dis}}(n)$-time uniform randomized algorithm $\mathsf{Dis}$,
it suffices to prove that, for all sufficiently large $n$,
\begin{align}
&\left|
\Pr\left[1\leftarrow
\mathsf{Dis}(\{x_i\}_{i\in[s(n)]},x^*):
\begin{array}{c}
\{x_i\}_{i\in[s(n)]}
\leftarrow c(1^n)^{\otimes s(n)},
\\
x^*\leftarrow L(\{x_i\}_{i\in[s(n)]})
\end{array}
\right]
\right.
\nonumber\\
&\hspace{8mm}\left.
-
\Pr\left[
1\leftarrow
\mathsf{Dis}(\{x_i\}_{i\in[s(n)]},x):
\begin{array}{c}
\{x_i\}_{i\in[s(n)]}
\leftarrow c(1^n)^{\otimes s(n)},
\\
x\leftarrow c(1^n)
\end{array}
\right]
\right|
\leq
\frac{1}{\alpha(n)}.
\label{eq:goal}
\end{align}

For
$\Pi_{\mathsf{pre}},\Pi_{\mathsf{Dis}},\Pi_c
\in\{0,1\}^{\leq\log n}$, define
\begin{align*}
\Delta_{\Pi_{\mathsf{pre}},\Pi_{\mathsf{Dis}}}(\Pi_c)
:={}&
\Pr\left[1\leftarrow U^{t_{\mathsf{Dis}}(n)}
(\Pi_{\mathsf{Dis}},\{X_i\}_{i\in[s(n)]},x^*):
\begin{array}{c}
\{X_i\}_{i\in[s(n)]}
\leftarrow
U^{t_c(n)}(\Pi_{\mathsf{pre}})^{\otimes s(n)},
\\
x^*\leftarrow U^{t_c(n)}(\Pi_c)
\end{array}
\right]
\\
&-
\Pr\left[1\leftarrow U^{t_{\mathsf{Dis}}(n)}
(\Pi_{\mathsf{Dis}},\{X_i\}_{i\in[s(n)]},x):
\begin{array}{c}
\{X_i\}_{i\in[s(n)]}
\leftarrow
U^{t_c(n)}(\Pi_{\mathsf{pre}})^{\otimes s(n)},
\\
x\leftarrow c(1^n)
\end{array}
\right].
\end{align*}

\medskip
\noindent
\emph{First, we show that all empirical estimates returned by
$\mathsf{Select}$ are simultaneously accurate.}  Specifically, we prove
\begin{align}
&\Pr\left[
\begin{array}{c}
\left|
\widehat\Delta_{\Pi_{\mathsf{pre}},\Pi_{\mathsf{Dis}}}(\Pi_c)
-
\Delta_{\Pi_{\mathsf{pre}},\Pi_{\mathsf{Dis}}}(\Pi_c)
\right|
\leq\gamma(n)
\\
\text{for all }
\Pi_{\mathsf{pre}},\Pi_{\mathsf{Dis}},\Pi_c
\in\{0,1\}^{\leq\log n}:
\\
\{x_i\}_{i\in[s(n)]}
\leftarrow c(1^n)^{\otimes s(n)},
\\
\left(
\left\{
\widehat\Delta_{\Pi_{\mathsf{pre}},\Pi_{\mathsf{Dis}}}(\Pi_c)
\right\}_{\substack{
\Pi_{\mathsf{pre}},\Pi_{\mathsf{Dis}},\Pi_c
\in\{0,1\}^{\leq\log n}}},
J,
\Pi_{\mathsf{candidate}}
\right)
\leftarrow
\mathsf{Select}(\{x_i\}_{i\in[s(n)]})
\end{array}
\right]
\geq
1-
\frac{1}{64\alpha(n)}.
\label{eq:all-estimates-accurate}
\end{align}

To prove \eqref{eq:all-estimates-accurate}, fix one triple
$(\Pi_{\mathsf{pre}},\Pi_{\mathsf{Dis}},\Pi_c)$.  For every
$r\in[s(n)]$, the definition of $\mathsf{Select}$ and linearity of
expectation give
\begin{align}
&\mathbb{E}\left[
b_r^*-b_r
:
\begin{array}{c}
x_r\leftarrow c(1^n),
\\
\{X_i^{(r)}\}_{i\in[s(n)]}
\leftarrow
U^{t_c(n)}(\Pi_{\mathsf{pre}})^{\otimes s(n)},
\\
x_r^*\leftarrow U^{t_c(n)}(\Pi_c),
\\
b_r^*\leftarrow
U^{t_{\mathsf{Dis}}(n)}
(\Pi_{\mathsf{Dis}},\{X_i^{(r)}\}_{i\in[s(n)]},x_r^*),
\\
b_r\leftarrow
U^{t_{\mathsf{Dis}}(n)}
(\Pi_{\mathsf{Dis}},\{X_i^{(r)}\}_{i\in[s(n)]},x_r)
\end{array}
\right]=
\Delta_{\Pi_{\mathsf{pre}},\Pi_{\mathsf{Dis}}}(\Pi_c).
\label{eq:one-summand-expectation}
\end{align}

For the fixed triple, the $s(n)$ variables
$b_1^*-b_1,\ldots,b_{s(n)}^*-b_{s(n)}$ are independent, take values in
$[-1,1]$, and have the expectation in
\eqref{eq:one-summand-expectation}.  Hence, Hoeffding's inequality gives
\begin{align}
&\Pr\left[
\begin{array}{c}
\left|
\widehat\Delta_{\Pi_{\mathsf{pre}},\Pi_{\mathsf{Dis}}}(\Pi_c)
-
\Delta_{\Pi_{\mathsf{pre}},\Pi_{\mathsf{Dis}}}(\Pi_c)
\right|
>
\gamma(n):
\\
\{x_i\}_{i\in[s(n)]}
\leftarrow c(1^n)^{\otimes s(n)},
\\
\left(
\left\{
\widehat\Delta_{\Pi_{\mathsf{pre}},\Pi_{\mathsf{Dis}}}(\Pi_c)
\right\}_{\substack{
\Pi_{\mathsf{pre}},\Pi_{\mathsf{Dis}},\Pi_c
\in\{0,1\}^{\leq\log n}}},
J,
\Pi_{\mathsf{candidate}}
\right)
\leftarrow
\mathsf{Select}(\{x_i\}_{i\in[s(n)]})
\end{array}
\right]
\nonumber\\
&\qquad
\leq
2\exp\left(-\frac{s(n)\gamma(n)^2}{2}\right).
\label{eq:one-estimate-accurate}
\end{align}
Since $|\{0,1\}^{\leq\log n}|<2n$, a union bound over fewer than
$(2n)^3$ triples gives \eqref{eq:all-estimates-accurate}.

\medskip
\noindent
\emph{Second, we show that $\Pi_{\mathsf{candidate}}$ is, except with
small probability, equal to a description that is independent of the
input samples.}  More precisely, we define descriptions
$\Pi_1,\ldots,\Pi_{M(n)}$ and prove
\begin{align}
&\Pr\left[
\begin{array}{c}
\Pi_{\mathsf{candidate}}=\Pi_J:
\\
\{x_i\}_{i\in[s(n)]}
\leftarrow c(1^n)^{\otimes s(n)},
\\
\left(
\left\{
\widehat\Delta_{\Pi_{\mathsf{pre}},\Pi_{\mathsf{Dis}}}(\Pi_c)
\right\}_{\substack{
\Pi_{\mathsf{pre}},\Pi_{\mathsf{Dis}},\Pi_c
\in\{0,1\}^{\leq\log n}}},
J,
\Pi_{\mathsf{candidate}}
\right)
\leftarrow
\mathsf{Select}(\{x_i\}_{i\in[s(n)]})
\end{array}
\right]
\geq
1-
\frac{1}{32\alpha(n)}.
\label{eq:candidate-equals-Pi-J}
\end{align}

For each fixed $j\in[M(n)]$, let $\Pi_j$ be the lexicographically
first $\Pi_c\in\{0,1\}^{\leq\log n}$ satisfying
\begin{align}
\max_{\Pi_{\mathsf{pre}},\Pi_{\mathsf{Dis}}
\in\{0,1\}^{\leq\log n}}
\left|
\Delta_{\Pi_{\mathsf{pre}},\Pi_{\mathsf{Dis}}}(\Pi_c)
\right|
\leq
\tau_j(n).
\label{eq:exact-selection-rule}
\end{align}
We can see that $\Pi_J$ is independent of the input samples, which we will use later.  Once
$c$, $n$, and $j$ are fixed, every value
$\Delta_{\Pi_{\mathsf{pre}},\Pi_{\mathsf{Dis}}}(\Pi_c)$ is a fixed real
number.  Therefore, $\Pi_j$ is determined by $c$, $n$, and $j$, and not
by the realized values of $x_1,\ldots,x_{s(n)}$.  Moreover, the sampling
instruction for $J$ in $\mathsf{Select}$ does not use these input
samples.  Thus, for every
$\{a_i\}_{i\in[s(n)]}$ in the support of
$c(1^n)^{\otimes s(n)}$ and every description $\pi$,
\begin{align}
&\Pr\left[
\{x_i=a_i\}_{i\in[s(n)]}
\ \wedge\ 
\Pi_J=\pi:
\begin{array}{c}
\{x_i\}_{i\in[s(n)]}
\leftarrow c(1^n)^{\otimes s(n)},
\\
J\leftarrow[M(n)]
\end{array}
\right]
\nonumber\\
&\quad=
\sum_{\substack{j\in[M(n)]:\\\Pi_j=\pi}}
\frac{1}{M(n)}
\Pr\left[
\{x_i=a_i\}_{i\in[s(n)]}:
\begin{array}{c}
\{x_i\}_{i\in[s(n)]}
\leftarrow c(1^n)^{\otimes s(n)}
\end{array}
\right]
\nonumber\\
&\quad=
\Pr\left[\{x_i=a_i\}_{i\in[s(n)]}:
\begin{array}{c}
\{x_i\}_{i\in[s(n)]}
\leftarrow c(1^n)^{\otimes s(n)}
\end{array}
\right]
\Pr\left[
\Pi_J=\pi:
J\leftarrow[M(n)]
\right].
\label{eq:Pi-J-independent}
\end{align}

It remains to prove \eqref{eq:candidate-equals-Pi-J}.  First,
\begin{align}
&\Pr\left[
\begin{array}{c}
\displaystyle
\exists\Pi_c\in\{0,1\}^{\leq\log n}\mbox{ such that }
\left|
\tau_J(n)
-
\max_{\Pi_{\mathsf{pre}},\Pi_{\mathsf{Dis}}
\in\{0,1\}^{\leq\log n}}
\left|
\Delta_{\Pi_{\mathsf{pre}},\Pi_{\mathsf{Dis}}}(\Pi_c)
\right|
\right|
\leq\gamma(n):
\end{array}
J\leftarrow[M(n)]
\right]
\nonumber\\
&\qquad
\leq
\frac{2n}{M(n)}
\leq
\frac{1}{64\alpha(n)}.
\label{eq:bad-threshold}
\end{align}
Indeed, for each fixed $\Pi_c$, at most one $j\in[M(n)]$ can satisfy
the inequality because consecutive thresholds are separated
by $4\gamma(n)$.  There are fewer than $2n$ possible descriptions
$\Pi_c$, which proves \eqref{eq:bad-threshold}.

Suppose that the event in \eqref{eq:all-estimates-accurate} occurs and
the event in \eqref{eq:bad-threshold} does not occur.  Fix any
$\Pi_c\in\{0,1\}^{\leq\log n}$.  If $\Pi_c$ satisfies
\eqref{eq:exact-selection-rule} for $j=J$, then
\begin{align*}
&\max_{\Pi_{\mathsf{pre}},\Pi_{\mathsf{Dis}}
\in\{0,1\}^{\leq\log n}}
\left|
\Delta_{\Pi_{\mathsf{pre}},\Pi_{\mathsf{Dis}}}(\Pi_c)
\right|
\leq\tau_J(n)
\\
&\quad\Longrightarrow
\max_{\Pi_{\mathsf{pre}},\Pi_{\mathsf{Dis}}
\in\{0,1\}^{\leq\log n}}
\left|
\Delta_{\Pi_{\mathsf{pre}},\Pi_{\mathsf{Dis}}}(\Pi_c)
\right|
<\tau_J(n)-\gamma(n)
\\
&\quad\Longrightarrow
\max_{\Pi_{\mathsf{pre}},\Pi_{\mathsf{Dis}}
\in\{0,1\}^{\leq\log n}}
\left|
\widehat\Delta_{\Pi_{\mathsf{pre}},\Pi_{\mathsf{Dis}}}(\Pi_c)
\right|
<\tau_J(n).
\end{align*}
The first implication uses the complement of the event in
\eqref{eq:bad-threshold}, and the second uses
\eqref{eq:all-estimates-accurate}.  Conversely, if $\Pi_c$ does not
satisfy \eqref{eq:exact-selection-rule} for $j=J$, then
\begin{align*}
&\max_{\Pi_{\mathsf{pre}},\Pi_{\mathsf{Dis}}
\in\{0,1\}^{\leq\log n}}
\left|
\Delta_{\Pi_{\mathsf{pre}},\Pi_{\mathsf{Dis}}}(\Pi_c)
\right|
>\tau_J(n)
\\
&\quad\Longrightarrow
\max_{\Pi_{\mathsf{pre}},\Pi_{\mathsf{Dis}}
\in\{0,1\}^{\leq\log n}}
\left|
\Delta_{\Pi_{\mathsf{pre}},\Pi_{\mathsf{Dis}}}(\Pi_c)
\right|
>\tau_J(n)+\gamma(n)
\\
&\quad\Longrightarrow
\max_{\Pi_{\mathsf{pre}},\Pi_{\mathsf{Dis}}
\in\{0,1\}^{\leq\log n}}
\left|
\widehat\Delta_{\Pi_{\mathsf{pre}},\Pi_{\mathsf{Dis}}}(\Pi_c)
\right|
>\tau_J(n).
\end{align*}
Combining the preceding two implications, we obtain, for every
$\Pi_c\in\{0,1\}^{\leq\log n}$,
\begin{align*}
&
\max_{\Pi_{\mathsf{pre}},\Pi_{\mathsf{Dis}}
\in\{0,1\}^{\leq\log n}}
\left|
\widehat\Delta_{\Pi_{\mathsf{pre}},\Pi_{\mathsf{Dis}}}(\Pi_c)
\right|
\leq\tau_J(n)
\\
&\qquad\Longleftrightarrow
\max_{\Pi_{\mathsf{pre}},\Pi_{\mathsf{Dis}}
\in\{0,1\}^{\leq\log n}}
\left|
\Delta_{\Pi_{\mathsf{pre}},\Pi_{\mathsf{Dis}}}(\Pi_c)
\right|
\leq\tau_J(n).
\end{align*}
Thus, the descriptions satisfying the empirical condition
\eqref{eq:empirical-selection-rule} are exactly the descriptions
satisfying the exact condition \eqref{eq:exact-selection-rule} with
$j=J$.

By Step~3 of $\mathsf{Select}$,
$\Pi_{\mathsf{candidate}}$ is the lexicographically first description
satisfying the empirical condition.  By the definition of $\Pi_J$,
$\Pi_J$ is the lexicographically first description satisfying the
exact condition with $j=J$.  Therefore,
\[
\Pi_{\mathsf{candidate}}=\Pi_J.
\]
Combining \eqref{eq:all-estimates-accurate} and
\eqref{eq:bad-threshold} now gives
\begin{align}
&\Pr\left[
\Pi_{\mathsf{candidate}}\neq\Pi_J:
\begin{array}{c}
\{x_i\}_{i\in[s(n)]}
\leftarrow c(1^n)^{\otimes s(n)},
\\
\left(
\left\{
\widehat\Delta_{\Pi_{\mathsf{pre}},\Pi_{\mathsf{Dis}}}(\Pi_c)
\right\}_{\substack{
\Pi_{\mathsf{pre}},\Pi_{\mathsf{Dis}},\Pi_c
\in\{0,1\}^{\leq\log n}}},
J,
\Pi_{\mathsf{candidate}}
\right)
\leftarrow
\mathsf{Select}(\{x_i\}_{i\in[s(n)]})
\end{array}
\right]
\nonumber\\
&\qquad
\leq
\frac{1}{64\alpha(n)}
+
\frac{1}{64\alpha(n)}
=
\frac{1}{32\alpha(n)}.
\label{eq:selector-mismatch}
\end{align}
This proves \eqref{eq:candidate-equals-Pi-J}.

\medskip
\noindent
\emph{Finally, we prove \eqref{eq:goal} by comparing the actual learner
experiment with an intermediate experiment that outputs a sample from
$U^{t_c(n)}(\Pi_J)$.}  First,
\begin{align}
&\left|
\Pr\left[1\leftarrow
\mathsf{Dis}(\{x_i\}_{i\in[s(n)]},x^*):
\begin{array}{c}
\{x_i\}_{i\in[s(n)]}
\leftarrow c(1^n)^{\otimes s(n)},
\\
x^*\leftarrow L(\{x_i\}_{i\in[s(n)]})
\end{array}
\right]
\right.
\nonumber\\
&\hspace{8mm}\left.
-
\Pr\left[
1\leftarrow
\mathsf{Dis}(\{x_i\}_{i\in[s(n)]},x^*):
\begin{array}{c}
\{x_i\}_{i\in[s(n)]}
\leftarrow c(1^n)^{\otimes s(n)},
\\
J\leftarrow[M(n)],
\\
x^*\leftarrow U^{t_c(n)}(\Pi_J)
\end{array}
\right]
\right|
\leq
\frac{1}{32\alpha(n)}.
\label{eq:actual-to-intermediate}
\end{align}
To prove \eqref{eq:actual-to-intermediate}, couple the two experiments
by using the same input samples, the same $J$, the same random tape for
the final invocation of $U^{t_c(n)}$, and the same random tape for
$\mathsf{Dis}$.  In the first experiment, generate the remaining output
of $\mathsf{Select}$ according to its definition.  If
$\Pi_{\mathsf{candidate}}=\Pi_J$, the two coupled experiments give
identical inputs to $\mathsf{Dis}$ and hence identical outputs.  Their
acceptance probabilities therefore differ by at most
\begin{align*}
&\Pr\left[
\begin{array}{c}
\Pi_{\mathsf{candidate}}\neq\Pi_J:
\\
\{x_i\}_{i\in[s(n)]}
\leftarrow c(1^n)^{\otimes s(n)},
\\
\left(
\left\{
\widehat\Delta_{\Pi_{\mathsf{pre}},\Pi_{\mathsf{Dis}}}(\Pi_c)
\right\}_{\substack{
\Pi_{\mathsf{pre}},\Pi_{\mathsf{Dis}},\Pi_c
\in\{0,1\}^{\leq\log n}}},
J,
\Pi_{\mathsf{candidate}}
\right)
\leftarrow
\mathsf{Select}(\{x_i\}_{i\in[s(n)]})
\end{array}
\right],
\end{align*}
which is at most $1/(32\alpha(n))$ by
\eqref{eq:selector-mismatch}.

We next compare the intermediate and honest experiments:
\begin{align}
&\left|
\Pr\left[
1\leftarrow
\mathsf{Dis}(\{x_i\}_{i\in[s(n)]},x^*):
\begin{array}{c}
\{x_i\}_{i\in[s(n)]}
\leftarrow c(1^n)^{\otimes s(n)},
\\
J\leftarrow[M(n)],
\\
x^*\leftarrow U^{t_c(n)}(\Pi_J)
\end{array}
\right]
\right.
\nonumber\\
&\hspace{8mm}\left.
-
\Pr\left[
1\leftarrow
\mathsf{Dis}(\{x_i\}_{i\in[s(n)]},x):
\begin{array}{c}
\{x_i\}_{i\in[s(n)]}
\leftarrow c(1^n)^{\otimes s(n)},
\\
x\leftarrow c(1^n)
\end{array}
\right]
\right|
\leq
\frac{1}{2\alpha(n)}.
\label{eq:intermediate-to-honest}
\end{align}

For all sufficiently large $n$, let
$\Pi_{\mathsf{Dis}}\in\{0,1\}^{\leq\log n}$ be a description that
implements $\mathsf{Dis}$.  We have
\begin{align*}
&\left|
\Pr\left[
1\leftarrow
\mathsf{Dis}(\{x_i\}_{i\in[s(n)]},x^*):
\begin{array}{c}
\{x_i\}_{i\in[s(n)]}
\leftarrow c(1^n)^{\otimes s(n)},
\\
J\leftarrow[M(n)],
\\
x^*\leftarrow U^{t_c(n)}(\Pi_J)
\end{array}
\right]
\right.
\\
&\hspace{8mm}\left.
-
\Pr\left[
1\leftarrow
\mathsf{Dis}(\{x_i\}_{i\in[s(n)]},x):
\begin{array}{c}
\{x_i\}_{i\in[s(n)]}
\leftarrow c(1^n)^{\otimes s(n)},
\\
x\leftarrow c(1^n)
\end{array}
\right]
\right|
\\
&\qquad=
\left|
\frac{1}{M(n)}
\sum_{j=1}^{M(n)}
\Delta_{\Pi_{\mathsf{true}},\Pi_{\mathsf{Dis}}}(\Pi_j)
\right|
\\
&\qquad\leq
\frac{1}{M(n)}
\sum_{j=1}^{M(n)}
\tau_j(n)
\\
&\qquad\leq
\frac{1}{2\alpha(n)}.
\end{align*}

The first equality follows from
\eqref{eq:Pi-J-independent} and the definition of
$\Delta_{\Pi_{\mathsf{true}},\Pi_{\mathsf{Dis}}}(\pi)$.
The first inequality follows from the triangle inequality and
\eqref{eq:exact-selection-rule}, which give
\[
\left|
\Delta_{\Pi_{\mathsf{true}},\Pi_{\mathsf{Dis}}}(\Pi_j)
\right|
\leq
\tau_j(n)
\]
for every $j\in[M(n)]$.  This proves
\eqref{eq:intermediate-to-honest}.

Finally, the triangle inequality together with
\eqref{eq:actual-to-intermediate} and
\eqref{eq:intermediate-to-honest} gives
\[
\frac{1}{32\alpha(n)}
+
\frac{1}{2\alpha(n)}
<
\frac{1}{\alpha(n)},
\]
and therefore proves \eqref{eq:goal}.

There are fewer than $(2n)^3$ triples of descriptions.  For each triple
and each $r\in[s(n)]$, $\mathsf{Select}$ generates $s(n)$ presamples
and performs two $t_{\mathsf{Dis}}(n)$-time simulations.  Hence, $L$
runs in time polynomial in $n$, $\alpha(n)$, $t_c(n)$, and
$t_{\mathsf{Dis}}(n)$. 
\end{proof}

\subsection{Other Feasibility Results}
\paragraph{Security against a large fraction of Non-Uniform Algorithms.}
\begin{proposition}\label{thm:PAC_large_fraction}
Let $\cD$ be a $t_c(n)$-time family of uniform randomized algorithms over $n$-bits.
Let $\mathsf{Dis}$ be a $t_{\mathsf{Dis}}(n)$-time randomized algorithm that takes an advice $z\in\bit^{p(n)}$ for a polynomial $p$, and challenges $x_1,...,x_{s(n)}\in\bit^n$ for a polynomial $s$, and outputs $1$ or $0$.
For any polynomials $\alpha$ and $\delta$, there exist polynomials $t_{\cL}$ and $s$, and $t_{\cL}(n,t_{\mathsf{Dis}}(n),t_c(n))$-time randomized algorithm $\cL$ such that the following is satisfied:
For all $c\in\cD$, we have
\begin{align*}
&\Bigg|
\Pr[1\la\mathsf{Dis}(z,\{x_i\}_{i\in[s(n)]},x^*):
\begin{array}{ll}
     & \{x_i\}_{i\in[s(n)]}\la c^{\otimes s(n)}\\
     & x^*\la\cL(\{x_i\}_{i\in[s(n)]})
\end{array}
]\\
&\hspace{2cm}-
\Pr[1\la\mathsf{Dis}(z,\{x_i\}_{i\in[s(n)]},x):
\begin{array}{ll}
    &\{ x_i \}_{i\in[s(n)] }\la c^{\otimes s(n)} \\
    & x \la c
\end{array}
]
\Bigg|
\leq 1/\alpha(n)
\end{align*}
with probability at least $1-1/\delta(n)$ over $z\la\bit^{p(n)}$ for all sufficiently large $n\in\N$.
\end{proposition}

\begin{proof}[Proof of Proposition~\ref{thm:PAC_large_fraction}]
The proof uses the same stable-selection argument as the proof of
\cref{thm:CI_Learning}, but it is not a formal consequence of that theorem.
Indeed, applying \cref{thm:CI_Learning} to a distinguisher that samples
$z\leftarrow\{0,1\}^{p(n)}$ internally controls only the signed gap
averaged over $z$.  Positive and negative gaps may cancel, whereas the
present proposition requires the absolute gap to be small for a large
fraction of advice strings.  To prevent this cancellation, we estimate
the second moment of the gap over $z$.
We give the full argument for clarity.

We use the intended convention that $\mathcal D$ is a family of uniform
randomized algorithms and that every fixed $c\in\mathcal D$ runs in
time $t_c(n)$.  Without loss of generality, assume that
$\alpha(n),\delta(n)\geq 1$.  Let
\begin{align*}
M(n)
&:=
2^{\left\lceil
\log_2\bigl(128n\alpha(n)^2\delta(n)\bigr)
\right\rceil},
\\
\gamma(n)
&:=
\frac{1}{256M(n)\alpha(n)^2\delta(n)},
\\
q(n)
&:=
\left\lceil
\frac{2}{\gamma(n)^2}
\ln\bigl(512n^2\alpha(n)^2\delta(n)\bigr)
\right\rceil,
\\
s(n)
&:=2q(n).
\end{align*}
The definition of $M$ gives
\[
128n\alpha(n)^2\delta(n)
\leq M(n)
<256n\alpha(n)^2\delta(n).
\]
In particular, $M$, $1/\gamma$, $q$, and $s$ are polynomials.  For
every $j\in[M(n)]$, let
\[
\tau_j(n)
:=
\frac{1}{64\alpha(n)^2\delta(n)}
+
\frac{j}{64M(n)\alpha(n)^2\delta(n)}.
\]
Thus,
\[
\frac{1}{64\alpha(n)^2\delta(n)}
<
\tau_j(n)
\leq
\frac{1}{32\alpha(n)^2\delta(n)},
\]
and two consecutive thresholds are separated by $4\gamma(n)$.

We first define two randomized subroutines.

\medskip
\noindent
$\mathsf{Gap}(z,\Pi_{\mathsf{pre}},\Pi_c,x)$:
\begin{enumerate}
  \item Generate
  \begin{align*}
  \{X_i\}_{i\in[s(n)]}
  &\leftarrow
  U^{t_c(n)}(\Pi_{\mathsf{pre}})^{\otimes s(n)},
  \\
  x^*
  &\leftarrow
  U^{t_c(n)}(\Pi_c),
  \\
  b^*
  &\leftarrow
  \mathsf{Dis}(z,\{X_i\}_{i\in[s(n)]},x^*),
  \\
  b
  &\leftarrow
  \mathsf{Dis}(z,\{X_i\}_{i\in[s(n)]},x).
  \end{align*}

  \item Output $b^*-b$.
\end{enumerate}

\medskip
\noindent
$\mathsf{Select}(\{x_i\}_{i\in[s(n)]})$:
\begin{enumerate}
  \item For every $r\in[q(n)]$ and $a\in\{1,2\}$, set
  \[
  x_{r,a}:=x_{2(r-1)+a}.
  \]

  \item For every
  $\Pi_{\mathsf{pre}},\Pi_c\in\{0,1\}^{\leq\log n}$, perform the
  following local computation.  For every $r\in[q(n)]$, generate
  \begin{align*}
  z_r
  &\leftarrow\{0,1\}^{p(n)},
  \\
  y_{r,1}
  &\leftarrow
  \mathsf{Gap}(z_r,\Pi_{\mathsf{pre}},\Pi_c,x_{r,1}),
  \\
  y_{r,2}
  &\leftarrow
  \mathsf{Gap}(z_r,\Pi_{\mathsf{pre}},\Pi_c,x_{r,2}),
  \end{align*}
  and set
  \[
  \widehat\Gamma_{\Pi_{\mathsf{pre}}}(\Pi_c)
  :=
  \frac{1}{q(n)}
  \sum_{r=1}^{q(n)}y_{r,1}y_{r,2}.
  \]
  The variables generated in this step are local to the current pair
  $(\Pi_{\mathsf{pre}},\Pi_c)$.  In particular, the two invocations of
  $\mathsf{Gap}$ displayed above share $z_r$ and have independent random
  tapes.

  \item Sample
  \[
  J\leftarrow[M(n)].
  \]

  \item Let $\Pi_{\mathsf{candidate}}$ be the lexicographically first
  $\Pi_c\in\{0,1\}^{\leq\log n}$ satisfying
  \begin{align}
  \max_{\Pi_{\mathsf{pre}}\in\{0,1\}^{\leq\log n}}
  \widehat\Gamma_{\Pi_{\mathsf{pre}}}(\Pi_c)
  \leq
  \tau_J(n).
  \label{eq:prop54-empirical-selection}
  \end{align}
  If no such description exists, let $\Pi_{\mathsf{candidate}}$ be an
  arbitrary fixed description.

  \item Output
  \[
  \left(
  \left\{
  \widehat\Gamma_{\Pi_{\mathsf{pre}}}(\Pi_c)
  \right\}_{\substack{
  \Pi_{\mathsf{pre}},\Pi_c
  \in\{0,1\}^{\leq\log n}}},
  J,
  \Pi_{\mathsf{candidate}}
  \right).
  \]
\end{enumerate}
\medskip

We now define the learner $L$.

\medskip
\noindent
$L(\{x_i\}_{i\in[s(n)]})$:
\begin{enumerate}
  \item Run
  \begin{align*}
  &\left(
  \left\{
  \widehat\Gamma_{\Pi_{\mathsf{pre}}}(\Pi_c)
  \right\}_{\substack{
  \Pi_{\mathsf{pre}},\Pi_c
  \in\{0,1\}^{\leq\log n}}},
  J,
  \Pi_{\mathsf{candidate}}
  \right)\leftarrow
  \mathsf{Select}(\{x_i\}_{i\in[s(n)]}).
  \end{align*}

  \item Run
  \[
  x^*\leftarrow U^{t_c(n)}(\Pi_{\mathsf{candidate}})
  \]
  and output $x^*$.
\end{enumerate}
\medskip

This completes the definition of $L$.  We prove that it satisfies the
required conclusion.  Fix any $c\in\mathcal D$.  For every
$z\in\{0,1\}^{p(n)}$ and
$\Pi_{\mathsf{pre}},\Pi_c\in\{0,1\}^{\leq\log n}$, define
\begin{align*}
\Delta_{\Pi_{\mathsf{pre}},z}(\Pi_c)
:={}&
\Pr\left[
1\leftarrow
\mathsf{Dis}(z,\{X_i\}_{i\in[s(n)]},x^*):
\begin{array}{c}
\{X_i\}_{i\in[s(n)]}
\leftarrow
U^{t_c(n)}(\Pi_{\mathsf{pre}})^{\otimes s(n)},
\\
x^*\leftarrow U^{t_c(n)}(\Pi_c)
\end{array}
\right]
\\
&-
\Pr\left[1\leftarrow
\mathsf{Dis}(z,\{X_i\}_{i\in[s(n)]},x):
\begin{array}{c}
\{X_i\}_{i\in[s(n)]}
\leftarrow
U^{t_c(n)}(\Pi_{\mathsf{pre}})^{\otimes s(n)},
\\
x\leftarrow c(1^n)
\end{array}
\right],
\\
\Gamma_{\Pi_{\mathsf{pre}}}(\Pi_c)
:={}&
\mathbb E\left[
\Delta_{\Pi_{\mathsf{pre}},z}(\Pi_c)^2:
z\leftarrow\{0,1\}^{p(n)}
\right],
\\
\Gamma(\Pi_c)
:={}&
\max_{\Pi_{\mathsf{pre}}\in\{0,1\}^{\leq\log n}}
\Gamma_{\Pi_{\mathsf{pre}}}(\Pi_c).
\end{align*}

\medskip
\noindent
\emph{First, we show that all values returned by $\mathsf{Select}$
estimate the corresponding second moments simultaneously.}  More
precisely, we prove
\begin{align}
&\Pr\left[
\begin{array}{c}
\left|
\widehat\Gamma_{\Pi_{\mathsf{pre}}}(\Pi_c)
-
\Gamma_{\Pi_{\mathsf{pre}}}(\Pi_c)
\right|
\leq\gamma(n)
\\
\text{for all }
\Pi_{\mathsf{pre}},\Pi_c
\in\{0,1\}^{\leq\log n}
\end{array}
:
\begin{array}{ll}
\{x_i\}_{i\in[s(n)]}
\leftarrow c(1^n)^{\otimes s(n)},
\\
\begin{aligned}
&\left(
\left\{
\widehat\Gamma_{\Pi_{\mathsf{pre}}}(\Pi_c)
\right\}_{\substack{
\Pi_{\mathsf{pre}},\Pi_c
\in\{0,1\}^{\leq\log n}}},
J,
\Pi_{\mathsf{candidate}}
\right)
\\
&\qquad\leftarrow
\mathsf{Select}(\{x_i\}_{i\in[s(n)]})
\end{aligned}
\end{array}
\right]
\geq
1-
\frac{1}{64\alpha(n)^2\delta(n)}.
\label{eq:prop54-all-estimates}
\end{align}

To prove \eqref{eq:prop54-all-estimates}, fix one pair
$(\Pi_{\mathsf{pre}},\Pi_c)$.  For each fixed
$z\in\{0,1\}^{p(n)}$, the definition of $\mathsf{Gap}$ gives
\begin{align}
&\mathbb E\left[
y:
\begin{array}{c}
x\leftarrow c(1^n),\\
y\leftarrow
\mathsf{Gap}(z,\Pi_{\mathsf{pre}},\Pi_c,x)
\end{array}
\right]
=
\Delta_{\Pi_{\mathsf{pre}},z}(\Pi_c).
\label{eq:prop54-one-gap-expectation}
\end{align}
The two probabilities in the definition of $\Delta$ are exactly the
two marginal expectations in $\mathbb E[b^*-b]$; hence
\eqref{eq:prop54-one-gap-expectation} follows by linearity of
expectation.

Furthermore, we have
\begin{align}
&\mathbb E\left[
y_1y_2:
\begin{array}{c}
z\leftarrow\{0,1\}^{p(n)},
\\
(x_1,x_2)\leftarrow c(1^n)^{\otimes 2},
\\
y_1\leftarrow
\mathsf{Gap}(z,\Pi_{\mathsf{pre}},\Pi_c,x_1),
\\
y_2\leftarrow
\mathsf{Gap}(z,\Pi_{\mathsf{pre}},\Pi_c,x_2)
\end{array}
\right]
\nonumber\\
&\qquad=
\mathbb E\left[
\Delta_{\Pi_{\mathsf{pre}},z}(\Pi_c)^2:
z\leftarrow\{0,1\}^{p(n)}
\right]
=
\Gamma_{\Pi_{\mathsf{pre}}}(\Pi_c).
\label{eq:prop54-product-expectation}
\end{align}

For the fixed pair, the $q(n)$ variables
$y_{1,1}y_{1,2},\ldots,y_{q(n),1}y_{q(n),2}$ are independent, take
values in $[-1,1]$, and have the expectation in
\eqref{eq:prop54-product-expectation}.  Hoeffding's inequality gives
\begin{align}
&\Pr\left[
\begin{array}{c}
\left|
\widehat\Gamma_{\Pi_{\mathsf{pre}}}(\Pi_c)
-
\Gamma_{\Pi_{\mathsf{pre}}}(\Pi_c)
\right|
>
\gamma(n)
\end{array}
:
\begin{array}{c}
\{x_i\}_{i\in[s(n)]}
\leftarrow c(1^n)^{\otimes s(n)},
\\
\begin{aligned}
&\left(
\left\{
\widehat\Gamma_{\Pi_{\mathsf{pre}}}(\Pi_c)
\right\}_{\substack{
\Pi_{\mathsf{pre}},\Pi_c
\in\{0,1\}^{\leq\log n}}},
J,
\Pi_{\mathsf{candidate}}
\right)
\\
&\qquad\leftarrow
\mathsf{Select}(\{x_i\}_{i\in[s(n)]})
\end{aligned}
\end{array}
\right]
\nonumber\\
&\qquad\leq
2\exp\left(-\frac{q(n)\gamma(n)^2}{2}\right).
\label{eq:prop54-one-estimate}
\end{align}
Since $|\{0,1\}^{\leq\log n}|<2n$, a union bound over fewer than
$(2n)^2$ pairs gives \eqref{eq:prop54-all-estimates}.

\medskip
\noindent
\emph{Second, we show that, except with small probability, the
description selected by $\mathsf{Select}$ equals a fixed description
independent of the input samples.}  For every fixed
$j\in[M(n)]$, let $\Pi_j$ be the lexicographically first
$\Pi_c\in\{0,1\}^{\leq\log n}$ satisfying
\begin{align}
\Gamma(\Pi_c)
\leq
\tau_j(n).
\label{eq:prop54-exact-selection}
\end{align}
This description is well-defined for all sufficiently large $n$.
Indeed, since the fixed $c$ is a uniform $t_c(n)$-time algorithm,
there is a fixed description
$\Pi_{\mathsf{true}}\in\{0,1\}^{\leq\log n}$ such that
\[
U^{t_c(n)}(\Pi_{\mathsf{true}})
\equiv c(1^n).
\]
It follows that
\[
\Delta_{\Pi_{\mathsf{pre}},z}(\Pi_{\mathsf{true}})=0
\]
for every
$\Pi_{\mathsf{pre}}\in\{0,1\}^{\leq\log n}$ and every
$z\in\{0,1\}^{p(n)}$.  Consequently,
$\Gamma(\Pi_{\mathsf{true}})=0$, so
$\Pi_{\mathsf{true}}$ satisfies \eqref{eq:prop54-exact-selection}.

Once $c$, $n$, and $j$ are fixed, all values defining $\Gamma$ are
fixed real numbers.  Thus, $\Pi_j$ is fixed independently of
$\{x_i\}_{i\in[s(n)]}$.  Since $J$ is also sampled independently of
the input samples, for every
$\{a_i\}_{i\in[s(n)]}$ in the support of
$c(1^n)^{\otimes s(n)}$ and every
description $\pi$,
\begin{align}
&\Pr\left[
\{x_i=a_i\}_{i\in[s(n)]}
\ \wedge\ 
\Pi_J=\pi:
\begin{array}{c}
\{x_i\}_{i\in[s(n)]}\leftarrow c(1^n)^{\otimes s(n)},
\\
J\leftarrow[M(n)]
\end{array}
\right]
\nonumber\\
&\quad=
\sum_{\substack{j\in[M(n)]:\\\Pi_j=\pi}}
\frac{1}{M(n)}
\Pr\left[\{x_i=a_i\}_{i\in[s(n)]}:
\begin{array}{c}
\{x_i\}_{i\in[s(n)]}\leftarrow c(1^n)^{\otimes s(n)}
\end{array}
\right]
\nonumber\\
&\quad=
\Pr\left[
\{x_i=a_i\}_{i\in[s(n)]}:
\begin{array}{c}
\{x_i\}_{i\in[s(n)]}\leftarrow c(1^n)^{\otimes s(n)}
\end{array}
\right]
\Pr\left[
\Pi_J=\pi:
J\leftarrow[M(n)]
\right].
\label{eq:prop54-Pi-J-independent}
\end{align}

We now prove that the two descriptions are equal with high probability:
\begin{align}
&\Pr\left[
\Pi_{\mathsf{candidate}}=\Pi_J:
\begin{array}{c}
\{x_i\}_{i\in[s(n)]}
\leftarrow c(1^n)^{\otimes s(n)},
\\
\begin{aligned}
&\left(
\left\{
\widehat\Gamma_{\Pi_{\mathsf{pre}}}(\Pi_c)
\right\}_{\substack{
\Pi_{\mathsf{pre}},\Pi_c
\in\{0,1\}^{\leq\log n}}},
J,
\Pi_{\mathsf{candidate}}
\right)
\\
&\qquad\leftarrow
\mathsf{Select}(\{x_i\}_{i\in[s(n)]})
\end{aligned}
\end{array}
\right]
\geq
1-
\frac{1}{32\alpha(n)^2\delta(n)}.
\label{eq:prop54-candidate-equals-Pi-J}
\end{align}
First, the randomized threshold satisfies
\begin{align}
&\Pr\left[
\displaystyle
\exists\Pi_c\in\{0,1\}^{\leq\log n}
\text{ such that }
\left|
\tau_J(n)-\Gamma(\Pi_c)
\right|
\leq\gamma(n):
\begin{array}{c}
J\leftarrow[M(n)]
\end{array}
\right]
\nonumber\\
&\qquad\leq
\frac{2n}{M(n)}
\leq
\frac{1}{64\alpha(n)^2\delta(n)}.
\label{eq:prop54-bad-threshold}
\end{align}
For each fixed $\Pi_c$, at most one $j\in[M(n)]$ can satisfy the
displayed inequality because consecutive thresholds are separated by
$4\gamma(n)$.  There are fewer than $2n$ possible descriptions
$\Pi_c$, which proves \eqref{eq:prop54-bad-threshold}.

Suppose that the event in \eqref{eq:prop54-all-estimates} occurs and
the event in \eqref{eq:prop54-bad-threshold} does not occur. 
For every $\Pi_c\in\{0,1\}^{\leq\log n}$,
\begin{align*}
\left|
\max_{\Pi_{\mathsf{pre}}\in\{0,1\}^{\leq\log n}}
\widehat\Gamma_{\Pi_{\mathsf{pre}}}(\Pi_c)
-
\Gamma(\Pi_c)
\right|
\leq\gamma(n).
\end{align*}
The complement of the event in \eqref{eq:prop54-bad-threshold} then
gives, for every $\Pi_c\in\{0,1\}^{\leq\log n}$,
\begin{align*}
&
\max_{\Pi_{\mathsf{pre}}\in\{0,1\}^{\leq\log n}}
\widehat\Gamma_{\Pi_{\mathsf{pre}}}(\Pi_c)
\leq\tau_J(n)
\\
&\qquad\Longleftrightarrow
\Gamma(\Pi_c)
\leq\tau_J(n).
\end{align*}
Hence, the descriptions satisfying the empirical condition
\eqref{eq:prop54-empirical-selection} are exactly the descriptions
satisfying the exact condition \eqref{eq:prop54-exact-selection} with
$j=J$.  By the definition of $\Pi_{\mathsf{candidate}}$ and the
definition of $\Pi_J$, both are the lexicographically first description
in this same set.  Therefore,
\[
\Pi_{\mathsf{candidate}}=\Pi_J.
\]
Combining \eqref{eq:prop54-all-estimates} and
\eqref{eq:prop54-bad-threshold} proves
\eqref{eq:prop54-candidate-equals-Pi-J}.

\medskip
\noindent
\emph{Finally, we show that the distinguishing gap is small for all but
a $1/\delta(n)$ fraction of advice strings.}  For each fixed
$z\in\{0,1\}^{p(n)}$, define the actual gap
\begin{align*}
A(z)
:={}&
\Pr\left[
1\leftarrow
\mathsf{Dis}(z,\{x_i\}_{i\in[s(n)]},x^*):
\begin{array}{c}
\{x_i\}_{i\in[s(n)]}\leftarrow c(1^n)^{\otimes s(n)},
\\
x^*\leftarrow L(\{x_i\}_{i\in[s(n)]})
\end{array}
\right]
\\
&-
\Pr\left[
1\leftarrow
\mathsf{Dis}(z,\{x_i\}_{i\in[s(n)]},x):
\begin{array}{c}
\{x_i\}_{i\in[s(n)]}\leftarrow c(1^n)^{\otimes s(n)},
\\
x\leftarrow c(1^n)
\end{array}
\right],
\end{align*}
and the intermediate gap
\begin{align*}
\widetilde A(z)
:={}&
\Pr\left[
1\leftarrow
\mathsf{Dis}(z,\{x_i\}_{i\in[s(n)]},x^*):
\begin{array}{c}
\{x_i\}_{i\in[s(n)]}\leftarrow c(1^n)^{\otimes s(n)},
\\
J\leftarrow[M(n)],
\\
x^*\leftarrow U^{t_c(n)}(\Pi_J)
\end{array}
\right]
\\
&-
\Pr\left[
1\leftarrow
\mathsf{Dis}(z,\{x_i\}_{i\in[s(n)]},x):
\begin{array}{c}
\{x_i\}_{i\in[s(n)]}\leftarrow c(1^n)^{\otimes s(n)},
\\
x\leftarrow c(1^n)
\end{array}
\right].
\end{align*}

We first compare these two gaps.  For every fixed
$z\in\{0,1\}^{p(n)}$,
\begin{align}
|A(z)-\widetilde A(z)|
&\leq
\Pr\left[
\Pi_{\mathsf{candidate}}\neq\Pi_J:
\begin{array}{c}
\{x_i\}_{i\in[s(n)]}
\leftarrow c(1^n)^{\otimes s(n)},
\\
\begin{aligned}
&\left(
\left\{
\widehat\Gamma_{\Pi_{\mathsf{pre}}}(\Pi_c)
\right\}_{\substack{
\Pi_{\mathsf{pre}},\Pi_c
\in\{0,1\}^{\leq\log n}}},
J,
\Pi_{\mathsf{candidate}}
\right)
\\
&\qquad\leftarrow
\mathsf{Select}(\{x_i\}_{i\in[s(n)]})
\end{aligned}
\end{array}
\right]
\nonumber\\
&\leq
\frac{1}{32\alpha(n)^2\delta(n)}.
\label{eq:prop54-actual-to-intermediate}
\end{align}
For the first inequality, couple the two experiments by using the same
input samples, the same $J$, the same random tape for the final
invocation of $U^{t_c(n)}$, and the same random tape for
$\mathsf{Dis}$.  Generate the remaining output of $\mathsf{Select}$
according to its definition in the actual experiment.  Whenever
$\Pi_{\mathsf{candidate}}=\Pi_J$, the coupled invocations of
$\mathsf{Dis}$ have identical inputs and outputs.  The second
inequality follows from \eqref{eq:prop54-candidate-equals-Pi-J}.

We next bound the second moment of the intermediate gap.  By
\eqref{eq:prop54-Pi-J-independent},
\begin{align*}
\widetilde A(z)
=
\frac{1}{M(n)}
\sum_{j=1}^{M(n)}
\Delta_{\Pi_{\mathsf{true}},z}(\Pi_j).
\end{align*}
Therefore, Jensen's inequality and
\eqref{eq:prop54-exact-selection} give
\begin{align}
&\mathbb E\left[
\widetilde A(z)^2:
z\leftarrow\{0,1\}^{p(n)}
\right]
\nonumber\\
&\quad\leq
\frac{1}{M(n)}
\sum_{j=1}^{M(n)}
\mathbb E\left[
\Delta_{\Pi_{\mathsf{true}},z}(\Pi_j)^2:
z\leftarrow\{0,1\}^{p(n)}
\right]
\nonumber\\
&\quad\leq
\frac{1}{M(n)}
\sum_{j=1}^{M(n)}
\Gamma(\Pi_j)
\nonumber\\
&\quad\leq
\frac{1}{M(n)}
\sum_{j=1}^{M(n)}
\tau_j(n)
\leq
\frac{1}{32\alpha(n)^2\delta(n)}.
\label{eq:prop54-intermediate-second-moment}
\end{align}

Since $\alpha(n),\delta(n)\geq1$, the right-hand side of
\eqref{eq:prop54-actual-to-intermediate} is at most
$1/(2\alpha(n))$.  Thus,
\begin{align*}
&\Pr\left[
|A(z)|>\frac{1}{\alpha(n)}:
z\leftarrow\{0,1\}^{p(n)}
\right]
\\
&\quad\leq
\Pr\left[
|\widetilde A(z)|>\frac{1}{2\alpha(n)}:
z\leftarrow\{0,1\}^{p(n)}
\right]
\\
&\quad\leq
4\alpha(n)^2
\mathbb E\left[
\widetilde A(z)^2:
z\leftarrow\{0,1\}^{p(n)}
\right]
\\
&\quad\leq
\frac{1}{8\delta(n)}
\leq
\frac{1}{\delta(n)},
\end{align*}
where the second inequality is Markov's inequality applied to
$\widetilde A(z)^2$.  Equivalently, with probability at least
$1-1/\delta(n)$ over $z\leftarrow\{0,1\}^{p(n)}$, the absolute
distinguishing gap in the statement is at most $1/\alpha(n)$.

There are fewer than $(2n)^2$ pairs of descriptions.  For each pair and
each $r\in[q(n)]$, $\mathsf{Select}$ invokes $\mathsf{Gap}$ twice, and
each invocation generates $s(n)$ presamples and performs two
$t_{\mathsf{Dis}}(n)$-time computations.  Hence, $L$ runs in time
polynomial in $n$, $\alpha(n)$, $\delta(n)$, $t_c(n)$, and
$t_{\mathsf{Dis}}(n)$.  This completes the proof.
\end{proof}

\section{Feasibility and Impossibility of CI-PAC-Learning and SI-PAC-Learning}\label{sec:CI_PAC}

\fullversiononly{In this work, we study the feasibility and impossibility of CI-PAC-learning.}

\subsection{Learning Algorithm with Multiple-Bit Outputs}

\fullversiononly{\subsubsection{Impossibility}}

\begin{theorem}[Impossibility of SI-PAC-learning for uniform algorithms]\label{thm:PKE}
Suppose that infinitely-often PKE exists.
Then, there exists a polynomial $\alpha$, and a family $\cC=\{\cC_n\}_{n\in\N}$ of randomized uniform algorithms with polynomial-length outputs such that for any polynomial $s$, $\cC$ is not SI-PAC-learnable with $\alpha$-advantage, and $s$-samples.
\end{theorem}

\begin{proposition}[Impossibility of CI-PAC-learning for non-uniform algorithms]\label{thm:PAC_OWF_non_uniform}
Suppose that infinitely-often OWFs exist.
Then, there exist polynomials $t$ and $\alpha$, and a family $\cC=\{\cC_n\}_{n\in\N}$ of randomized non-uniform algorithms with polynomial-length outputs such that for any polynomial $s$, $\cC$ is not CI-PAC-learnable with $\alpha$-advantage, and $s$-samples secure against $t$-time uniform algorithms.
\end{proposition}

\begin{proof}[Proof of \cref{thm:PKE}]
For showing \cref{thm:PKE}, let us consider the following PPT algorithms $\cD$, and $(c_{true},c_{fake})$, and an unbounded algorithm $\mathsf{Dis}$.
\begin{description}
\item[$\cD(1^n)$:]$ $
\begin{enumerate}
\item Sample $(\pk,\sk)\la\keygen(1^n)$.
\item Sample $m\la\bit^n$.
\item Output $(\pk,m)$.
\end{enumerate}
\item[$c_{true}(\pk,m)$:]$ $
\begin{enumerate}
\item Take $\pk$ and $m$ as input.
\item Compute $\ct\la \Enc(\pk,m)$, and output $\ct$.
\end{enumerate}
\item[$c_{fake}(\pk,m)$:]$ $
\begin{enumerate}
\item Take $\pk$ and $m$ as input.
\item Compute $\ct\la\Enc(\pk,m\oplus 11...1)$, and output $\ct$. 
\end{enumerate}
\item[$\mathsf{Dis}(\pk,m,\ct)$:]$ $
\begin{enumerate}
\item Sample $\sk^*\la \keygen_{\pk}^*(1^n)$. Here, $\keygen_{\pk}^*(1^n)$ is an algorithm that runs $(\pk^*,\sk^*)\la\keygen(1^n)$ until $\pk^*=\pk$, and output $\sk^*$ when $\pk^*=\pk$.
\item Run $m^*\la\Dec(\sk^*,\ct)$.
\item Output $0$ if $m^*=m$. Output $1$ if $m^*=m\oplus 11...1$.
Otherwise, sample $b\la\bit$, and output $b$.
\end{enumerate}
\end{description}

For contradiction, suppose that there exists a PPT algorithm $\cL$ and a polynomial $s$ such that
\begin{align*}
\Pr[1\la\mathsf{Dis}(x,y^*):
\begin{array}{ll}
     & \{x_i\}_{i\in[s(n)]}\la\cD_n^{\otimes s(n)}\\
     &y_i\la c(x_i) \mbox{ for all }i\in[s(n)]\\
     & x\la \cD_n\\
     & y^*\la\cL(x,\{x_i,y_i\}_{i\in[s(n)]})
\end{array}
]
-
\Pr[1\la\mathsf{Dis}(x,y):
\begin{array}{ll}
     & x\la \cD_n \\
     & y\la c(x)
\end{array}
]\leq \frac{1}{100}
\end{align*}
for an unbounded algorithm $\mathsf{Dis}$, all $c\in\{c_{fake},c_{true}\}$, all infinitely many $n\in\N$. 
Then, we can construct a PPT adversary $\cA$ that breaks the IND-CPA security of PKE.

From the correctness of PKE, we have
\begin{align*}
\Pr[0\la\mathsf{Dis}\left((\pk,m), \ct \right):
\begin{array}{ll}
     &  (\pk,m)\la \cD(1^n) \\
     &   \ct \la c_{true}(\pk,m)
\end{array}
]\geq 1-\negl(n).
\end{align*}
Here, we have used the fact that the joint
distributions $(pk,sk^*)$ and
$(pk,sk)$, where $(pk,sk)\leftarrow\mathsf{KeyGen}(1^n)$, are
identical, which follows from that $sk^*$ is sampled according to the
conditional distribution of the secret key given $pk$.
From the definition of $\cL$, we have
\begin{align*}
\Pr[0\la\mathsf{Dis}(\pk,m,\ct^*):
\begin{array}{ll}
     & \{\pk_i,m_i\}_{i\in[s(n)]}\la\cD_n^{\otimes s(n)}\\
     & \ct_i\la c_{true}(\pk_i,m_i) \mbox{ for all }i\in[s(n)]\\
     & (\pk,\sk)\la\keygen(1^n)\\
     & m\la \bit^n\\
     & \ct^*\la\cL\left((\pk,m),\{(\pk_i,m_i), \ct_i\}_{i\in[s(n)]}\right)
\end{array}
]\geq \frac{99}{100}-\negl(n).
\end{align*}
From the construction of $\mathsf{Dis}$, this implies that
\begin{align*}
\Pr[m\la\mathsf{Dec}(\sk^*,\ct^*):
\begin{array}{ll}
     & \{\pk_i,m_i\}_{i\in[s(n)]}\la\cD_n^{\otimes s(n)}\\
     & \ct_i\la \Enc(\pk_i,m_i) \mbox{ for all }i\in[s(n)]\\
     & (\pk,\sk)\la\keygen(1^n)\\
     & \sk^*\la \keygen^*_{\pk}(1^n)\\
     & m\la\bit^n\\
     & \ct^*\la\cL\left((\pk,m),\{(\pk_i,m_i), \ct_i \}_{i\in[s(n)]}\right)
\end{array}
]\geq \frac{99}{100}-\negl(n).
\end{align*}

This implies that 
\begin{align*}
\Pr[m\la\mathsf{Dec}(\sk,\ct^*):
\begin{array}{ll}
     & \{\pk_i,m_i\}_{i\in[s(n)]}\la\cD_n^{\otimes s(n)}\\
     & \ct_i\la \Enc(\pk_i,m_i) \mbox{ for all }i\in[s(n)]\\
     & (\pk,\sk)\la\keygen(1^n)\\
     & m\la\bit^n\\
     & \ct^*\la\cL\left((\pk,m),\{(\pk_i,m_i), \ct_i \}_{i\in[s(n)]}\right)
\end{array}
]\geq \frac{99}{100}-\negl(n).
\end{align*}
By the same argument, $\cL$ satisfies
\begin{align*}
\Pr[m\oplus 11...1\la\mathsf{Dec}(\sk,\ct^*):
\begin{array}{ll}
     & \{\pk_i,m_i\}_{i\in[s(n)]}\la\cD_n^{\otimes s(n)}\\
     & \ct_i\la \Enc(\pk_i,m_i\oplus 11...1) \mbox{ for all }i\in[s(n)]\\
     & (\pk,\sk)\la\keygen(1^n)\\
     & m\la\bit^n\\
     & \ct^*\la\cL\left((\pk,m),\{(\pk_i,m_i), \ct_i \}_{i\in[s(n)]}\right)
\end{array}
]\geq \frac{99}{100}-\negl(n).
\end{align*}

From $\cL$, we can construct a PPT algorithm $\cA$ that breaks the IND-CPA security of PKE as follows:
\begin{enumerate}
\item $\cA$ receives $\{\pk_i\}_{i\in[s(n)]}$ from the challenger, where $\{\pk_i,\sk_i\}_{i\in[s(n)]}\la\keygen(1^n)^{\otimes s(n)}$.
\item $\cA$ samples $m_i\la \bit^n$ for all $i\in[s(n)]$, and sends $M_0\seteq \{m_i\}_{i\in[s(n)]}$ and $M_1\seteq \{m_i\oplus11...1\}_{i\in[s(n)]}$ to the challenger.
\item The challenger samples $b\la\bit$.
If $b=0$, it computes $\ct_i\la\Enc(\pk_i,m_i)$ for all $i\in[s(n)]$, and sends $\{\ct_i\}_{i\in[s(n)]}$ to $\cA$.
If $b=1$, it computes $\ct_i\la\Enc(\pk_i,m_i\oplus 11...1)$ for all $i\in[s(n)]$, and sends $\{\ct_i\}_{i\in[s(n)]}$ to $\cA$.
\item $\cA$ runs $(\pk,\sk)\la\keygen(1^\secp)$, samples $m\la\bit^n$, and sends $(\pk,m, \{( \pk_i,m_i),\ct_i\}_{i\in[s(n)]})$ to $\cL$.
\item $\cA$ receives $\ct^*$ from $\cL$, runs $m^*\la\Dec(\sk,\ct^*)$.
It outputs $0$ if and only if $m^*=m$, and outputs $1$ if and only if $m^*=m\oplus 11...1$.
\end{enumerate}
From the construction of $\cA$, we have
\begin{align*}
\Pr[
1\la \cA( \{\pk_i,\ct_i\}_{i\in[s(n)]} ):
\begin{array}{ll}
     &  \{(\pk_i,\sk_i)\la\keygen(1^n)\}_{i\in[s(n)]}\\
     &  \{m_i\la\bit^n\}_{i\in[s(n)]}\\ 
     &  \ct_i\la\Enc(\pk_i,m_i)\
\end{array}
]\leq \frac{1}{100}+\negl(n)
\end{align*}
and
\begin{align*}
\Pr[
1\la \cA( \{\pk_i,\ct_i\}_{i\in[s(n)]} ):
\begin{array}{ll}
     &  \{(\pk_i,\sk_i)\la\keygen(1^n)\}_{i\in[s(n)]}\\
     &  \{m_i\la\bit^n\}_{i\in[s(n)]}\\ 
     &  \ct_i\la\Enc(\pk_i,m_i\oplus 11...1)\
\end{array}
]\geq \frac{99}{100}-\negl(n).
\end{align*}
The experiment above involves polynomially many independently
generated public keys and a common challenge bit. By a standard
hybrid argument, a distinguisher for this experiment with constant
advantage yields a standard single-key, single-challenge IND-CPA
adversary with advantage $\Omega(1/s(n))$. Since $s$ is polynomial,
this advantage is non-negligible, contradicting the IND-CPA security
of the encryption scheme.
\end{proof}

\begin{proof}[Proof of Proposition~\ref{thm:PAC_OWF_non_uniform}]
Let $\Sign$, and $\Vrfy$ be a signing algorithm and verification algorithm of digital signature, respectively.

We consider the following non-uniform algorithms $\cD_\vk$ and $F_{\sk}$, and a uniform algorithm $\mathsf{Dis}$:
\begin{description}
\item[$\cD_{\vk}(1^n)$:]$ $ 
\begin{enumerate}
\item Sample $m\la\bit^n$.
\item Output $(\vk,m)$.
\end{enumerate}
\item[$F_{\sk}(\vk,m)$:]$ $
\begin{enumerate}
\item Run $\sigma\la\Sign(\sk,m)$, and output $\sigma$.
\end{enumerate}
\item[$\mathsf{Dis}(\vk,m,\sigma)$:]$ $ 
\begin{enumerate}
\item Run $\Vrfy(\vk,m,\sigma)$. 
\item If its output is $\top$, then output $1$. Otherwise, output $0$.
\end{enumerate}
\end{description}
For contradiction, let us assume that there exists a polynomial $p$ and a PPT algorithm $\cL$ such that, for all $\vk$ and $\sk$, we have
\begin{align*}
&\Bigg|\Pr[1\la\mathsf{Dis}(\vk, m ,\sigma^*):
\begin{array}{ll}
     & \{(\vk,m_i)\la\cD_{\vk}(1^n)\}_{i\in[p(n)]} \\
     & \{\sigma_i\la F_{\sk}(m_i)\}_{i\in[p(n)]}\\
     &  m \la \bit^n\\
     & \sigma^*\la \cL(\vk,m,\{m_i,\sigma_i\}_{i\in[p(n)]})
\end{array}
]\\
&\hspace{2cm}-
\Pr[1\la\mathsf{Dis}(\vk, m ,\sigma): 
\begin{array}{ll}
     &  (\vk,m)\la \cD_{\vk}(1^n) \\
     &  \sigma\la \Sign(\sk,m)
\end{array}
]\Bigg|\leq \frac{1}{100}
\end{align*}
for infinitely many $n\in\N$.

From the construction of $\cD_\vk$ and $F_{\sk},$ with overwhelming probability over $(\sk,\vk)\la\keygen(1^n) $,
 we have
\begin{align*}
\Pr[ 1 \la \mathsf{Dis}(\vk,m,\sigma) 
: 
\begin{array}{ll}
     & (\vk,m)\la\cD_{\vk}(1^n) \\
     & (m,\sigma)\la F_{\sk}(\vk,m)
\end{array}
]\geq 1-\negl(n).
\end{align*}
From the definition of $\cL$, we have
\begin{align*}
\Pr[1\la\mathsf{Dis}(\vk, m ,\sigma^*):
\begin{array}{ll}
     & \{(\vk,m_i)\la\cD_{\vk}(1^n)\}_{i\in[p(n)]} \\
     & \{\sigma_i\la F_{\sk}(m_i)\}_{i\in[p(n)]}\\
     &  m \la \bit^n\\
     & \sigma^*\la \cL(\vk,m,\{m_i,\sigma_i\}_{i\in[p(n)]})
\end{array}
]\geq \frac{99}{100}-\negl(n)
\end{align*}
for infinitely many $n\in\N$.
This implies that 
\begin{align*}
\Pr[m\notin \{m_i\}_{i\in[p(n)]}\wedge \top\la\Vrfy(\vk, m ,\sigma^*):
\begin{array}{ll}
     & \{m_i\la\bit^n\}_{i\in[p(n)]} \\
     & \{\sigma_i\la \Sign(\sk,m_i)\}_{i\in[p(n)]}\\
     &  m \la \bit^n\\
     & \sigma^*\la \cL(\vk,m,\{m_i,\sigma_i\}_{i\in[p(n)]})
\end{array}
]\geq \frac{99}{100}-\negl(n)
\end{align*}
for infinitely many $n\in\N$.
This leads to a contradiction towards EUF-CMA security of digital signature, which completes the proof.
\end{proof}

\fullversiononly{\subsubsection{Feasibility}}
\begin{theorem}[CI-PAC-learning for uniform algorithms secure against uniform algorithms]\label{thm:multiple_bit}
Let $\cC$ be an arbitrary $t_c(n)$-time family of randomized uniform algorithms with multiple-bit outputs, where $c$ takes $1^n$ and $x\in\bit^n$ as input, and outputs $y\in\bit^{m(n)}$ for a polynomial $m$.
For any polynomial $\alpha$, there exists a polynomial $s$ such that $\cC$ is CI-PAC-learnable with $\alpha$-advantage and $s$-samples.
\end{theorem}

\begin{proof}[Proof of \cref{thm:multiple_bit}]
As a number of samples $s$, we choose $s(n)=16\alpha(n)^2 \cdot n$.

We describe the construction of $\cL$.
\begin{description}
\item[$\cL(x,\{x_i,y_i\}_{i\in[s(n)]})$:]$ $
\begin{enumerate}
\item Receive $x$ and $\{x_i,y_i\}_{i\in[s(n)]}$.
\item For any $\Pi_{c}\in\bit^{\leq \log(n)}$ and $\Pi_{Dis}\in\bit^{\leq \log(n)}$, estimate
\begin{align*}
\Delta_{\Pi_{Dis}}(\Pi_c)\seteq 
\Pr_{\substack{ x\la \cD_n\\
     y^*\la U^{t_{c}(n)}(\Pi_{c},x)}}[1\la U^{t_{Dis}(n)}(\Pi_{Dis}, x,y^*)
]
-\Pr_{\substack{x\la\cD_n\\ y\la c(x)}}[1\la U^{t_{Dis}(n)}(\Pi_{Dis},x,y)].
\end{align*}
More specifically, do the following:
\begin{enumerate}
\item For all $i\in[s(n)]$, run 
\begin{align*}
y_i^*\la U^{t_c(n)}(\Pi_{c},x_i).
\end{align*}
\item For all $\Pi_{Dis}\in\bit^{\leq \log(n)}$,
compute 
\begin{align*}
U^{t_{Dis}(n)}(\Pi_{Dis},x_i,y_i)
\end{align*}
for all $i\in[s(n)]$.
\item 
For all $\Pi_{Dis}\in\bit^{\leq \log(n)}$,
compute 
\begin{align*}
U^{t_{Dis}(n)}(\Pi_{Dis},x_i,y_i^*)
\end{align*}
for all $i\in[s(n)]$.
\item For all $\Pi_{Dis}\in\bit^{\leq \log(n)}$, compute 
\begin{align*}
&\overline{\Delta}_{\Pi_{Dis}}(\Pi_c)
\seteq \frac{1}{s(n)}\sum_{i\in[s(n)]}U^{t_{Dis}(n)}(\Pi_{Dis},x_i,y_i^*)-\frac{1}{s(n)}\sum_{i\in[s(n)]}U^{t_{Dis}(n)}(\Pi_{Dis},x_i,y_i).
\end{align*}
\end{enumerate}
\item Let $\Pi_{candidate}\in\bit^{\leq \log(n)}$ be the lexicographically first $\Pi_c\in\bit^{\leq \log(n)}$ such that 
\begin{align*}
\abs{\overline{\Delta}_{\Pi_{Dis}}(\Pi_c)}\leq \frac{1}{2\alpha(n)}
\end{align*}
for all $\Pi_{Dis}\in\bit^{\leq \log(n)}$.
(If such $\Pi_c$ does not exist, then output $\bot$, and halt.)
\item Run $y^*\la U^{t_c(n)}(\Pi_{candidate},x)$.
\item Output $y^*$.
\end{enumerate}
\end{description}

For every $t_2(n)$-time uniform algorithms $c$, there exists a $n_0$ such that for every $n\geq n_0$, there exists a $\Pi_{true}\in\bit^{\leq \log(n)}$ such that $U^{t_c(n)}(\Pi_{true},x)$ is statistically equivalent to $c(x)$ for all $x\in\bit^n$.
Because $U^{t_c(n)}(\Pi_{true},x)$ is statistically equivalent to $c(x)$ for all $x\in\bit^n$, 
we have
\begin{align*}
    &\Delta_{\Pi_{Dis}}(\Pi_{true})=0
\end{align*}
for all $\Pi_{Dis}\in\bit^{\leq \log(n)}$.
From Hoeffding's inequality~(\cref{thm:Hoeffding}) and union bound, with probability at least $1-2n\cdot \exp(-\frac{s(n)}{4\alpha(n)^2})$,
we have
\begin{align}
\abs{\overline{\Delta}_{\Pi_{Dis}}(\Pi_{true})}\leq \frac{1}{2\alpha(n)}\label{eq:PAC_good}.
\end{align}
Here, the probability is taken over the randomness for estimating $\abs{\overline{\Delta}_{\Pi_{Dis}}(\Pi_{true})}$.

We write $\mathsf{Bad}_n\subseteq \bit^{\leq \log(n)}$ to mean a family of description of algorithms  $\Pi_{fail}\in\bit^{\leq \log(n)}$ such that there exists $\Pi_{Dis}\in\bit^{\leq \log(n)}$ with
\begin{align*}
     \abs{\Delta_{\Pi_{Dis}}(\Pi_{fail})}\geq \frac{3}{4\alpha(n)}.
\end{align*}
From Hoeffding's inequality (\cref{thm:Hoeffding}) and union bound, with probability at least $1-4n\exp\left(-\frac{s(n)}{16\alpha(n)^2} \right)$,
for all $\Pi_{fail}\in\mathsf{Bad}_n$, there exists a $\Pi_{Dis}$ such that
\begin{align}
\abs{\overline{\Delta}_{\Pi_{Dis}}(\Pi_{fail})}>\frac{1}{2\alpha(n)}\label{eq:PAC_bad}.
\end{align}
Here, the probability is taken over the randomness for estimating $\abs{\overline{\Delta}_{\Pi_{Dis}}(\Pi_{fail})}$.

From \cref{eq:PAC_good,eq:PAC_bad}, for all sufficiently large $n\in\N$,
with probability at least $1-\negl(n)$, $\cL$ chooses $\Pi_{candidate}$ such that
\begin{align*}
\abs{\Delta_{\Pi_{Dis}}(\Pi_{candidate})}\leq \frac{3}{4\alpha(n)}.
\end{align*}
This means that we have
\begin{align*}
\Pr[1\la\mathsf{Dis}(x,y^*):
\begin{array}{ll}
     & \{x_i\}_{i\in[s(n)]}\la\cD_n^{\otimes s(n)}\\
     &y_i\la c(x_i) \mbox{ for all }i\in[s(n)]\\
     & x\la \cD_n\\
     & y^*\la\cL(x,\{x_i,y_i\}_{i\in[s(n)]})
\end{array}
]
-
\Pr[1\la\mathsf{Dis}(x,y):
\begin{array}{ll}
     &  x\la \cD_n \\
     &  y\la c(x)
\end{array}
]\leq 1/\alpha(n)
\end{align*}
for all sufficiently large $n\in\N$.
\end{proof}

\fullversiononly{\subsubsection{Other Feasibility Results}}
\paragraph{Security against a Large Fraction of Non-Uniform Distinguishers}

\begin{proposition}[CI-PAC-learning for uniform algorithms secure against a large fraction of non-uniform algorithms]\label{prop:CI_PAC_many}
Let $\cC$ be an arbitrary $t_c(n)$-time family of randomized uniform algorithms with multiple-bits output, where $c\in\cC$ takes $1^n$ and $x\in\bit^n$ as input, and outputs $y\in\bit^{m(n)}$ for a polynomial $m$.
Let $\mathsf{Dis}$ be a $t_{\mathsf{Dis}}(n)$-time randomized algorithm that takes an advice $z\in\bit^{p(n)}$ for a polynomial $p$, and challenges $x\in\bit^n$ and $y\in\bit^{s(n)}$ for a polynomial $s$, and outputs $1$ or $0$.
For any polynomials $\alpha$ and $\delta$, there exist polynomials $t_{\cL}$ and $s$ and a $t_{\cL}(n,t_{\mathsf{Dis}},t_{c}(n))$-time randomized algorithm $\cL$ such that the following holds:
For all $c\in\cC_n$ and all distributions $\cD_n$ over $\bit^n$, we have
\begin{align*}
&\Bigg|
\Pr[1\la\mathsf{Dis}(z,x,y^*):
\begin{array}{ll}
     & \{x_i\}_{i\in[s(n)]}\la \cD_n^{\otimes s(n)}\\
     & \{y_i\la c(x_i)\}_{i\in[s(n)]}\\
     & x\la\cD_n \\
     & y^*\la \cL(x,\{x_i,y_i\}_{i\in[s(n)]})
\end{array}
]\\
&\hspace{2cm}-
\Pr[1\la\mathsf{Dis}(z,x,y):
\begin{array}{ll}
     & \{x_i\}_{i\in[s(n)]}\la \cD_n^{\otimes s(n)}\\
     & \{y_i\la c(x_i)\}_{i\in[s(n)]}\\
     & x\la\cD_n \\
     & y\la c(x)
\end{array}
]
\Bigg|
\leq 1/\alpha(n)
\end{align*}
with probability at least $1-1/\delta(n)$ over $z\in\bit^{p(n)}$ for all sufficiently large $n\in\N$.

\end{proposition}

\begin{proof}[Proof of Proposition~\ref{prop:CI_PAC_many}]

Without loss of generality, assume that
$\alpha(n),\delta(n)\geq1$.  Let
\begin{align*}
\gamma(n)
&:=\frac{1}{32\alpha(n)^2\delta(n)},
\\
q(n)
&:=\left\lceil
\frac{2}{\gamma(n)^2}
\ln\bigl(128n\alpha(n)^2\delta(n)\bigr)
\right\rceil,
\\
s(n)&:=2q(n).
\end{align*}
These are polynomially bounded functions.

We first define two randomized subroutines.  Distinct invocations of
randomized algorithms use mutually independent random tapes unless a
shared variable is explicitly displayed.

\medskip
\noindent
$\mathsf{Gap}(z,\Pi_c,x,y)$:
\begin{enumerate}
  \item Generate
  \begin{align*}
  y^*&\leftarrow U^{t_c(n)}(\Pi_c,x),
  \\
  b^*&\leftarrow\mathsf{Dis}(z,x,y^*),
  \\
  b&\leftarrow\mathsf{Dis}(z,x,y).
  \end{align*}
  \item Output $b^*-b$.
\end{enumerate}

\medskip
\noindent
$\mathsf{Select}(\{x_i,y_i\}_{i\in[s(n)]})$:
\begin{enumerate}
  \item For every $r\in[q(n)]$ and $a\in\{1,2\}$, set
  \[
  (x_{r,a},y_{r,a})
  :=(x_{2(r-1)+a},y_{2(r-1)+a}).
  \]

  \item For every $\Pi_c\in\{0,1\}^{\leq\log n}$, perform the
  following local computation.  For every $r\in[q(n)]$, generate
  \begin{align*}
  z_r&\leftarrow\{0,1\}^{p(n)},
  \\
  d_{r,1}
  &\leftarrow\mathsf{Gap}(z_r,\Pi_c,x_{r,1},y_{r,1}),
  \\
  d_{r,2}
  &\leftarrow\mathsf{Gap}(z_r,\Pi_c,x_{r,2},y_{r,2}),
  \end{align*}
  and set
  \[
  \widehat\Gamma(\Pi_c)
  :=\frac{1}{q(n)}
  \sum_{r=1}^{q(n)}d_{r,1}d_{r,2}.
  \]
  These variables are local to the current description.  In particular,
  the two invocations of $\mathsf{Gap}$ share $z_r$, while their labeled
  samples and internal random tapes are independent conditional on
  $z_r$.

  \item Let $\Pi_{\mathsf{candidate}}$ be the lexicographically first
  $\Pi_c\in\{0,1\}^{\leq\log n}$ satisfying
  \begin{align}
  \widehat\Gamma(\Pi_c)\leq\gamma(n).
  \label{eq:prop64-empirical-selection}
  \end{align}
  If no such description exists, use an arbitrary fixed description.

  \item Output
  \[
  \left(
  \{\widehat\Gamma(\Pi_c)\}_{
  \Pi_c\in\{0,1\}^{\leq\log n}},
  \Pi_{\mathsf{candidate}}
  \right).
  \]
\end{enumerate}
\medskip

The learner is defined as follows.

\medskip
\noindent
$L(x,\{x_i,y_i\}_{i\in[s(n)]})$:
\begin{enumerate}
  \item Run
  \begin{align*}
  &\left(
  \{\widehat\Gamma(\Pi_c)\}_{
  \Pi_c\in\{0,1\}^{\leq\log n}},
  \Pi_{\mathsf{candidate}}
  \right)
  \\
  &\hspace{30mm}\leftarrow
  \mathsf{Select}(\{x_i,y_i\}_{i\in[s(n)]}).
  \end{align*}
  \item Generate
  \[
  y^*\leftarrow U^{t_c(n)}(\Pi_{\mathsf{candidate}},x)
  \]
  and output $y^*$.
\end{enumerate}
\medskip

Fix any $c\in\mathcal C$ and any distribution $D_n$ over
$\{0,1\}^n$.  For every $z\in\{0,1\}^{p(n)}$ and
$\Pi_c\in\{0,1\}^{\leq\log n}$, define
\begin{align*}
\Delta_z(\Pi_c)
:={}&
\Pr\left[1\leftarrow\mathsf{Dis}(z,x,y^*):
\begin{array}{c}
x\leftarrow D_n,
\\
y^*\leftarrow U^{t_c(n)}(\Pi_c,x)
\end{array}
\right]
\\
&-
\Pr\left[1\leftarrow\mathsf{Dis}(z,x,y):
\begin{array}{c}
x\leftarrow D_n,
\\
y\leftarrow c(x)
\end{array}
\right],
\\
\Gamma(\Pi_c)
:={}&
\mathbb E\left[
\Delta_z(\Pi_c)^2:
z\leftarrow\{0,1\}^{p(n)}
\right].
\end{align*}

\medskip
\noindent
\emph{First, we show that all second-moment estimates are
simultaneously accurate.}  Namely,
\begin{align}
&\Pr\left[
|\widehat\Gamma(\Pi_c)-\Gamma(\Pi_c)|
\leq\gamma(n)
\text{ for every }
\Pi_c\in\{0,1\}^{\leq\log n}:
\begin{array}{c}
\{x_i\}_{i\in[s(n)]}
\leftarrow D_n^{\otimes s(n)},
\\
\{y_i\leftarrow c(x_i)\}_{i\in[s(n)]},
\\
\begin{aligned}
&\left(
\{\widehat\Gamma(\Pi_c)\}_{
\Pi_c\in\{0,1\}^{\leq\log n}},
\Pi_{\mathsf{candidate}}
\right)
\\
&\qquad\leftarrow
\mathsf{Select}(\{x_i,y_i\}_{i\in[s(n)]})
\end{aligned}
\end{array}
\right]
\geq1-\gamma(n).
\label{eq:prop64-all-estimates}
\end{align}
To prove this, fix one $\Pi_c$.  For each fixed
$z\in\{0,1\}^{p(n)}$, linearity of expectation gives
\begin{align}
&\mathbb E\left[
d:
\begin{array}{c}
x\leftarrow D_n,
\\
y\leftarrow c(x),
\\
d\leftarrow\mathsf{Gap}(z,\Pi_c,x,y)
\end{array}
\right]
=\Delta_z(\Pi_c).
\label{eq:prop64-one-gap}
\end{align}
The two calls to $\mathsf{Gap}$ used below are independent conditional
on their shared advice.  Hence,
\begin{align}
&\mathbb E\left[
d_1d_2:
\begin{array}{c}
z\leftarrow\{0,1\}^{p(n)},
\\
(x_1,x_2)\leftarrow D_n^{\otimes2},
\\
y_1\leftarrow c(x_1),\quad y_2\leftarrow c(x_2),
\\
d_1\leftarrow\mathsf{Gap}(z,\Pi_c,x_1,y_1),
\\
d_2\leftarrow\mathsf{Gap}(z,\Pi_c,x_2,y_2)
\end{array}
\right]
=
\Gamma(\Pi_c).
\label{eq:prop64-product-expectation}
\end{align}

For the fixed description, the $q(n)$ variables
$d_{1,1}d_{1,2},\ldots,d_{q(n),1}d_{q(n),2}$ are independent, lie in
$[-1,1]$, and have expectation $\Gamma(\Pi_c)$.  Hoeffding's inequality
therefore gives
\begin{align}
&\Pr\left[
|\widehat\Gamma(\Pi_c)-\Gamma(\Pi_c)|>\gamma(n):
\begin{array}{c}
\{x_i\}_{i\in[s(n)]}\leftarrow D_n^{\otimes s(n)},
\\
\{y_i\leftarrow c(x_i)\}_{i\in[s(n)]},
\\
\begin{aligned}
&\left(
\{\widehat\Gamma(\Pi_c)\}_{
\Pi_c\in\{0,1\}^{\leq\log n}},
\Pi_{\mathsf{candidate}}
\right)
\\
&\qquad\leftarrow
\mathsf{Select}(\{x_i,y_i\}_{i\in[s(n)]})
\end{aligned}
\end{array}
\right]
\leq
2\exp\left(-\frac{q(n)\gamma(n)^2}{2}\right).
\label{eq:prop64-one-estimate}
\end{align}
A union bound gives \eqref{eq:prop64-all-estimates}.

\medskip
\noindent
\emph{It remains to bound the distinguishing gap for most advice
strings.}  For all sufficiently large $n$, uniformity of the fixed
algorithm $c$ gives a fixed
$\Pi_{\mathsf{true}}\in\{0,1\}^{\leq\log n}$ such that
\[
U^{t_c(n)}(\Pi_{\mathsf{true}},x)\equiv c(x)
\]
for every $x\in\{0,1\}^n$.  Thus
$\Delta_z(\Pi_{\mathsf{true}})=0$ for every $z$, and
$\Gamma(\Pi_{\mathsf{true}})=0$.

Suppose that the event in \eqref{eq:prop64-all-estimates} occurs.
Then
$\widehat\Gamma(\Pi_{\mathsf{true}})\leq\gamma(n)$, so a description
satisfying \eqref{eq:prop64-empirical-selection} exists.  Moreover,
\[
\Gamma(\Pi_{\mathsf{candidate}})
\leq
\widehat\Gamma(\Pi_{\mathsf{candidate}})+\gamma(n)
\leq2\gamma(n).
\]
For fixed $z\in\{0,1\}^{p(n)}$, let $A(z)$ denote the signed
distinguishing gap in the statement.  Since the fresh
$x\leftarrow D_n$ is independent of $\mathsf{Select}$, conditioning on
the output of $\mathsf{Select}$ gives
\begin{align}
A(z)
=
\mathbb E\left[
\Delta_z(\Pi_{\mathsf{candidate}}):
\begin{array}{c}
\{x_i\}_{i\in[s(n)]}\leftarrow D_n^{\otimes s(n)},
\\
\{y_i\leftarrow c(x_i)\}_{i\in[s(n)]},
\\
\begin{aligned}
&\left(
\{\widehat\Gamma(\Pi_c)\}_{
\Pi_c\in\{0,1\}^{\leq\log n}},
\Pi_{\mathsf{candidate}}
\right)
\\
&\qquad\leftarrow
\mathsf{Select}(\{x_i,y_i\}_{i\in[s(n)]})
\end{aligned}
\end{array}
\right].
\label{eq:prop64-gap-expectation}
\end{align}

Jensen's inequality and the definition of $\Gamma$ now give
\begin{align}
&\mathbb E\left[
A(z)^2:z\leftarrow\{0,1\}^{p(n)}
\right]
\nonumber\\
&\quad\leq
\mathbb E\left[
\Delta_z(\Pi_{\mathsf{candidate}})^2:
\begin{array}{c}
z\leftarrow\{0,1\}^{p(n)},
\\
\{x_i\}_{i\in[s(n)]}\leftarrow D_n^{\otimes s(n)},
\\
\{y_i\leftarrow c(x_i)\}_{i\in[s(n)]},
\\
\begin{aligned}
&\left(
\{\widehat\Gamma(\Pi_c)\}_{
\Pi_c\in\{0,1\}^{\leq\log n}},
\Pi_{\mathsf{candidate}}
\right)
\\
&\qquad\leftarrow
\mathsf{Select}(\{x_i,y_i\}_{i\in[s(n)]})
\end{aligned}
\end{array}
\right]
\nonumber\\
&\quad=
\mathbb E\left[
\Gamma(\Pi_{\mathsf{candidate}}):
\begin{array}{c}
\{x_i\}_{i\in[s(n)]}\leftarrow D_n^{\otimes s(n)},
\\
\{y_i\leftarrow c(x_i)\}_{i\in[s(n)]},
\\
\begin{aligned}
&\left(
\{\widehat\Gamma(\Pi_c)\}_{
\Pi_c\in\{0,1\}^{\leq\log n}},
\Pi_{\mathsf{candidate}}
\right)
\\
&\qquad\leftarrow
\mathsf{Select}(\{x_i,y_i\}_{i\in[s(n)]})
\end{aligned}
\end{array}
\right]
\nonumber\\
&\quad\leq
2\gamma(n)+\gamma(n)
=
\frac{3}{32\alpha(n)^2\delta(n)}.
\label{eq:prop64-actual-second-moment}
\end{align}
Here, the equality uses that the evaluation advice $z$ is independent
of the training sample and all randomness of $\mathsf{Select}$.  The
last inequality follows because the event in
\eqref{eq:prop64-all-estimates} has probability at least
$1-\gamma(n)$, on this event
$\Gamma(\Pi_{\mathsf{candidate}})\leq2\gamma(n)$, and always
$0\leq\Gamma(\Pi_{\mathsf{candidate}})\leq1$.

Applying Markov's inequality to $A(z)^2$ gives
\begin{align*}
&\Pr\left[
|A(z)|>\frac{1}{\alpha(n)}:
z\leftarrow\{0,1\}^{p(n)}
\right]
\\
&\quad\leq
\alpha(n)^2
\mathbb E\left[
A(z)^2:z\leftarrow\{0,1\}^{p(n)}
\right]
\\
&\quad\leq
\frac{3}{32\delta(n)}
\leq
\frac{1}{\delta(n)}.
\end{align*}
Thus, with probability at least $1-1/\delta(n)$ over
$z\leftarrow\{0,1\}^{p(n)}$, the absolute distinguishing gap in the
statement is at most $1/\alpha(n)$.

There are fewer than $2n$ candidate descriptions.  For each candidate
and each $r\in[q(n)]$, $\mathsf{Select}$ invokes $\mathsf{Gap}$ twice,
and each invocation performs one $t_c(n)$-time simulation and two
$t_{\mathsf{Dis}}(n)$-time computations.  Hence, $L$ runs in time
polynomial in $n$, $\alpha(n)$, $\delta(n)$, $t_c(n)$, and
$t_{\mathsf{Dis}}(n)$.  This completes the proof.
\end{proof}

\paragraph{Efficiently Samplable Input Distributions with Sample Access}

\begin{proposition}\label{thm:realizable_PAC}
Let $\cC$ be an arbitrary $t_{c}$-time family of randomized uniform algorithms with polynomial-length output.
Then, for any polynomials $\alpha$, there exist polynomials $t_{\cL}$ and $s$, and $t_{\cL}(n,t_c(n),t_{\cD}(n),t_{Dis}(n),\alpha(n))$-time randomized algorithm $\cL$ such that for any $t_\cD(n)$-time samplable distribution $\cD_n$ over $\bit^n$, any $t_{Dis}(n)$-time randomized algorithms $\mathsf{Dis}$, and any $c\in\cC_n$, we have 
\begin{align*}
&\Bigg|\Pr[
1\la \mathsf{Dis}\left(x,y^*,\{ x_i,y_i\}_{i\in[s(n,\alpha(n))]} \right)
:
\begin{array}{ll}
     & \{x_i\}_{i\in[s(n,\alpha(n))]}\la \cD_n^{\otimes s(n,\alpha(n))} \\
     & \{y_i \la c(x_i)\}_{i\in[s(n,\alpha(n))]}\\
     & x\la \cD_n\\
     & y^*\la \cL(x,\{x_i,y_i\}_{i\in[s(n,\alpha(n))]})
\end{array}
]\\
&\fullversiononly{\hspace{2cm}}-
\Pr[
1\la \mathsf{Dis}\left(x,y,\{ x_i,y_i\}_{i\in[s(n,\alpha(n))]} \right)
:
\begin{array}{ll}
     & \{x_i\}_{i\in[s(n,\alpha(n))]}\la \cD_n^{\otimes s(n,\alpha(n))} \\
     & \{y_i \la c(x_i)\}_{i\in[s(n,\alpha(n))]}\\
     & x\la \cD_n\\
     & y\la c(x)
\end{array}
]
\Bigg|\leq \frac{1}{\alpha(n)}
\end{align*}
for all sufficiently large $n\in\N$.
\end{proposition}

\begin{proof}[Proof of Proposition~\ref{thm:realizable_PAC}]
Fix the time bounds $t_c$, $t_D$, and $t_{\mathsf{Dis}}$.
We use the convention that the sampler for $D_n$ and the distinguisher
are uniform randomized algorithms.
Without loss of generality, assume that $\alpha(n)\geq 1$.  Let
\begin{align*}
M(n)
&:=
2^{\left\lceil
\log_2\bigl(128n\alpha(n)\bigr)
\right\rceil},
\\
\gamma(n)
&:=
\frac{1}{16M(n)\alpha(n)},
\\
s(n)
&:=
\left\lceil
\frac{2}{\gamma(n)^2}
\ln\bigl(2048n^4\alpha(n)\bigr)
\right\rceil.
\end{align*}
The definition of $M$ gives
\[
128n\alpha(n)
\leq M(n)
<256n\alpha(n).
\]
In particular, $M$, $1/\gamma$, and $s$ are polynomials.  For every
$j\in[M(n)]$, let
\[
\tau_j(n)
:=
\frac{1}{4\alpha(n)}
+
\frac{j}{4M(n)\alpha(n)}.
\]
Thus,
\[
\frac{1}{4\alpha(n)}
<
\tau_j(n)
\leq
\frac{1}{2\alpha(n)},
\]
and two consecutive thresholds are separated by $4\gamma(n)$.

We first define a randomized subroutine $\mathsf{Select}$. 

\medskip
\noindent
$\mathsf{Select}(\{x_i,y_i\}_{i\in[s(n)]})$:
\begin{enumerate}
  \item For every
  $\Pi_D,\Pi_{\mathsf{pre}},\Pi_{\mathsf{Dis}},\Pi_c
  \in\{0,1\}^{\leq\log n}$, perform the following local computation.
  For every $r\in[s(n)]$, generate
  \begin{align*}
  &\{X_i^{(r)}\}_{i\in[s(n)]}
  \leftarrow
  U^{t_D(n)}(\Pi_D)^{\otimes s(n)},
  \\
  &\{Y_i^{(r)}\leftarrow
  U^{t_c(n)}(\Pi_{\mathsf{pre}},X_i^{(r)})\}_{i\in[s(n)]},
  \\
  &y_r^*
  \leftarrow
  U^{t_c(n)}(\Pi_c,x_r),
  \\
  &b_r^*
  \leftarrow
  U^{t_{\mathsf{Dis}}(n)}
  \left(
  \Pi_{\mathsf{Dis}},
  x_r,
  y_r^*,
  \{X_i^{(r)},Y_i^{(r)}\}_{i\in[s(n)]}
  \right),
  \\
  &b_r
  \leftarrow
  U^{t_{\mathsf{Dis}}(n)}
  \left(
  \Pi_{\mathsf{Dis}},
  x_r,
  y_r,
  \{X_i^{(r)},Y_i^{(r)}\}_{i\in[s(n)]}
  \right).
  \end{align*}
  Set
  \begin{align*}
  \widehat\Delta_{\Pi_D,\Pi_{\mathsf{pre}},
  \Pi_{\mathsf{Dis}}}(\Pi_c)
  :=
  \frac{1}{s(n)}
  \sum_{r=1}^{s(n)}(b_r^*-b_r).
  \end{align*}

  \item Sample
  \[
  J\leftarrow[M(n)].
  \]

  \item Let $\Pi_{\mathsf{candidate}}$ be the lexicographically first
  $\Pi_c\in\{0,1\}^{\leq\log n}$ satisfying
  \begin{align}
  \max_{\Pi_D,\Pi_{\mathsf{pre}},\Pi_{\mathsf{Dis}}
  \in\{0,1\}^{\leq\log n}}
  \left|
  \widehat\Delta_{\Pi_D,\Pi_{\mathsf{pre}},
  \Pi_{\mathsf{Dis}}}(\Pi_c)
  \right|
  \leq
  \tau_J(n).
  \label{eq:prop65-empirical-selection-rule}
  \end{align}
  If no such description exists, let $\Pi_{\mathsf{candidate}}$ be an
  arbitrary fixed description.

  \item Output
  \[
  \left(
  \left\{
  \widehat\Delta_{\Pi_D,\Pi_{\mathsf{pre}},
  \Pi_{\mathsf{Dis}}}(\Pi_c)
  \right\}_{\substack{
  \Pi_D,\Pi_{\mathsf{pre}},\Pi_{\mathsf{Dis}},\Pi_c
  \in\{0,1\}^{\leq\log n}}},
  J,
  \Pi_{\mathsf{candidate}}
  \right).
  \]
\end{enumerate}
\medskip

We now define the learning algorithm $L$.

\medskip
\noindent
$L(x,\{x_i,y_i\}_{i\in[s(n)]})$:
\begin{enumerate}
  \item Run
  \begin{align*}
  &\left(
  \left\{
  \widehat\Delta_{\Pi_D,\Pi_{\mathsf{pre}},
  \Pi_{\mathsf{Dis}}}(\Pi_c)
  \right\}_{\substack{
  \Pi_D,\Pi_{\mathsf{pre}},\Pi_{\mathsf{Dis}},\Pi_c
  \in\{0,1\}^{\leq\log n}}},
  J,
  \Pi_{\mathsf{candidate}}
  \right)
  \\
  &\hspace{30mm}\leftarrow
  \mathsf{Select}(\{x_i,y_i\}_{i\in[s(n)]}).
  \end{align*}

  \item Run
  \[
  y^*\leftarrow U^{t_c(n)}(\Pi_{\mathsf{candidate}},x)
  \]
  and output $y^*$.
\end{enumerate}
\medskip

This completes the definition of $L$.  We next prove its correctness.
Fix any $t_D(n)$-time samplable distribution $D_n$, any
$c\in C_n$, and any $t_{\mathsf{Dis}}(n)$-time uniform
randomized algorithm $\mathsf{Dis}$.  It suffices to prove that, for all
sufficiently large $n$,
\begin{align}
&\left|
\Pr\left[
1\leftarrow
\mathsf{Dis}(x,y^*,\{x_i,y_i\}_{i\in[s(n)]}):
\begin{array}{c}
\{x_i\}_{i\in[s(n)]}
\leftarrow D_n^{\otimes s(n)},
\\
\{y_i\leftarrow c(x_i)\}_{i\in[s(n)]},
\\
x\leftarrow D_n,
\\
y^*\leftarrow L(x,\{x_i,y_i\}_{i\in[s(n)]})
\end{array}
\right]
\right.
\nonumber\\
&\hspace{5mm}\left.
-
\Pr\left[
1\leftarrow
\mathsf{Dis}(x,y,\{x_i,y_i\}_{i\in[s(n)]}):
\begin{array}{c}
\{x_i\}_{i\in[s(n)]}
\leftarrow D_n^{\otimes s(n)},
\\
\{y_i\leftarrow c(x_i)\}_{i\in[s(n)]},
\\
x\leftarrow D_n,
\\
y\leftarrow c(x)
\end{array}
\right]
\right|
\leq
\frac{1}{\alpha(n)}.
\label{eq:prop65-goal}
\end{align}

For
$\Pi_D,\Pi_{\mathsf{pre}},\Pi_{\mathsf{Dis}},\Pi_c
\in\{0,1\}^{\leq\log n}$, define
\begin{align*}
\Delta_{\Pi_D,\Pi_{\mathsf{pre}},\Pi_{\mathsf{Dis}}}(\Pi_c)
:={}&
\Pr\left[
1\leftarrow U^{t_{\mathsf{Dis}}(n)}
\left(
\Pi_{\mathsf{Dis}},x,y^*,
\{X_i,Y_i\}_{i\in[s(n)]}
\right):
\begin{array}{c}
\{X_i\}_{i\in[s(n)]}
\leftarrow U^{t_D(n)}(\Pi_D)^{\otimes s(n)},
\\
\{Y_i\leftarrow
U^{t_c(n)}(\Pi_{\mathsf{pre}},X_i)\}_{i\in[s(n)]},
\\
x\leftarrow D_n,
\\
y^*\leftarrow U^{t_c(n)}(\Pi_c,x)
\end{array}
\right]
\\
&-
\Pr\left[
1\leftarrow U^{t_{\mathsf{Dis}}(n)}
\left(
\Pi_{\mathsf{Dis}},x,y,
\{X_i,Y_i\}_{i\in[s(n)]}
\right):
\begin{array}{c}
\{X_i\}_{i\in[s(n)]}
\leftarrow U^{t_D(n)}(\Pi_D)^{\otimes s(n)},
\\
\{Y_i\leftarrow
U^{t_c(n)}(\Pi_{\mathsf{pre}},X_i)\}_{i\in[s(n)]},
\\
x\leftarrow D_n,
\\
y\leftarrow c(x)
\end{array}
\right].
\end{align*}

\medskip
\noindent
\emph{First, we show that all empirical estimates returned by
$\mathsf{Select}$ are simultaneously accurate.}  Specifically, we prove

\begin{align}
&\Pr\left[
\begin{gathered}
\left|
\widehat\Delta_{\Pi_D,\Pi_{\mathsf{pre}},
\Pi_{\mathsf{Dis}}}(\Pi_c)
-
\Delta_{\Pi_D,\Pi_{\mathsf{pre}},
\Pi_{\mathsf{Dis}}}(\Pi_c)
\right|
\leq\gamma(n)
\\
\text{for all }
\Pi_D,\Pi_{\mathsf{pre}},\Pi_{\mathsf{Dis}},\Pi_c
\in\{0,1\}^{\leq\log n}
\\[0.4em]
\substack{
: \{x_i\}_{i\in[s(n)]}
\leftarrow D_n^{\otimes s(n)},
\qquad
\{y_i\leftarrow c(x_i)\}_{i\in[s(n)]},
\\
\left(
\left\{
\widehat\Delta_{\Pi_D,\Pi_{\mathsf{pre}},
\Pi_{\mathsf{Dis}}}(\Pi_c)
\right\}_{\substack{
\Pi_D,\Pi_{\mathsf{pre}},\Pi_{\mathsf{Dis}},\Pi_c
\in\{0,1\}^{\leq\log n}}},
J,\Pi_{\mathsf{candidate}}
\right)
\leftarrow
\mathsf{Select}(\{x_i,y_i\}_{i\in[s(n)]})
}
\end{gathered}
\right]
\nonumber\\
&\geq
1-\frac{1}{64\alpha(n)}.
\label{eq:prop65-all-estimates-accurate}
\end{align}

To prove \eqref{eq:prop65-all-estimates-accurate}, fix one quadruple
$(\Pi_D,\Pi_{\mathsf{pre}},\Pi_{\mathsf{Dis}},\Pi_c)$.  For every
$r\in[s(n)]$, the definition of $\mathsf{Select}$ and linearity of
expectation give
\begin{align}
&\mathbb{E}\left[
b_r^*-b_r:
\begin{array}{c}
x_r\leftarrow D_n,
\\
y_r\leftarrow c(x_r),
\\
\{X_i^{(r)}\}_{i\in[s(n)]}
\leftarrow U^{t_D(n)}(\Pi_D)^{\otimes s(n)},
\\
\{Y_i^{(r)}\leftarrow
U^{t_c(n)}(\Pi_{\mathsf{pre}},X_i^{(r)})\}_{i\in[s(n)]},
\\
y_r^*\leftarrow U^{t_c(n)}(\Pi_c,x_r),
\\
b_r^*\leftarrow U^{t_{\mathsf{Dis}}(n)}
\left(
\Pi_{\mathsf{Dis}},x_r,y_r^*,
\{X_i^{(r)},Y_i^{(r)}\}_{i\in[s(n)]}
\right),
\\
b_r\leftarrow U^{t_{\mathsf{Dis}}(n)}
\left(
\Pi_{\mathsf{Dis}},x_r,y_r,
\{X_i^{(r)},Y_i^{(r)}\}_{i\in[s(n)]}
\right)
\end{array}
\right]
\nonumber\\
&\qquad=
\Delta_{\Pi_D,\Pi_{\mathsf{pre}},
\Pi_{\mathsf{Dis}}}(\Pi_c).
\label{eq:prop65-one-summand-expectation}
\end{align}

For the fixed quadruple, the $s(n)$ variables
$b_1^*-b_1,\ldots,b_{s(n)}^*-b_{s(n)}$ are independent, take values in
$[-1,1]$, and have the expectation in
\eqref{eq:prop65-one-summand-expectation}.  Hence, Hoeffding's
inequality gives

\begin{align}
&\Pr\left[
\begin{gathered}
\left|
\widehat\Delta_{\Pi_D,\Pi_{\mathsf{pre}},
\Pi_{\mathsf{Dis}}}(\Pi_c)
-
\Delta_{\Pi_D,\Pi_{\mathsf{pre}},
\Pi_{\mathsf{Dis}}}(\Pi_c)
\right|
>
\gamma(n)
\\[0.4em]
\substack{
: \{x_i\}_{i\in[s(n)]}
\leftarrow D_n^{\otimes s(n)},
\qquad
\{y_i\leftarrow c(x_i)\}_{i\in[s(n)]},
\\
\left(
\left\{
\widehat\Delta_{\Pi_D,\Pi_{\mathsf{pre}},
\Pi_{\mathsf{Dis}}}(\Pi_c)
\right\}_{\substack{
\Pi_D,\Pi_{\mathsf{pre}},\Pi_{\mathsf{Dis}},\Pi_c
\in\{0,1\}^{\leq\log n}}},
J,\Pi_{\mathsf{candidate}}
\right)
\leftarrow
\mathsf{Select}(\{x_i,y_i\}_{i\in[s(n)]})
}
\end{gathered}
\right]
\nonumber\\
&\qquad
\leq
2\exp\left(-\frac{s(n)\gamma(n)^2}{2}\right).
\label{eq:prop65-one-estimate-accurate}
\end{align}
Union bound gives \eqref{eq:prop65-all-estimates-accurate}.

\medskip
\noindent
\emph{Second, we show that $\Pi_{\mathsf{candidate}}$ is, except with
small probability, equal to a description that is independent of the
input samples.}  More precisely, we define descriptions
$\Pi_1,\ldots,\Pi_{M(n)}$ and prove
\begin{align}
&\Pr\left[
\Pi_{\mathsf{candidate}}=\Pi_J:
\begin{array}{c}
\{x_i\}_{i\in[s(n)]}
\leftarrow D_n^{\otimes s(n)},
\\
\{y_i\leftarrow c(x_i)\}_{i\in[s(n)]},
\\
\begin{aligned}
&\left(
\left\{
\widehat\Delta_{\Pi_D,\Pi_{\mathsf{pre}},
\Pi_{\mathsf{Dis}}}(\Pi_c)
\right\}_{\substack{
\Pi_D,\Pi_{\mathsf{pre}},\Pi_{\mathsf{Dis}},\Pi_c
\in\{0,1\}^{\leq\log n}}},
J,
\Pi_{\mathsf{candidate}}
\right)
\\
&\qquad\leftarrow
\mathsf{Select}(\{x_i,y_i\}_{i\in[s(n)]})
\end{aligned}
\end{array}
\right]
\geq
1-
\frac{1}{32\alpha(n)}.
\label{eq:prop65-candidate-equals-Pi-J}
\end{align}

For each fixed $j\in[M(n)]$, let $\Pi_j$ be the lexicographically
first $\Pi_c\in\{0,1\}^{\leq\log n}$ satisfying
\begin{align}
\max_{\Pi_D,\Pi_{\mathsf{pre}},\Pi_{\mathsf{Dis}}
\in\{0,1\}^{\leq\log n}}
\left|
\Delta_{\Pi_D,\Pi_{\mathsf{pre}},
\Pi_{\mathsf{Dis}}}(\Pi_c)
\right|
\leq
\tau_j(n).
\label{eq:prop65-exact-selection-rule}
\end{align}
This description is well-defined for all sufficiently large $n$.
Indeed, since $c$ is a $t_c(n)$-time uniform algorithm, there is a fixed
description $\Pi_{\mathsf{true}}\in\{0,1\}^{\leq\log n}$ such that
\[
U^{t_c(n)}(\Pi_{\mathsf{true}},x)
\equiv
c(x)
\]
for every $x\in\{0,1\}^n$.  Consequently,
\[
\Delta_{\Pi_D,\Pi_{\mathsf{pre}},\Pi_{\mathsf{Dis}}}
(\Pi_{\mathsf{true}})=0
\]
for all
$\Pi_D,\Pi_{\mathsf{pre}},\Pi_{\mathsf{Dis}}
\in\{0,1\}^{\leq\log n}$, and hence
$\Pi_{\mathsf{true}}$ satisfies
\eqref{eq:prop65-exact-selection-rule}.

We next verify that $\Pi_J$ is independent of the input samples.  Once
$D_n$, $c$, $n$, and $j$ are fixed, every value
$\Delta_{\Pi_D,\Pi_{\mathsf{pre}},\Pi_{\mathsf{Dis}}}(\Pi_c)$ is a
fixed real number.  Therefore, $\Pi_j$ is determined by
$D_n$, $c$, $n$, and $j$, and not by the realized input samples.
Moreover, the sampling instruction for $J$ in $\mathsf{Select}$ does
not use these samples.  Thus, for every
$\{\bar x_i,\bar y_i\}_{i\in[s(n)]}$ in the support of the input-sample
distribution and every description $\pi$,
\begin{align}
&\Pr\left[
\{x_i=\bar x_i,\ y_i=\bar y_i\}_{ i\in[s(n)]}
\ \wedge\ 
\Pi_J=\pi:
\begin{array}{c}
\{x_i\}_{i\in[s(n)]}
\leftarrow D_n^{\otimes s(n)},
\\
\{y_i\leftarrow c(x_i)\}_{i\in[s(n)]},
\\
J\leftarrow[M(n)]
\end{array}
\right]
\nonumber\\
&\quad=
\sum_{\substack{j\in[M(n)]:\\\Pi_j=\pi}}
\frac{1}{M(n)}
\Pr\left[
\{x_i=\bar x_i,\ y_i=\bar y_i\}_{i\in[s(n)]}:
\begin{array}{c}
\{x_i\}_{i\in[s(n)]}
\leftarrow D_n^{\otimes s(n)},
\\
\{y_i\leftarrow c(x_i)\}_{i\in[s(n)]}
\end{array}
\right]
\nonumber\\
&\quad=
\Pr\left[
\{x_i=\bar x_i,\ y_i=\bar y_i\}_{i\in[s(n)]}:
\begin{array}{c}
\{x_i\}_{i\in[s(n)]}
\leftarrow D_n^{\otimes s(n)},
\\
\{y_i\leftarrow c(x_i)\}_{i\in[s(n)]}
\end{array}
\right]
\Pr\left[
\Pi_J=\pi:
J\leftarrow[M(n)]
\right].
\label{eq:prop65-Pi-J-independent}
\end{align}

It remains to prove \eqref{eq:prop65-candidate-equals-Pi-J}.  First,
\begin{align}
&\Pr\left[
\begin{array}{ll}
\displaystyle
\exists\Pi_c\in\{0,1\}^{\leq\log n}\ \text{such that}
\\
\displaystyle
\left|
\tau_J(n)
-
\max_{\Pi_D,\Pi_{\mathsf{pre}},\Pi_{\mathsf{Dis}}
\in\{0,1\}^{\leq\log n}}
\left|
\Delta_{\Pi_D,\Pi_{\mathsf{pre}},
\Pi_{\mathsf{Dis}}}(\Pi_c)
\right|
\right|
\leq\gamma(n)
\end{array}
:
\begin{array}{c}
J\leftarrow[M(n)]
\end{array}
\right]
\nonumber\\
&\qquad
\leq
\frac{2n}{M(n)}
\leq
\frac{1}{64\alpha(n)}.
\label{eq:prop65-bad-threshold}
\end{align}
Indeed, for each fixed $\Pi_c$, at most one $j\in[M(n)]$ can satisfy
the displayed inequality because consecutive thresholds are separated
by $4\gamma(n)$.  There are fewer than $2n$ possible descriptions
$\Pi_c$, which proves \eqref{eq:prop65-bad-threshold}.

Suppose that the event in
\eqref{eq:prop65-all-estimates-accurate} occurs and the event in
\eqref{eq:prop65-bad-threshold} does not occur.  Fix any
$\Pi_c\in\{0,1\}^{\leq\log n}$.  If $\Pi_c$ satisfies
\eqref{eq:prop65-exact-selection-rule} for $j=J$, then
\begin{align*}
&\max_{\Pi_D,\Pi_{\mathsf{pre}},\Pi_{\mathsf{Dis}}
\in\{0,1\}^{\leq\log n}}
\left|
\Delta_{\Pi_D,\Pi_{\mathsf{pre}},
\Pi_{\mathsf{Dis}}}(\Pi_c)
\right|
\leq\tau_J(n)
\\
&\quad\Longrightarrow
\max_{\Pi_D,\Pi_{\mathsf{pre}},\Pi_{\mathsf{Dis}}
\in\{0,1\}^{\leq\log n}}
\left|
\Delta_{\Pi_D,\Pi_{\mathsf{pre}},
\Pi_{\mathsf{Dis}}}(\Pi_c)
\right|
<\tau_J(n)-\gamma(n)
\\
&\quad\Longrightarrow
\max_{\Pi_D,\Pi_{\mathsf{pre}},\Pi_{\mathsf{Dis}}
\in\{0,1\}^{\leq\log n}}
\left|
\widehat\Delta_{\Pi_D,\Pi_{\mathsf{pre}},
\Pi_{\mathsf{Dis}}}(\Pi_c)
\right|
<\tau_J(n).
\end{align*}
The first implication uses the complement of the event in
\eqref{eq:prop65-bad-threshold}, and the second uses
\eqref{eq:prop65-all-estimates-accurate}.  Conversely, if $\Pi_c$ does
not satisfy \eqref{eq:prop65-exact-selection-rule} for $j=J$, then
\begin{align*}
&\max_{\Pi_D,\Pi_{\mathsf{pre}},\Pi_{\mathsf{Dis}}
\in\{0,1\}^{\leq\log n}}
\left|
\Delta_{\Pi_D,\Pi_{\mathsf{pre}},
\Pi_{\mathsf{Dis}}}(\Pi_c)
\right|
>\tau_J(n)
\\
&\quad\Longrightarrow
\max_{\Pi_D,\Pi_{\mathsf{pre}},\Pi_{\mathsf{Dis}}
\in\{0,1\}^{\leq\log n}}
\left|
\Delta_{\Pi_D,\Pi_{\mathsf{pre}},
\Pi_{\mathsf{Dis}}}(\Pi_c)
\right|
>\tau_J(n)+\gamma(n)
\\
&\quad\Longrightarrow
\max_{\Pi_D,\Pi_{\mathsf{pre}},\Pi_{\mathsf{Dis}}
\in\{0,1\}^{\leq\log n}}
\left|
\widehat\Delta_{\Pi_D,\Pi_{\mathsf{pre}},
\Pi_{\mathsf{Dis}}}(\Pi_c)
\right|
>\tau_J(n).
\end{align*}
Combining the preceding two implications, we obtain, for every
$\Pi_c\in\{0,1\}^{\leq\log n}$,
\begin{align*}
&\max_{\Pi_D,\Pi_{\mathsf{pre}},\Pi_{\mathsf{Dis}}
\in\{0,1\}^{\leq\log n}}
\left|
\widehat\Delta_{\Pi_D,\Pi_{\mathsf{pre}},
\Pi_{\mathsf{Dis}}}(\Pi_c)
\right|
\leq\tau_J(n)
\\
&\qquad\Longleftrightarrow
\max_{\Pi_D,\Pi_{\mathsf{pre}},\Pi_{\mathsf{Dis}}
\in\{0,1\}^{\leq\log n}}
\left|
\Delta_{\Pi_D,\Pi_{\mathsf{pre}},
\Pi_{\mathsf{Dis}}}(\Pi_c)
\right|
\leq\tau_J(n).
\end{align*}
Thus, the descriptions satisfying the empirical condition
\eqref{eq:prop65-empirical-selection-rule} are exactly the descriptions
satisfying the exact condition
\eqref{eq:prop65-exact-selection-rule} with $j=J$.
By Step~3 of $\mathsf{Select}$,
$\Pi_{\mathsf{candidate}}$ is the lexicographically first description
satisfying the empirical condition.  By the definition of $\Pi_J$,
$\Pi_J$ is the lexicographically first description satisfying the
exact condition with $j=J$.  Therefore,
\[
\Pi_{\mathsf{candidate}}=\Pi_J.
\]
Combining \eqref{eq:prop65-all-estimates-accurate} and
\eqref{eq:prop65-bad-threshold} now gives
\begin{align}
&\Pr\left[
\Pi_{\mathsf{candidate}}\neq\Pi_J:
\begin{array}{c}
\{x_i\}_{i\in[s(n)]}
\leftarrow D_n^{\otimes s(n)},
\\
\{y_i\leftarrow c(x_i)\}_{i\in[s(n)]},
\\
\begin{aligned}
&\left(
\left\{
\widehat\Delta_{\Pi_D,\Pi_{\mathsf{pre}},
\Pi_{\mathsf{Dis}}}(\Pi_c)
\right\}_{\substack{
\Pi_D,\Pi_{\mathsf{pre}},\Pi_{\mathsf{Dis}},\Pi_c
\in\{0,1\}^{\leq\log n}}},
J,
\Pi_{\mathsf{candidate}}
\right)
\\
&\qquad\leftarrow
\mathsf{Select}(\{x_i,y_i\}_{i\in[s(n)]})
\end{aligned}
\end{array}
\right]
\nonumber\\
&\qquad
\leq
\frac{1}{64\alpha(n)}
+
\frac{1}{64\alpha(n)}
=
\frac{1}{32\alpha(n)}.
\label{eq:prop65-selector-mismatch}
\end{align}
This proves \eqref{eq:prop65-candidate-equals-Pi-J}.

\medskip
\noindent
\emph{Finally, we prove \eqref{eq:prop65-goal} by comparing the actual
learner experiment with an intermediate experiment that uses
$U^{t_c(n)}(\Pi_J,x)$.}  First,
\begin{align}
&\left|
\Pr\left[
1\leftarrow
\mathsf{Dis}(x,y^*,\{x_i,y_i\}_{i\in[s(n)]}):
\begin{array}{c}
\{x_i\}_{i\in[s(n)]}
\leftarrow D_n^{\otimes s(n)},
\\
\{y_i\leftarrow c(x_i)\}_{i\in[s(n)]},
\\
x\leftarrow D_n,
\\
y^*\leftarrow L(x,\{x_i,y_i\}_{i\in[s(n)]})
\end{array}
\right]
\right.
\nonumber\\
&\hspace{5mm}\left.
-
\Pr\left[
1\leftarrow
\mathsf{Dis}(x,y^*,\{x_i,y_i\}_{i\in[s(n)]}):
\begin{array}{c}
\{x_i\}_{i\in[s(n)]}
\leftarrow D_n^{\otimes s(n)},
\\
\{y_i\leftarrow c(x_i)\}_{i\in[s(n)]},
\\
x\leftarrow D_n,
\\
J\leftarrow[M(n)],
\\
y^*\leftarrow U^{t_c(n)}(\Pi_J,x)
\end{array}
\right]
\right|
\leq
\frac{1}{32\alpha(n)}.
\label{eq:prop65-actual-to-intermediate}
\end{align}
To prove \eqref{eq:prop65-actual-to-intermediate}, couple the two
experiments by using the same input samples, the same fresh input $x$,
the same $J$, the same random tape for the final invocation of
$U^{t_c(n)}$, and the same random tape for $\mathsf{Dis}$.  In the
first experiment, generate the remaining output of $\mathsf{Select}$
according to its definition.  If
$\Pi_{\mathsf{candidate}}=\Pi_J$, the two coupled experiments give
identical inputs to $\mathsf{Dis}$ and hence identical outputs.  Their
acceptance probabilities therefore differ by at most
\begin{align*}
&\Pr\left[\Pi_{\mathsf{candidate}}\neq\Pi_J:
\begin{array}{c}
\{x_i\}_{i\in[s(n)]}
\leftarrow D_n^{\otimes s(n)},
\\
\{y_i\leftarrow c(x_i)\}_{i\in[s(n)]},
\\
\begin{aligned}
&\left(
\left\{
\widehat\Delta_{\Pi_D,\Pi_{\mathsf{pre}},
\Pi_{\mathsf{Dis}}}(\Pi_c)
\right\}_{\substack{
\Pi_D,\Pi_{\mathsf{pre}},\Pi_{\mathsf{Dis}},\Pi_c
\in\{0,1\}^{\leq\log n}}},
J,
\Pi_{\mathsf{candidate}}
\right)
\\
&\qquad\leftarrow
\mathsf{Select}(\{x_i,y_i\}_{i\in[s(n)]})
\end{aligned}
\end{array}
\right],
\end{align*}
which is at most $1/(32\alpha(n))$ by
\eqref{eq:prop65-selector-mismatch}.

We next compare the intermediate and honest experiments:
\begin{align}
&\left|
\Pr\left[
1\leftarrow
\mathsf{Dis}(x,y^*,\{x_i,y_i\}_{i\in[s(n)]}):
\begin{array}{c}
\{x_i\}_{i\in[s(n)]}
\leftarrow D_n^{\otimes s(n)},
\\
\{y_i\leftarrow c(x_i)\}_{i\in[s(n)]},
\\
x\leftarrow D_n,
\\
J\leftarrow[M(n)],
\\
y^*\leftarrow U^{t_c(n)}(\Pi_J,x)
\end{array}
\right]
\right.
\nonumber\\
&\hspace{5mm}\left.
-
\Pr\left[
1\leftarrow
\mathsf{Dis}(x,y,\{x_i,y_i\}_{i\in[s(n)]}):
\begin{array}{c}
\{x_i\}_{i\in[s(n)]}
\leftarrow D_n^{\otimes s(n)},
\\
\{y_i\leftarrow c(x_i)\}_{i\in[s(n)]},
\\
x\leftarrow D_n,
\\
y\leftarrow c(x)
\end{array}
\right]
\right|
\leq
\frac{1}{2\alpha(n)}.
\label{eq:prop65-intermediate-to-honest}
\end{align}
For all sufficiently large $n$, let
$\Pi_D,\Pi_{\mathsf{true}},\Pi_{\mathsf{Dis}}
\in\{0,1\}^{\leq\log n}$ be descriptions that implement, respectively,
the sampler for $D_n$, the algorithm $c$, and the algorithm
$\mathsf{Dis}$. Then, we have 
\begin{align*}
&\left|
\Pr\left[
1\leftarrow
\mathsf{Dis}(x,y^*,\{x_i,y_i\}_{i\in[s(n)]}):
\begin{array}{c}
\{x_i\}_{i\in[s(n)]}
\leftarrow D_n^{\otimes s(n)},
\\
\{y_i\leftarrow c(x_i)\}_{i\in[s(n)]},
\\
x\leftarrow D_n,
\\
J\leftarrow[M(n)],
\\
y^*\leftarrow U^{t_c(n)}(\Pi_J,x)
\end{array}
\right]
\right.
\nonumber\\
&\hspace{5mm}\left.
-
\Pr\left[
1\leftarrow
\mathsf{Dis}(x,y,\{x_i,y_i\}_{i\in[s(n)]}):
\begin{array}{c}
\{x_i\}_{i\in[s(n)]}
\leftarrow D_n^{\otimes s(n)},
\\
\{y_i\leftarrow c(x_i)\}_{i\in[s(n)]},
\\
x\leftarrow D_n,
\\
y\leftarrow c(x)
\end{array}
\right]
\right|
\\
&\qquad=\left|
\frac{1}{M(n)}
\sum_{j=1}^{M(n)}
\Delta_{\Pi_D,\Pi_{\mathsf{true}},
\Pi_{\mathsf{Dis}}}(\Pi_j)
\right|
\\
&\qquad\leq
\frac{1}{M(n)}
\sum_{j=1}^{M(n)}
\left|
\Delta_{\Pi_D,\Pi_{\mathsf{true}},
\Pi_{\mathsf{Dis}}}(\Pi_j)
\right|
\\
&\qquad\leq
\frac{1}{M(n)}
\sum_{j=1}^{M(n)}
\tau_j(n)
\leq
\frac{1}{2\alpha(n)},
\end{align*}
where the first inequality follows from \eqref{eq:prop65-Pi-J-independent}, and the second inequality follows from
\eqref{eq:prop65-exact-selection-rule}.  This proves
\eqref{eq:prop65-intermediate-to-honest}.

Finally, the triangle inequality together with
\eqref{eq:prop65-actual-to-intermediate} and
\eqref{eq:prop65-intermediate-to-honest} gives
\[
\frac{1}{32\alpha(n)}
+
\frac{1}{2\alpha(n)}
<
\frac{1}{\alpha(n)},
\]
and therefore proves \eqref{eq:prop65-goal}.

There are fewer than $(2n)^4$ quadruples of descriptions.  For each
quadruple and each $r\in[s(n)]$, $\mathsf{Select}$ generates one
presample of size $s(n)$ and performs two
$t_{\mathsf{Dis}}(n)$-time simulations.  Hence, $L$ runs in time
polynomial in $n$, $\alpha(n)$, $t_c(n)$, $t_D(n)$, and
$t_{\mathsf{Dis}}(n)$.
\end{proof}

\color{black}

\subsection{Learning Algorithm with Single-Bit Outputs}

\fullversiononly{\subsubsection{Feasibility}}

\begin{proposition}[CI-PAC-learning for arbitrary algorithms secure against uniform algorithms]\label{thm:single_bit_against_uniform_2}
Let $\cC=\{\cC_n\}_{n\in\N}$ be an arbitrary class of algorithms with single-bit outputs, where $c\in\cC_n$ takes $x\in\bit^n$ as input, and randomly outputs $y\in\bit$.
For any polynomials $\alpha$ and $t$, there exists a polynomial $s$ such that any $\cC$ is CI-PAC-learnable with $\alpha$-advantage and $s$-samples secure against $t$-time algorithms.
\end{proposition}

\ifitcs\else
For showing Proposition \ref{thm:single_bit_against_uniform_2}, we use the following Theorem.
\begin{theorem}[\cite{CCC:LucMadSal09,TCC:JetPie14,EC:CheChuLia18,STOC:DKRRY21}]\label{thm:OI}
For any polynomials $\epsilon$ and $t$, and any potentially inefficient algorithm $c$ that takes $1^n$ as input and outputs $(x,b)\in\bit^n\times \bit$, there exist polynomials $s$ and $t^*$, and $t^*(n)$-time uniform algorithm $\mathsf{Sim}_c$ such that, for any $t(n)$-time uniform algorithm $\cA$, we have
\begin{align*}
\abs{\Pr_{(x,b)\la c(1^n) }[1\la \cA(x,b)]-\Pr_{\substack{\{(x_i,b_i)\la c(1^n)\}_{i\in[s(n)+1]}\\ b^*\la \mathsf{Sim}_c(\{x_i,b_i\}_{i\in[s(n)]}, x_{s(n)+1}) }}[1\la \cA(x,b^*) ] } \leq \frac{1}{\epsilon(n)}
\end{align*}
for all sufficiently large $n\in\N$.
\end{theorem}

\begin{remark}
 The simulator guaranteed by \cref{thm:OI} may depend on the underlying joint sampler $c$.
 Thus, the theorem has the quantifier order $\forall c\exists \Sim$, and does not by itself yield a single uniform learner that works for every $c$. 
 The main point of the Proposition~\ref{thm:single_bit_against_uniform_2} is the nontrivial change in quantifier order from the target-dependent simulation statement of \cref{thm:OI} to a single sample-based learner that works uniformly over all target samplers.
 \cref{thm:single_bit_against_uniform_2} supplies this additional uniformization step: using only samples from the unknown sampler, its universal construction searches for and validates an appropriate simulator.
\end{remark}
\fi

\begin{proof}[Proof of Proposition~\ref{thm:single_bit_against_uniform_2}]

Apply \cref{thm:OI} with $\epsilon(n):=4\alpha(n)$ and time bound
$t(n)$, and let $\ell(n)$ and $t^*(n)$ be the resulting sample and
time bounds.  We may assume that $\alpha(n)\geq1$.  Set
\[
q(n):=
\left\lceil
128\alpha(n)^2\ln\bigl(64n^2\alpha(n)\bigr)
\right\rceil,
\qquad
s(n):=q(n)(\ell(n)+1)+\ell(n).
\]

We describe the learning algorithm $L$.

\medskip
\noindent
$L(x,\{x_i,b_i\}_{i\in[s(n)]})$:
\begin{enumerate}
  \item Partition the first $q(n)(\ell(n)+1)$ labeled samples into
  blocks
  \[
  \{(x_{r,j},b_{r,j})\}_{j\in[\ell(n)+1]},
  \qquad r\in[q(n)],
  \]
  and denote the remaining samples by
  $\{(\widetilde x_j,\widetilde b_j)\}_{j\in[\ell(n)]}$.

  \item For every
  $\Pi_{\mathsf{Sim}},\Pi_{\mathsf{Dis}}
  \in\{0,1\}^{\leq\log n}$, perform the following local computation.
  For every $r\in[q(n)]$, generate
  \begin{align*}
  b_r^*
  &\leftarrow
  U^{t^*(n)}
  \left(
  \Pi_{\mathsf{Sim}},
  \{x_{r,j},b_{r,j}\}_{j\in[\ell(n)]},
  x_{r,\ell(n)+1}
  \right),
  \\
  d_r^*
  &\leftarrow
  U^{t(n)}
  \left(
  \Pi_{\mathsf{Dis}},x_{r,\ell(n)+1},b_r^*
  \right),
  \\
  d_r
  &\leftarrow
  U^{t(n)}
  \left(
  \Pi_{\mathsf{Dis}},x_{r,\ell(n)+1},b_{r,\ell(n)+1}
  \right),
  \end{align*}
  and set
  \[
  \widehat\Delta_{\Pi_{\mathsf{Dis}}}(\Pi_{\mathsf{Sim}})
  :=
  \frac{1}{q(n)}\sum_{r=1}^{q(n)}(d_r^*-d_r).
  \]

  \item Let $\Pi_{\mathsf{candidate}}$ be the lexicographically first
  $\Pi_{\mathsf{Sim}}$ satisfying
  \[
  \max_{\Pi_{\mathsf{Dis}}\in\{0,1\}^{\leq\log n}}
  \left|
  \widehat\Delta_{\Pi_{\mathsf{Dis}}}(\Pi_{\mathsf{Sim}})
  \right|
  \leq\frac{1}{2\alpha(n)}.
  \]
  If no such description exists, choose an arbitrary fixed description.

  \item Generate
  \[
  b^*\leftarrow
  U^{t^*(n)}
  \left(
  \Pi_{\mathsf{candidate}},
  \{\widetilde x_j,\widetilde b_j\}_{j\in[\ell(n)]},
  x
  \right)
  \]
  and output $b^*$.
\end{enumerate}
\medskip

We prove correctness.  Fix any distribution $D_n$, any fixed
$c\in\mathcal C$, and any $t(n)$-time uniform randomized algorithm
$\mathsf{Dis}$.  For every pair of descriptions, define
\begin{align*}
\Delta_{\Pi_{\mathsf{Dis}}}(\Pi_{\mathsf{Sim}})
:={}&
\mathbb E\left[
d^*-d:
\begin{array}{c}
\{x_j\}_{j\in[\ell(n)+1]}
\leftarrow D_n^{\otimes(\ell(n)+1)},
\quad
\{b_j\leftarrow c(x_j)\}_{j\in[\ell(n)+1]},
\\
b^*\leftarrow
U^{t^*(n)}
\left(
\Pi_{\mathsf{Sim}},
\{x_j,b_j\}_{j\in[\ell(n)]},
x_{\ell(n)+1}
\right),
\\
d^*\leftarrow
U^{t(n)}
\left(
\Pi_{\mathsf{Dis}},x_{\ell(n)+1},b^*
\right),
\quad
d\leftarrow
U^{t(n)}
\left(
\Pi_{\mathsf{Dis}},x_{\ell(n)+1},b_{\ell(n)+1}
\right)
\end{array}
\right].
\end{align*}
For every fixed pair, the $q(n)$ summands defining
$\widehat\Delta_{\Pi_{\mathsf{Dis}}}(\Pi_{\mathsf{Sim}})$ are
independent, belong to $[-1,1]$, and have expectation
$\Delta_{\Pi_{\mathsf{Dis}}}(\Pi_{\mathsf{Sim}})$.  Since there are
fewer than $(2n)^2$ pairs, Hoeffding's inequality and a union bound
show that, except with probability at most
\[
2(2n)^2
\exp\left(-\frac{q(n)}{128\alpha(n)^2}\right)
\leq\frac{1}{8\alpha(n)},
\]
over the validation samples and the independent random tapes used to
generate $b_r^*,d_r^*,d_r$ in Step~2, we have simultaneously
\begin{equation}
\left|
\widehat\Delta_{\Pi_{\mathsf{Dis}}}(\Pi_{\mathsf{Sim}})
-\Delta_{\Pi_{\mathsf{Dis}}}(\Pi_{\mathsf{Sim}})
\right|
\leq\frac{1}{8\alpha(n)}
\label{eq:prop66-uniform}
\end{equation}
for all
$\Pi_{\mathsf{Sim}},\Pi_{\mathsf{Dis}}
\in\{0,1\}^{\leq\log n}$.

Apply \cref{thm:OI} to the joint sampler that generates
$x\leftarrow D_n$ and $b\leftarrow c(x)$.  For all sufficiently
large $n$, there exists
$\Pi_{\mathsf{true}}\in\{0,1\}^{\leq\log n}$ satisfying
\[
\max_{\Pi_{\mathsf{Dis}}\in\{0,1\}^{\leq\log n}}
\left|
\Delta_{\Pi_{\mathsf{Dis}}}(\Pi_{\mathsf{true}})
\right|
\leq\frac{1}{4\alpha(n)}.
\]
Whenever \eqref{eq:prop66-uniform} holds,
$\Pi_{\mathsf{true}}$ passes the empirical test and hence
\[
\max_{\Pi_{\mathsf{Dis}}\in\{0,1\}^{\leq\log n}}
\left|
\Delta_{\Pi_{\mathsf{Dis}}}(\Pi_{\mathsf{candidate}})
\right|
\leq
\frac{1}{2\alpha(n)}+\frac{1}{8\alpha(n)}
=\frac{5}{8\alpha(n)}.
\]

For all sufficiently large $n$, let $\Pi_{\mathsf{Dis}}$ describe
$\mathsf{Dis}$.  Since Steps~2 and~3 use samples independent of the
final $\ell(n)$ samples and the fresh input $x$, the absolute
distinguishing gap in the statement is at most
\[
\mathbb E\left[
\left|
\Delta_{\Pi_{\mathsf{Dis}}}(\Pi_{\mathsf{candidate}})
\right|
\right]
\leq
\frac{5}{8\alpha(n)}+\frac{1}{8\alpha(n)}
<\frac{1}{\alpha(n)}.
\]
This proves the required CI-PAC condition. 
\end{proof}

\fullversiononly{\subsubsection{Impossibility}}

\begin{proposition}[Impossibility of CI-PAC-learning secure against non-uniform algorithms]\label{thm:impossibility_non_uniform}
Suppose that infinitely-often OWFs exist.
Then, there exist polynomials $t$ and $\alpha$, and a family $\cC=\{\cC_n\}_{n\in\N}$ of polynomial-size circuits such that for any polynomial $s$, $\cC$ is not CI-PAC-learnable with $\alpha$-advantage and $s$-samples secure against non-uniform $t$-size circuits.
\end{proposition}

\begin{proof}[Proof of Proposition~\ref{thm:impossibility_non_uniform}]
Let
\[
F:\{0,1\}^n\times\{0,1\}^n\to\{0,1\}
\]
be an infinitely-often secure pseudorandom function.
For every $k\in\{0,1\}^n$, define the deterministic concept
\[
c_k(x):=F(k,x),
\]
and let
\[
\mathcal{C}_n:=\{c_k:k\in\{0,1\}^n\}.
\]
We consider the uniform distribution $D_n:=U_n$ over
$\{0,1\}^n$.

For each $k\in\{0,1\}^n$, consider the non-uniform
distinguisher
\[
\mathsf{Dis}_k(x,y):=
\begin{cases}
1 & \text{if }y=F(k,x),\\
0 & \text{otherwise}.
\end{cases}
\]
There exists a polynomial $t$ such that every
$\mathsf{Dis}_k$ has size at most $t(n)$.

Suppose, toward a contradiction, that there exist a polynomial
$s$ and a PPT learner $L$ that CI-PAC-learns $\mathcal{C}$
with $4$-advantage and $s$-samples against all non-uniform
$t(n)$-size distinguishers.

For every $k\in\{0,1\}^n$, we have
\[
\Pr\left[
1\leftarrow\mathsf{Dis}_k(x,y):
x\leftarrow U_n,\;
y\leftarrow c_k(x)
\right]=1.
\]
Therefore, the assumed learning guarantee implies
\[
\Pr\left[y^*=F(k,x):
\begin{array}{ll}
\{x_i\}_{i\in[s(n)]}\leftarrow U_n^{\otimes s(n)},\\
\{y_i:=F(k,x_i)\}_{i\in[s(n)]},\\
x\leftarrow U_n,\\
y^*\leftarrow
L\bigl(x,\{(x_i,y_i)\}_{i\in[s(n)]}\bigr)
\end{array}
\right]
\geq \frac34
\]
for every $k\in\{0,1\}^n$ and all sufficiently large $n$.

We construct a PPT oracle algorithm $\mathcal{A}^{\mathcal{O}}$
as follows.

\begin{enumerate}
\item Sample
\[
\{x_i\}_{i\in[s(n)]}\leftarrow U_n^{\otimes s(n)}
\]
and query
\[
y_i\leftarrow\mathcal{O}(x_i)
\]
for every $i\in[s(n)]$.

\item Sample $x\leftarrow U_n$ and compute
\[
y^*\leftarrow
L\bigl(x,\{(x_i,y_i)\}_{i\in[s(n)]}\bigr).
\]

\item Query $y\leftarrow\mathcal{O}(x)$ and output $1$ if
$y^*=y$. Otherwise, output $0$.
\end{enumerate}

If $\mathcal{O}=F(k,\cdot)$ for a uniformly random
$k\leftarrow\{0,1\}^n$, then averaging the preceding learning
guarantee over $k$ gives
\[
\Pr\left[
1\leftarrow\mathcal{A}^{F(k,\cdot)}(1^n):
k\leftarrow\{0,1\}^n
\right]
\geq\frac34.
\]

On the other hand, suppose that $\mathcal{O}=R$ is a uniformly
random function. Conditioned on
\[
x\notin\{x_i\}_{i\in[s(n)]},
\]
the bit $R(x)$ is uniform and independent of the view of $L$.
Moreover,
\[
\Pr\left[
x\in\{x_i\}_{i\in[s(n)]}:
\{x_i\}_{i\in[s(n)]}\leftarrow U_n^{\otimes s(n)},\;
x\leftarrow U_n
\right]
\leq\frac{s(n)}{2^n}.
\]
Consequently,
\[
\Pr\left[
1\leftarrow\mathcal{A}^{R}(1^n):
R\leftarrow
\{R:\{0,1\}^n\to\{0,1\}\}
\right]
\leq
\frac12+\frac{s(n)}{2^{n+1}}.
\]

Thus, for infinitely many $n$,
\[
\begin{aligned}
&
\Pr\left[
1\leftarrow\mathcal{A}^{F(k,\cdot)}(1^n):
k\leftarrow\{0,1\}^n
\right]
\\
&\quad-
\Pr\left[
1\leftarrow\mathcal{A}^{R}(1^n):
R\leftarrow
\{R:\{0,1\}^n\to\{0,1\}\}
\right]
\\
&\geq
\frac14-\frac{s(n)}{2^{n+1}},
\end{aligned}
\]
which contradicts the infinitely-often security of $F$.
\end{proof}